%% file: main.tex
\documentclass[10pt,twocolumn,letterpaper]{article}

\usepackage[accsupp]{axessibility} %
\usepackage[pagenumbers]{wacv} %

\input{preamble}
\input{paper/preamble}

\definecolor{wacvblue}{rgb}{0.21,0.49,0.74}
\usepackage[breaklinks,colorlinks,allcolors=wacvblue]{hyperref}

\usepackage{capt-of} %
\usepackage[normalem]{ulem} %

\AddToShipoutPicture{%
  \ifnum\value{page}=1\AtPageUpperLeft{%
    \put(0,-0.3in){%
      \makebox[\paperwidth][c]{%
        \parbox[t]{0.88\paperwidth}{%
          \centering\scriptsize\color{gray}%
          This is the version of the paper accepted to WACV 2027, applications track.\\
          \vspace{1em}
          \copyright~2027 IEEE. Personal use of this material is permitted. Permission from IEEE
          must be obtained for all other uses, in any current or future media, including
          reprinting/republishing this material for advertising or promotional purposes, creating
          new collective works, for resale or redistribution to servers or lists, or reuse of any
          copyrighted component of this work in other works.\\
          \vspace{1em}
          The project website: \url{https://jskvrna.github.io/WireDiT/}. 
        }%
      }%
    }%
  }\fi%
}

\makeatletter
\g@addto@macro\@maketitle{%
  \begin{center}
    \includegraphics[width=1.0\textwidth]{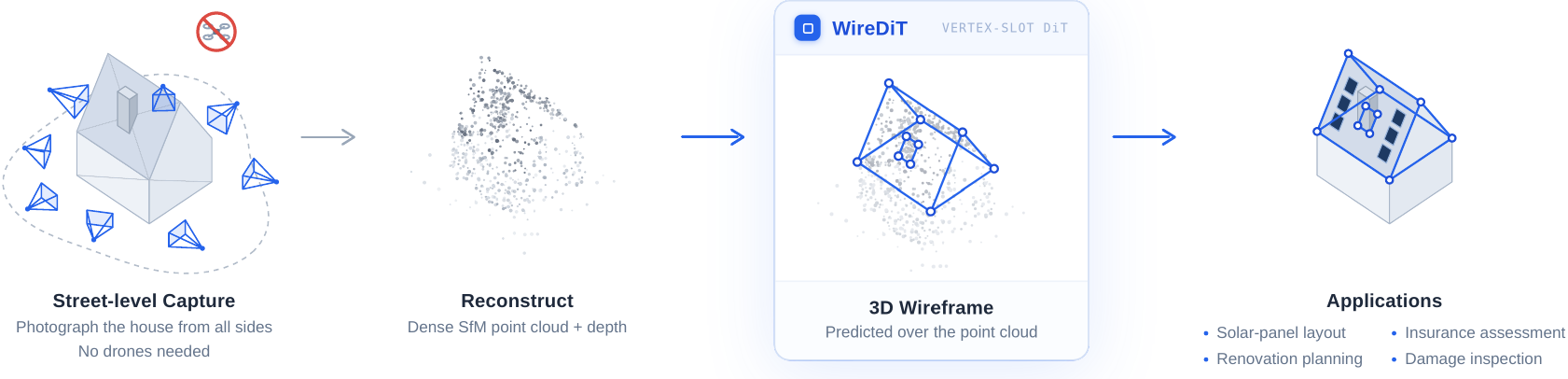}
    \vspace{-0.12in}
    \captionof{figure}{%
      End-to-end application context for WireDiT: street-level captures are first
      converted into a 3D reconstruction, WireDiT extracts a compact 3D wireframe,
      and the resulting structure can support roof-area estimation, solar-panel
      placement, and other downstream tasks.
    }
    \label{fig:intro_teaser}
  \end{center}
  \vspace{-0.0in}
}
\makeatother

\def\wacvPaperID{1002} %
\def\confName{WACV}
\def\confYear{2027}

\title{\textbf{WireDiT: A Vertex-Slot Diffusion Transformer for 3D Wireframe Reconstruction}}

\author{%
Jan Skvrna \qquad Miroslav Purkrabek \qquad Lukas Neumann\\
Visual Recognition Group, Czech Technical University in Prague\\
{\tt\small \{jan.skvrna, lukas.neumann\}@cvut.cz, purkmir@fel.cvut.cz}
}

\date{}

\begin{document}

\maketitle

\input{paper/sections/00_abstract}
\input{paper/sections/01_introduction}

\input{paper/sections/02_related_work}

\input{paper/sections/03_method}
\input{paper/sections/04_experiments}
\input{paper/sections/05_conclusion}

\clearpage
\input{paper/sections/acknowledgements}

{
    \small
    \bibliographystyle{ieeenat_fullname}
    \bibliography{paper/refs}
}

\input{suppl_text}

\end{document}

%% file: paper/preamble.tex
\usepackage[T1]{fontenc}
\usepackage[utf8]{inputenc}
\usepackage{tikz}
\usepackage{pgfplots}
\usepackage{multirow}
\usepackage{microtype}
\usetikzlibrary{arrows.meta,positioning}
\usepgfplotslibrary{fillbetween}
\pgfplotsset{compat=1.18}

\tikzset{
  methodbox/.style={draw,rounded corners=2pt,align=center,inner sep=3pt,font=\scriptsize,minimum height=8mm},
  data/.style={methodbox,fill=yellow!28},
  module/.style={methodbox,fill=blue!8},
  attn/.style={methodbox,fill=orange!25},
  pred/.style={methodbox,fill=green!20},
  arr/.style={-{Stealth[length=1.8mm]},thick}
}

\newcommand{\tensorann}[1]{{\scalebox{0.55}{\footnotesize #1}}}

%% file: paper/sections/00_abstract.tex
\begin{abstract}%
We present WireDiT, a diffusion-transformer method for structured 3D building wireframe reconstruction from sparse ground-level observations: a noisy SfM point cloud, scale-fitted monocular depth, camera poses, and semantic segmentations.
Unlike approaches that depend on explicit corner candidates or edge proposals, WireDiT formulates reconstruction as conditional vertex-set generation.
A Perceiver-style scene encoder pools the input scene into conditioning tokens anchored to real 3D points, preserving both
semantic evidence and metric location.
A flow-matching DiT then denoises vertex slots, predicts valid vertices, and pairwise edge logits.
At inference, a global pass estimates the coarse roof structure, a hull-cropped second pass refines the same slots using denser local evidence, and medoid consensus stabilizes the stochastic sampler.
By applying diffusion only to 64 vertex slots, WireDiT keeps two-stage consensus inference practical, running in seconds.
We primarily evaluate on HoHo and additionally on Building3D.
On HoHo, WireDiT sets a new state of the art on unseen houses, achieving $\text{HSS}=0.654$ and the highest vertex $F_1=0.791$.
Ablations show that point-anchored scene tokens and roof-specific Gestalt semantics are central to the model's accuracy.
The code is available on the \href{https://jskvrna.github.io/WireDiT/}{project website} \footnote{\href{https://jskvrna.github.io/WireDiT/}{{jskvrna.github.io/WireDiT/}}}.
\end{abstract}

%% file: paper/sections/01_introduction.tex
\section{Introduction}
\label{sec:intro}

Accurate roof and facade wireframes are useful for tasks such as
renovation planning, inspection, and solar-panel placement, which require metric geometry rather than unstructured SfM/COLMAP point clouds~\cite{schonberger2016sfm}.
For many older houses, however, architectural blueprints are missing,
incomplete, or no longer consistent with the current structure. Existing approaches typically rely on drone or satellite imagery, but drone capture is costly and logistically demanding, while satellite imagery often lacks sufficient resolution. This motivates
reconstructing a 3D wireframe directly from a short ground-level image capture,
which a user can acquire in a few minutes without aerial equipment.

We study this problem on the HoHo dataset~\cite{s23dr2026}, to the best of our knowledge the only public dataset for ground-level roof wireframe reconstruction. Each scene provides only sparse
ground-level observations: a noisy SfM point cloud,
scale-fitted monocular depth maps, camera poses, and semantic segmentations including ADE20K labels~\cite{zhou2017ade20k},
but no RGB images are provided to preserve privacy. This setting is substantially more challenging than aerial
roof reconstruction from dense top-view scans~\cite{wang2023building3d,li2022point2roof,huang2024pbwr}:
the roof is observed from the street, the number of views is limited, and some
parts of the roof is simply not visible from the ground.
The desired output is not a dense point cloud, but a compact structured
representation: a metric 3D wireframe graph whose vertices correspond to
building corners and whose edges encode straight structural connections.
Sparse SfM points cannot be used directly for this purpose, since many applications require a complete wireframe, and many structural vertices are missing or not reliably observed in the input.

Existing wireframe systems often rely on candidate vertices, edge proposals, or
feed-forward set prediction~\cite{liu2021pc2wf,luo2022lc2wf,chen2022heat,carion2020detr,skvrna2025s23dr,hanning2026edge,khanal2026s23dr}.
These designs are natural when the input contains clean junction evidence, line
clouds, or dense scans, but they are brittle when the desired roof vertex is not
present as a reliable point-cloud candidate. We instead formulate sparse
ground-level wireframe reconstruction as conditional vertex-set generation. Our
model, WireDiT, predicts the building wireframe by denoising a fixed set of 3D vertex slots using a
flow-matching DiT~\cite{lipman2022flow,liu2023rectified,peebles2023dit}. The model is
conditioned on a Perceiver-style scene encoder~\cite{jaegle2021perceiver,jaegle2022perceiverio}, which converts the input scene into a set of tokens. Each token is tied to an actual 3D scene point, selected using priority-aware farthest-point sampling. These anchored tokens provide a compact representation of the observed scene and guide the denoising process that predicts the final vertex positions and edge connections.

WireDiT uses a two-stage reconstruction pipeline: A global stochastic pass first estimates the coarse wireframe over the full scene. A second pass crops the input around the predicted building hull and refines the same vertex slots using denser local evidence. At inference time, a lightweight multi-sample consensus selects the most self-consistent reconstruction and further stabilizes vertex positions across stochastic trajectories. On the HoHo benchmark~\cite{s23dr2026}, WireDiT achieves state-of-the-art performance, reaching \textbf{0.654} HSS on the held-out private test set and the highest vertex F1 of \textbf{0.791}.
To prove WireDiT's broader applicability, we train WireDiT on the Tallinn set of Building3D~\cite{wang2023building3d} and evaluate on its test set. To the best of our knowledge, WireDiT sets a new state of the art among the published baselines in our comparison for WED, ACO, and corner F1 and recall.

Our contributions are as follows:
\begin{enumerate}[leftmargin=*,nosep]
\item We present the first diffusion-based approach for ground-level roof wireframe reconstruction from sparse street-level observations.
\item We introduce WireDiT, which combines vertex-slot denoising with scene-point-anchored conditioning to directly predict compact metric wireframes from SfM, fitted depth, and semantic evidence.
\item We achieve state-of-the-art results on previously unseen houses of the HoHo benchmark~\cite{s23dr2026}, with additional Building3D Tallinn results~\cite{wang2023building3d} demonstrating broader applicability to in-the-wild building measurement.
\end{enumerate}

%% file: paper/sections/02_related_work.tex
\section{Related Work}
\label{sec:related_work}

\noindent
\textbf{Wireframe prediction}
is studied across both 2D and 3D inputs.
In images, wireframe parsers detect junctions and the line segments connecting them: L-CNN~\cite{zhou2019lcnn} predicts a junction graph end-to-end, and HAWP~\cite{xue2020hawp} remaps segments via a unified attraction field for faster, more accurate parsing.
In 3D, PC2WF~\cite{liu2021pc2wf} abstracts an object point cloud into a wireframe by proposing, pruning, and linking corner candidates, while LC2WF~\cite{luo2022lc2wf} predicts building junctions and connectivity from a triangulated 3D line cloud.
Attention~\cite{vaswani2017attention} instead allows the output to be cast as a set: HEAT~\cite{chen2022heat} classifies candidate edges into a planar graph and RoomFormer~\cite{yue2023roomformer} decodes room polygons in parallel, both building on the unordered set matching of DETR~\cite{carion2020detr}, studied also in Set Transformer~\cite{lee2019settransformer} and Slot Attention~\cite{locatello2020slot}.
Our approach also represents vertices as a fixed set of learned slots, but the decoder is an iterative diffusion generation instead of a single feed-forward pass.

\noindent
\textbf{Generative models for 3D structures.}
The two main approaches to conditional 3D structure generation are diffusion and flow matching.
Diffusion models~\cite{ho2020ddpm,song2021score} generate data by learning to reverse a gradual noising process while flow matching methods~\cite{lipman2022flow,liu2023rectified} learn a continuous velocity field. %
Such generators have been applied to 3D point clouds~\cite{luo2021dpm} and, more recently, to building geometry, but in the overhead regime rather than to ground-level wireframes.
The most similar to our method is EdgeDiff~\cite{liu2025edgediff}, which generates a roof wireframe by denoising a set of parameterized edges with a conditional diffusion model, reporting state-of-the-art results on Building3D~\cite{wang2023building3d}.
GREO~\cite{liu2026edges} improves edge-based reconstruction through dense, group-relative supervision of edge proposals.
RoofDiffusion~\cite{lo2024roofdiffusion} completes a roof height field and uses curated building footprints as guidance, though its footprint-free variant (No-FP RoofDiffusion) relaxes this requirement.
Both operate on dense top-view scans.
EdgeDiff moreover diffuses a set of parameterized edges rather than an explicit vertex set, whereas our method denoises a fixed set of 3D vertex slots -- jointly predicting their positions, validity, and pairwise edges -- from a sparse, semantically enriched street-level scene.
Our denoiser is based on the DiT architecture~\cite{peebles2023dit} and the flow-matching objective~\cite{lipman2022flow}.
To our knowledge, this is the first flow-matching generative set model applied to ground-level roof-wireframe reconstruction from sparse SfM.

\noindent
\textbf{Aerial roof reconstruction.}
Most roof-specific reconstructions are based on overhead data captured by aircraft, drones, or satellites, where the roof is fully visible and densely sampled.
Classical pipelines such as PolyFit~\cite{nan2017polyfit} fit planar primitives to dense point clouds and select an intersection of them into a watertight polygonal model, assuming clean, near-planar roof scans.
Learned methods~\cite{qi2017pointnet,qi2017pointnetpp,zhao2021pointtransformer} predict the roof structure directly from the scan, typically with point-based backbones that consume unordered points.
Point2Roof~\cite{li2022point2roof} regresses the roof corners and edges from aerial LiDAR scans with a PointNet++~\cite{qi2017pointnetpp} backbone.
PBWR~\cite{huang2024pbwr} regresses parametric edges from aerial LiDAR with a transformer and no explicit corner stage.
Both are trained and evaluated on Building3D~\cite{wang2023building3d}, which provides $160$k buildings with wireframe annotations from airborne LiDAR over $16$ cities.
These methods require an aerial, top-view scan in which the full roof is observed, making them difficult to use.
Our method targets the opposite regime: a sparse ground-level reconstruction assembled from street-level images, in which large parts of the roof are never seen.

\noindent
\textbf{Aerial and wireframe datasets}
Datasets for roof reconstruction are almost exclusively aerial.
Building3D~\cite{wang2023building3d} and RoofN3D~\cite{wichmann2018roofn3d} provide roof point clouds and wireframes from airborne LiDAR.
General wireframe parsing is instead studied on images, for example the Wireframe dataset~\cite{huang2018wireframe} of human-labeled junctions and line segments.
Aerial wireframes are scored by corner and edge F1, image parsers by structural average precision.

\noindent
\textbf{Ground-level roof reconstruction.}
Reconstructing a roof structure from ground-level imagery removes the need for an aerial platform: the input is images taken from the street with a consumer camera.
The HoHo data set~\cite{s23dr2026} targets this setting, describing each house by a sparse SfM reconstruction by COLMAP~\cite{schonberger2016sfm} point cloud and estimated monocular depth and two different semantic segmentation. %
There are no RGB images.
Submissions are ranked by the Hybrid Structure Score (HSS)~\cite{langerman2025hss}, a permutation-invariant harmonic mean of vertex F1 and edge volumetric IoU.
Because the task is recent and its inputs are non-standard, only a few methods address it and no comparable public benchmark exists.
\cite{skvrna2025s23dr} extracts vertex candidates from the point cloud using semantic segmentations, then classifies the candidate vertices and edges with two PointNet-style~\cite{qi2017pointnet} networks operating on local patches.
Compared to \cite{skvrna2025s23dr}, WireDiT generates the vertex set directly in metric space, rather than requiring every vertex to first appear as a point-cloud candidate.
Other methods use DETR-style set prediction: a transformer encoder-decoder for edge prediction~\cite{hanning2026edge} and WireframeDETR, which predicts edges directly on the 3D point cloud~\cite{khanal2026s23dr}.
Our method is not DETR-based, but uses a diffusion-based iterative decoder to generate the vertex set and edges jointly.

%% file: paper/sections/03_method.tex
\section{Method}
\label{sec:method}

WireDiT preprocesses SfM points, scale-fitted depth, camera centers, and
per-view semantics into a normalized semantic point cloud (\cref{sec:stage1}),
which a scene encoder maps to a fixed set of scene tokens
(\cref{sec:scene_encoder}). The wireframe is represented by vertex \emph{slots},
each only a 3D location. A flow-matching DiT predicts their velocities,
validity, and pairwise edge logits, and integrating the velocities moves them onto
the predicted wireframe (\cref{sec:denoiser}). Training combines coordinate,
validity, and edge losses (\cref{sec:supervision}). Inference runs a global
then a hull-cropped stage and merges several trajectories into a consensus
wireframe (\cref{sec:stage2}).

\input{paper/figures/fig_encoder}
\input{paper/figures/fig_denoiser}
\input{paper/figures/fig_pipeline}

\subsection{Semantic Scene Representation}
\label{sec:stage1}

The scene is a point cloud
$P=\{p_j\}_{j=1}^{N}$ that merges SfM points, depth-unprojected points, and
camera centers. The depth-unprojected points come from scale-fitted monocular
depth maps aligned to the SfM reconstruction. We first place the scene in a
canonical frame: coordinates are centered by the per-axis median of the SfM
cloud and divided by a robust $95$th-percentile radius.

Each point is lifted to a feature vector
\begin{equation}
\begin{aligned}
\hat{p}_j = \big[\, &\hat{x}_j,\ \gamma(\hat{x}_j),\ \mathbf{e}^{\text{typ}},\
\mathbf{e}^{\text{ges}}_1,\mathbf{e}^{\text{ges}}_2,\ \mathbf{e}^{\text{ade}},\
c^{\text{geo}}_j,c^{\text{sem}}_j, \mathbf{e}^{\text{rgb}}\,\big]
\end{aligned}
\end{equation}

concatenating the following: the normalized coordinate $\hat{x}_j$ and its sinusoidal
encoding $\gamma(\cdot)\in\mathbb{R}^{48}$, a learned source-type
embedding $\mathbf{e}^{\text{typ}}\in\mathbb{R}^{16}$ over
$\{\text{SfM},\text{depth},\text{camera}\}$; top-1 and top-2 Gestalt segmentation class
embeddings $\mathbf{e}^{\text{ges}}_{1,2}\in\mathbb{R}^{12}$; an ADE20k~\cite{zhou2017ade20k} segmentation
embedding $\mathbf{e}^{\text{ade}}\in\mathbb{R}^{8}$;
geometric and semantic confidence scalars
$c^{\text{geo}}_j,c^{\text{sem}}_j$; and a small MLP lift of RGB when available.
Semantics are added offline during preprocessing of the scene: SfM
points are projected into every posed view and assigned a majority Gestalt/ADE
label over a $3\times3$ neighborhood, depth points inherit their source pixel's
label, and camera centers use a separate class.

\paragraph{Tiered sampling.}
Stage~1 uses a fixed budget of $8192$ points, split evenly between
SfM/camera and depth. Both halves are filled in the same tier order: Tier~1
Gestalt classes first, then Tier~2 Gestalt classes gated by an ADE20k
building/house label, drawing randomly within each tier. The SfM half
additionally reserves the camera centers ahead of Tier~1 and, if the budget is
still short, tops up from the remaining SfM points. Tier~1 contains the most
direct roof-wireframe cues: roof apexes, eave and flashing endpoints, and the
eave, ridge, rake, and valley lines. Tier~2 contains weaker but still structural
roof and building cues, such as hips, fascia, flashing,
transition lines, and ground lines. The full $28$-class taxonomy and its tier
assignment are listed in Suppl.
Stage~2 uses the same per-point features but samples uniformly at random
without tiers, inside the Stage~1 hull crop, with a $16384$-point budget again
split evenly between SfM and depth points.

\subsection{Scene Encoder}
\label{sec:scene_encoder}

The encoder (\cref{fig:encoder}) is Perceiver-style~\cite{jaegle2021perceiver}.
A two-layer MLP lifts each $\hat{p}_j$ to a token $h_j\in\mathbb{R}^{d}$; two
self-attention layers then contextualize all $n$ points, so each
token attends to the whole scene, similarly to transformer point-cloud
backbones~\cite{guo2021pct,yu2022pointbert}. We pool these features into a fixed set of $m=1024$ scene
tokens through cross-attention. Pooling queries are
\emph{anchored to real scene points} rather than being free learned latents. We
select anchors $A=\{a_i\}_{i=1}^{m}\subset P$ by masked farthest-point
sampling: FPS is restricted to the priority Gestalt classes with the first seed randomized.
Each query is $q_i = q^{\text{learn}}_i + W_a\,\gamma(a_i)$,
i.e.\ a learned vector offset by the sinusoidal encoding of its anchor location, analogous to grounding generation with explicit spatial
tokens~\cite{li2023gligen}. The $m$ queries cross-attend to all input
tokens. No points are discarded, and relevance is learned through attention. Next, two self-attention layers refine the pooled tokens jointly. The encoder returns the scene tokens $Z=\{z_i\}$ together with
their anchor coordinates $\{a_i\}$, which together form the conditioning
$\mathcal{C}=\{(z_i,a_i)\}$.

\subsection{Vertex-Slot Flow Denoiser}
\label{sec:denoiser}

The denoiser (\cref{fig:denoiser}) is a DiT-style
transformer~\cite{peebles2023dit} over the $K=64$ vertex slots. Its inputs are
the current slot positions $X_t\in\mathbb{R}^{K\times3}$, a flow time
$t\in[0,1]$, and the scene tokens $\mathcal{C}=\{(z_m,a_m)\}$. Each slot
position is converted to a token by projecting the 3D coordinate together with
its sinusoidal position encoding. A sinusoidal embedding of $t$ is passed through
an MLP and used both as a time token and as the conditioning vector for the
transformer blocks.

Before cross-attention, each scene token is given its anchor position again by
adding a projected sinusoidal encoding of $a_m$. The conditioning sequence
therefore contains one time token followed by $1024$ scene tokens that carry both
contextual scene evidence and explicit metric location. Each of the $12$ blocks
then applies self-attention over the slots, cross-attention to this conditioning
sequence, and a feed-forward MLP. All three sub-layers are modulated by
AdaLN-Zero~\cite{peebles2023dit}: the time vector predicts their scale and shift
parameters, initialized so each block starts close to the identity.

After the final block, lightweight heads predict the outputs needed to decode
a wireframe. A velocity head gives $v_i\in\mathbb{R}^3$ for each slot, a validity
head predicts whether the slot should be kept as a vertex, and an edge head
scores every unordered slot pair.

\paragraph{Flow-matching objective.}
We train with the linear interpolant~\cite{lipman2022flow,liu2023rectified}.
For a slot with prior sample $x_0$ and clean target $x_1$,
\begin{equation}
  x_t = (1-t)\,x_0 + t\,x_1, \qquad
  v^\star = x_1 - x_0 ,
  \label{eq:interp}
\end{equation}
and the network predicts the constant velocity
$v^\star$. The initialization $x_0$ is sampled from scene evidence
(\cref{sec:stage2}), so generation starts from plausible vertex locations rather
than isotropic Gaussian noise. At inference we use $T{=}50$ Euler steps. At step
$i$, with $t_i=i/T$, the denoiser predicts a velocity $v_i$, and we update
\begin{equation}
  X^{(i+1)} = X^{(i)} + \tfrac{1}{T}v_i,
  \label{eq:euler}
\end{equation}
from $X^{(0)}=X_0$ to $X^{(T)}\!\approx\!X_1$. Only positions are iteratively updated. 
The validity and edge logits are predicted once from the final state, and a slot is kept iff its
validity probability exceeds $0.5$, an edge iff $e_{ij}>0$ among kept slots.

\subsection{Permutation-Invariant Supervision}
\label{sec:supervision}

Slots are exchangeable, so we resolve their assignment to the ground-truth
vertices by Hungarian matching. Crucially, we match on the \emph{initialization}
$X_0$ rather than on a network prediction, optimal linear matching yields a stable target because $X_0$ already samples plausible
vertex locations from the scene. Matched slots take their GT vertex as $x_1$ and
label $y_i{=}1$ (real); unmatched slots are null, with $y_i{=}0$ and target
$x_1{=}x_0$ (zero velocity). Training uses two coordinate losses: a flow loss on
the predicted velocity and an endpoint loss on the target position reconstructed
from that velocity. The endpoint term directly sharpens the final coordinates,
complementing the velocity regression. We add a validity classification loss for
real versus null slots and a pairwise edge classification loss over matched real
slots. The final objective is a weighted sum of these flow, endpoint, validity,
and edge terms,
$\mathcal{L} = \mathcal{L}_{\text{flow}}
+ 0.5\,\mathcal{L}_{\text{end}}
+ 0.2\,\mathcal{L}_{\text{valid}}
+ 0.2\,\mathcal{L}_{\text{edge}}$.

\subsection{Two-Stage Reconstruction and Consensus}
\label{sec:stage2}

\paragraph{Global stage.}
Stage~1 runs the generator on the normalized subsampled scene. We initialize $X_0$ by
importance-sampling scene points, with small Gaussian jitter, so slots begin near
likely vertex locations. During inference, we keep the scene-guided draw but add
no Gaussian noise. This is the only stochastic draw. The $50$-step ODE then
localizes a coarse roof wireframe in the complete scene.

\paragraph{Cropped refinement.}
Stage~2 crops around the Stage~1 wireframe by inflating its convex hull with a
small metric margin ($0.5\,$m), then resamples a denser point cloud inside the
crop. This removes far-field clutter while preserving roof evidence. Each backed
slot starts exactly from its re-normalized Stage~1 position, and any unbacked
slot falls back to the same scene-guided draw. A second $50$-step ODE produces
the refined vertices and edges.

\paragraph{Multi-sample consensus.}
During inference we run $\rho{=}16$ stochastic trajectories. Stage~2 uses one crop
from the union of their Stage~1 vertices, encodes it once, and batches all
refinements over the shared scene tokens. We select the medoid sample under a
symmetric wireframe distance that combines Hungarian-matched vertex error with
edge IoU. To reduce coordinate variance, each medoid vertex is averaged with
matching vertices from the other samples within $\tau{=}0.5\,$m. The topology is
left unchanged: edges are taken directly from the medoid run.

%% file: paper/figures/fig_encoder.tex
\providecommand{\tensorann}[1]{{\scalebox{0.55}{\footnotesize #1}}}

\begin{figure*}[!h]
\vspace{-15pt}
\centering
\resizebox{0.9\textwidth}{!}{%
\begin{tikzpicture}[node distance=7mm and 7mm]
\node[data] (xyz) {normalized, subsampled\\$xyz$};
\node[data,right=of xyz] (sem) {type, Gestalt\\ADE, confidences};
\node[module,right=of sem] (lift) {feature MLP\\point tokens};
\node[attn,right=of lift] (full) {$2\times$ self-attention\\over all points};
\node[attn,right=of full] (pool) {anchored pooling tokens\\cross-attend to\\point tokens};
\node[module,above=of pool] (anchors) {scene-anchored\\scene tokens};
\node[attn,right=of pool] (refine) {$2\times$ self-attention\\over scene tokens};
\node[pred,right=of refine] (out) {1024 scene tokens};
\node[below=0.6mm of xyz,inner sep=0pt] {\tensorann{$B\times N\times3$}};
\node[below=0.6mm of sem,inner sep=0pt] {\tensorann{$N$ per-point records}};
\node[below=0.6mm of lift,inner sep=0pt] {\tensorann{$B\times N\times d$}};
\node[below=0.6mm of pool,inner sep=0pt] {\tensorann{$B\times M\times d$}};
\node[right=0.6mm of anchors,inner sep=0pt] {\tensorann{anchors: $B\times M\times3$}};
\node[below=0.6mm of out,inner sep=0pt] {\tensorann{$B\times M\times d$}};
\draw[arr] (xyz) -- (sem);
\draw[arr] (sem) -- (lift);
\draw[arr] (lift) -- (full);
\draw[arr] (full) -- (pool);
\draw[arr] (anchors) -- (pool);
\draw[arr] (pool) -- (refine);
\draw[arr] (refine) -- (out);
\end{tikzpicture}}
\vspace{-5pt}
\caption{Scene encoder. Per-point geometric and semantic features are encoded
into point tokens and pooled into 1024 scene tokens anchored at sampled scene
points. Here, $B$ is the batch size, $N$ is the number of input points, $M$ is
the number of scene tokens, and $d$ is the feature dimension.}
\label{fig:encoder}
\end{figure*}
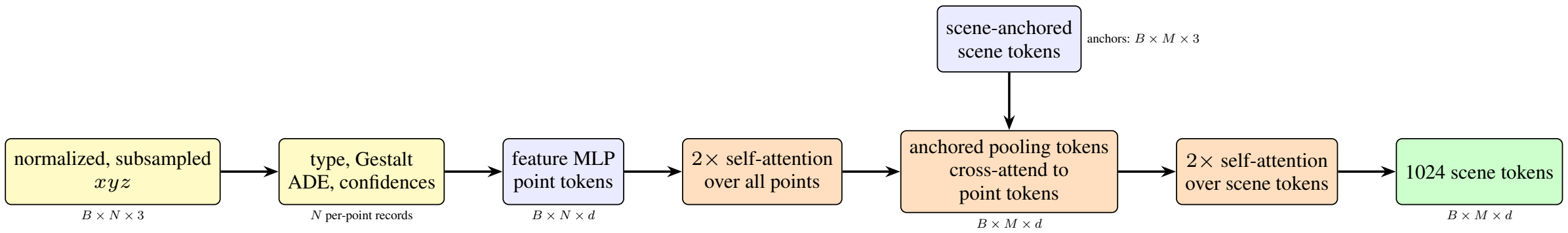

%% file: paper/figures/fig_denoiser.tex
\providecommand{\tensorann}[1]{{\scalebox{0.55}{\footnotesize #1}}}

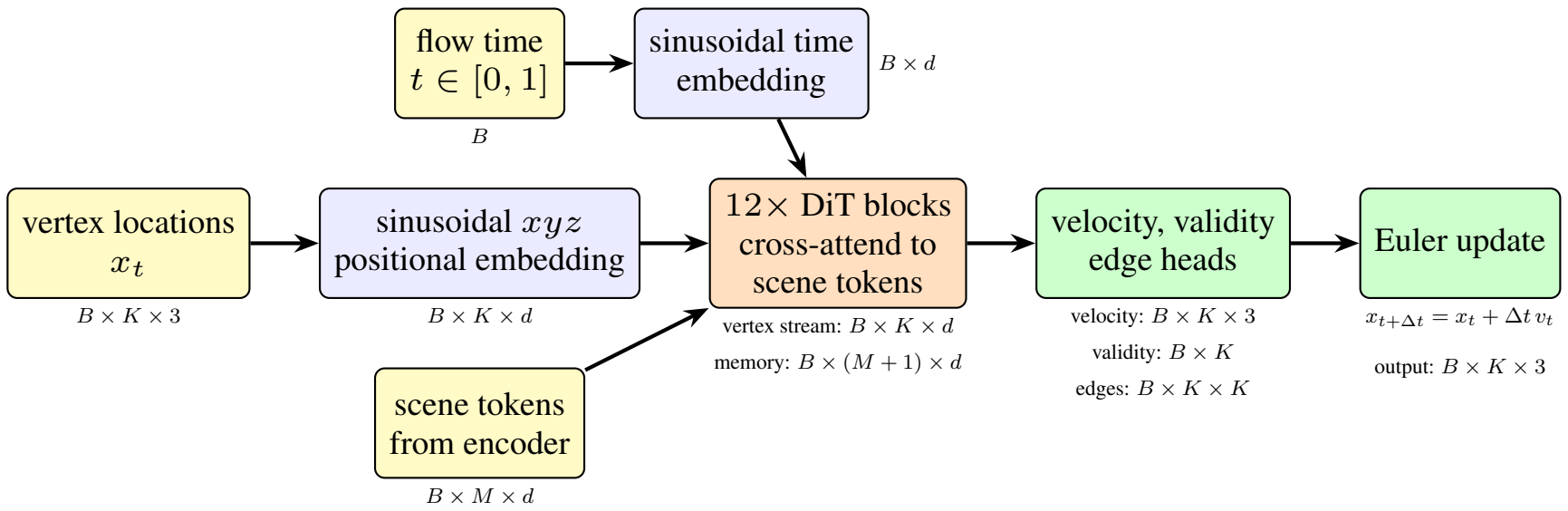
\begin{figure*}[t]
\vspace{-15pt}
\centering
\resizebox{0.65\textwidth}{!}{%
\begin{tikzpicture}[node distance=5mm and 5mm, every node/.append style={font=\footnotesize}]
\node[data] (slots) {vertex locations\\$x_t$};
\node[module,right=of slots] (slotemb) {sinusoidal $xyz$\\positional embedding};
\node[data,above=of slotemb] (time) {flow time\\$t\in[0,1]$};
\node[module,right=of time] (temb) {sinusoidal time\\embedding};
\node[data,below=of slotemb] (scene) {scene tokens\\from encoder};
\node[attn,right=of slotemb] (block) {$12\times$ DiT blocks\\cross-attend to\\scene tokens};
\node[pred,right=of block] (heads) {velocity, validity\\edge heads};
\node[pred,right=of heads] (step) {Euler update};
\node[below=0.6mm of slots,inner sep=0pt] {\tensorann{$B\times K\times3$}};
\node[below=0.6mm of slotemb,inner sep=0pt] {\tensorann{$B\times K\times d$}};
\node[below=0.6mm of time,inner sep=0pt] {\tensorann{$B$}};
\node[right=0.6mm of temb,inner sep=0pt] {\tensorann{$B\times d$}};
\node[below=0.6mm of scene,inner sep=0pt] {\tensorann{$B\times M\times d$}};
\node[below=0.6mm of block,inner sep=0pt,align=center] {\tensorann{vertex stream: $B\times K\times d$}\\[-2pt]
  \tensorann{memory: $B\times(M+1)\times d$}};
\node[below=0.6mm of heads,inner sep=0pt,align=center] {\tensorann{velocity: $B\times K\times3$}\\[-2pt]
  \tensorann{validity: $B\times K$}\\[-2pt]
  \tensorann{edges: $B\times K\times K$}};
\node[below=0.6mm of step,inner sep=0pt,align=center] {\tensorann{$x_{t+\Delta t}=x_t+\Delta t\,v_t$}\\[1pt]
  \tensorann{output: $B\times K\times3$}};
\draw[arr] (slots) -- (slotemb);
\draw[arr] (slotemb) -- (block);
\draw[arr] (time) -- (temb);
\draw[arr] (temb) -- (block);
\draw[arr] (scene) -- (block);
\draw[arr] (block) -- (heads);
\draw[arr] (heads) -- (step);
\end{tikzpicture}}
\vspace{-5pt}
\caption{Vertex denoiser. A DiT~\cite{peebles2023dit} updates 64 vertex
locations over flow time, conditioned on time and scene tokens, while predicting
velocity, validity, and pairwise edges. Here, $B$ is the batch size, $K$ is the
number of vertex slots, $M$ is the number of scene tokens, and $d$ is the
feature dimension.}
\vspace{-10pt}
\label{fig:denoiser}
\end{figure*}

%% file: paper/figures/fig_pipeline.tex
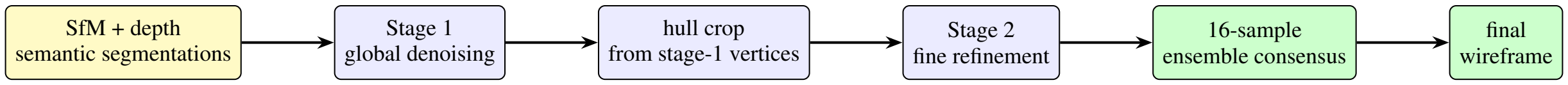
\begin{figure*}[t]
\centering
\resizebox{0.92\textwidth}{!}{%
\begin{tikzpicture}[node distance=10mm and 10mm]
\node[data] (raw) {SfM + depth\\semantic segmentations};
\node[module,right=of raw] (s1) {Stage 1\\global denoising};
\node[module,right=of s1] (crop) {hull crop\\from stage-1 vertices};
\node[module,right=of crop] (s2) {Stage 2\\fine refinement};
\node[pred,right=of s2] (ens) {16-sample\\ensemble consensus};
\node[pred,right=of ens] (out) {final\\wireframe};
\draw[arr] (raw) -- (s1);
\draw[arr] (s1) -- (crop);
\draw[arr] (crop) -- (s2);
\draw[arr] (s2) -- (ens);
\draw[arr] (ens) -- (out);
\end{tikzpicture}}
\caption{Two-stage pipeline. Stage 1 predicts a coarse global vertex set from
the full scene. Stage 2 crops around the predicted hull and refines stage-1
slots. The ensemble fuses multiple stochastic predictions into one consensus
wireframe.}
\vspace{-10pt}
\label{fig:pipeline}
\end{figure*}

%% file: paper/sections/04_experiments.tex
\section{Experiments}
\label{sec:experiments}

\subsection{Experimental Setup}
\label{sec:setup}

\paragraph{Dataset.}
Our primary benchmark is HoHo~\cite{s23dr2026}. We additionally use
Building3D~\cite{wang2023building3d} to validate broader applicability.
The public HoHo release (\texttt{hoho22k\_2026\_trainval}) provides $\approx\!22{,}000$ training
and $172$ validation scenes, each a distinct residential building. For privacy
reasons the raw RGB images are not released; each scene is instead described by a sparse 3D point cloud
($\approx\!40{,}000$ SfM points) with camera poses and intrinsics; per-view scale-fitted monocular depth
maps; per-view semantic segmentations from a roof-specific Gestalt taxonomy and
the general-purpose ADE20k~\cite{zhou2017ade20k} classes; and the ground-truth 3D
wireframe for supervision.

Roofs range from simple gable and hip to mansard, multi-gable, and articulated
structures, with wireframes containing $\approx\!6$--$36$ vertices (mean $22$)
and only $4$--$22$ views per scene (mean $9$); some ground-truth wireframes are
also offset or mis-scaled.

Building3D~\cite{wang2023building3d} contains aerial LiDAR point clouds and annotated roof wireframes.
We use its Tallinn set: WireDiT is trained on its $29{,}347$ training
buildings and evaluated on its $3{,}472$ test buildings. As the set doesn't include a validation set, we created it by taking 10\% of the training samples, resulting in $3{,}271$ validation buildings.

\input{paper/tables/tab_main_results}
\input{paper/tables/tab_building3d_tallinn}

\paragraph{Metric.}
On HoHo, predictions are evaluated by the Hybrid Structure Score (HSS)~\cite{langerman2025hss}, the harmonic mean of a
vertex term and an edge term,
\begin{equation}
\mathrm{HSS} \;=\;
\frac{2\,F_1^{\mathrm{vtx}}\,\mathrm{IoU}_E}
     {F_1^{\mathrm{vtx}} + \mathrm{IoU}_E},
\label{eq:hss}
\end{equation}
whose two parts follow the corner and edge metrics
of~\cite{langerman2025hss}. $F_1^{\mathrm{vtx}}$ (Corner~F1) matches predicted to
ground-truth corners and counts a prediction correct when it lies within a
metric radius of a ground-truth corner. $\mathrm{IoU}_E$ (Edge~IoU) is a
volumetric edge intersection-over-union that represents each wireframe as a set
of fixed-radius cylinders around its edges and measures the IoU between the two
cylinder sets.

On Building3D, we follow the official protocol~\cite{wang2023building3d} and
report Wireframe Edit Distance (WED), Average Corner Offset (ACO), and
precision, recall, and F1 for corners (CP, CR, CF1) and edges (EP, ER, EF1).
Lower WED and ACO are better, higher values are better for all other metrics.

\paragraph{Implementation details.}
The two-stage pipeline has $68$M parameters, $34$M per stage
($d{=}320$, $10$ heads, $12$ denoiser blocks, $1024$ scene tokens). Each stage
was trained for $2000$ epochs on $4{\times}$H200 GPUs with DDP for $24$ hours,
using bf16 autocast, bf16-compressed all-reduce, fused AdamW~\cite{loshchilov2017decoupled},
gradient clipping at $1.0$, and a $1000$-step warmup followed by cosine decay.
The per-GPU batch size was $32$ (global batch $128$) at peak learning rate
$5\cdot10^{-4}$. Stage~2 uses the same model size and hull-cropped scenes
initialized from Stage~1 predictions with added Gaussian noise. We remove $115$
training scenes whose preprocessing sanity score fell below $\mathrm{HSS}{=}0.05$.
Examples of the removed samples are provided in Suppl.

At inference we run $50$ sampling steps in both stages, and
\cref{tab:experiments} reports the end-to-end runtime together with its
per-stage breakdown on a single A100. Unless noted, our
ablations are reported on the $172$-scene validation split, while the headline
comparison in \cref{tab:main_results} additionally reports the public and
private test leaderboards used for the official ranking.

\subsection{Comparison with the State of the Art}
\label{sec:sota}

\cref{tab:main_results} reports independently validated results on the
HoHo~\cite{s23dr2026} dataset across all three evaluation splits. Neither test
split is released to the participants: for both, the inputs and the ground-truth
wireframes are withheld, and predictions are scored by the organizers on their
side. What separates the two is the feedback they give during development. The
public test split is scored on every submission and its score is returned
immediately, so it stays visible throughout development and a method can be
iterated against it. The private test split is scored only once per method, on a
single final submission, and its score is revealed only after the evaluation
closes. It therefore offers no feedback loop to tune against and measures
generalization to entirely unseen real-world captures.

Our method ranks first on every split: on the private test set it achieves the
best overall HSS ($0.6542$) and the best corner F1 ($0.7907$).
The same holds on the public test set ($0.6068$ vs.\ $0.6067$) and on the
validation set ($0.5025$ vs.\ $0.4845$); only in edge IoU does
Hanning~\etal\ score slightly better on both test sets ($0.5779$ vs.\ $0.5665$
private; $0.5375$ vs.\ $0.5252$ public), which is consistent with their
edge-centric formulation. Our generative set-prediction approach localizes
corners more accurately, giving the higher final HSS. The near-identical public
HSS values are consistent with every top method having been iterated against the
continuously visible public score, whereas on the once-scored private split,
which no method could tune against, our margin is clearer ($0.6542$ vs.\
$0.6476$).

As a secondary evaluation, we test WireDiT on the Tallinn subset of
Building3D~\cite{wang2023building3d}. As shown in
\cref{tab:building3d_tallinn}, WireDiT improves over EdgeDiff+GREO~\cite{liu2026edges} in both
distance measures, reducing WED from $0.225$ to $0.216$ and ACO from
$0.22\,$m to $0.17\,$m. It also achieves substantially higher corner recall
($0.84$) and corner F1 ($0.90$). EdgeDiff+GREO retains the highest corner
precision and a small advantage in edge precision, where WireDiT achieves similar results in edge recall and F1.
Additional qualitative examples on the Building3D Tallinn test and validation
sets are provided in the supplementary material.

The Building3D results show that WireDiT's point-anchored encoder and vertex-slot denoiser generalize beyond ground-level captures, operating directly on cleaner aerial LiDAR without the HoHo-specific input construction or Stage~2 refinement.

\subsection{Pipeline Component Analysis}
\label{sec:pipeline_analysis}

\input{paper/tables/tab_experiments}

\cref{tab:experiments} isolates the contribution of each inference stage. The
global Stage~1 pass already captures most of the roof layout, while the
hull-cropped Stage~2 pass improves HSS by focusing the encoder on denser local
roof evidence. The final $16$-sample consensus gives the best score by selecting
a medoid reconstruction and stabilizing vertex positions across stochastic
trajectories, while sharing the Stage~2 crop and encoding across samples.
In contrast, \cref{tab:main_results} reports the single submitted run.
Inference-time HSS convergence and the full variance analysis are provided in
the supplementary material.

\subsection{Ablation Studies}
\label{sec:ablations}

We ablate the main design choices of the encoder and its input representation.
Unless stated otherwise, every ablation uses the same configuration, the same
$4{\times}$H200 training setup, dataset, batch size, and $2000$-epoch schedule.

\paragraph{Input sampling.}
We ablate how the Stage~1 point budget is constructed
(\cref{fig:input_feature_ladder_convergence_ablations,tab:input_sampling_ablation}):
the default \emph{priority} cache fills it by the semantic tiers of
\cref{sec:stage1}, \emph{random} drops the tiering, and \emph{voxel} adds a
$10\,$cm thinning pass first.

\input{paper/figures/fig_input_and_feature_ladder_ablation_compact}
\input{paper/tables/tab_input_sampling_ablation}

The samplers differ mainly in convergence speed, priority being slightly faster,
while the final score is largely unaffected.

\paragraph{Per-point features.}
We next isolate the value of the per-point encoder features
(\cref{fig:input_feature_ladder_convergence_ablations,tab:feature_ladder_ablation}). Rungs f0--f3
use the same random point cache and differ only by zero-masking inactive feature
channels: geometry-only input (xyz, positional encoding, and point type), then
RGB, then ADE20k semantics, and finally Gestalt roof semantics. The f4 rung is
the full baseline setting, adding scalar confidence features on top.

\input{paper/tables/tab_feature_ladder_ablation}

\input{paper/figures/fig_denoising_frames}
\input{paper/figures/fig_qualitative_comparison}

Geometry alone already carries most of the signal (HSS $0.3962$), and RGB adds
$0.0272$. ADE20k semantics give no measurable gain over RGB (f2 $0.4224$ vs.\ f1
$0.4234$), whereas Gestalt roof semantics give the largest semantic gain
($0.4729$), confirming that roof-specific labels are far more task-aligned than
general scene categories. Confidence scalars add a smaller final gain.

\paragraph{Sensitivity to semantic inputs.}
Gestalt semantics give the largest input gain, so WireDiT benefits directly
from a good roof segmentation. We use the segmentations provided with HoHo.
Applying WireDiT to new captures requires a roof-specific segmentation model.
Without any semantics, the geometry-only rung f0 still reaches HSS $0.3962$,
which gives a reference point when segmentations are unavailable.

\paragraph{Scene-token anchoring.}
We test whether the pooled scene tokens should remain anchored to selected input
points or be replaced by unconstrained learned scene tokens
(\cref{fig:scene_token_convergence_ablations,tab:scene_anchor_ablation}).

\input{paper/tables/tab_scene_anchor_ablation}

Removing scene anchors costs $0.11$ HSS ($0.3639$ vs.\ $0.4772$). Learned tokens
recover some capacity late in training, but the gap shows that fixed point
anchors provide an important spatial prior, grounding each scene token at a
concrete, structurally relevant location instead of asking the network to learn
its placement from scratch.

\paragraph{Scene-token count.}
Finally we ablate the number of pooled scene tokens used by the encoder
(\cref{fig:scene_token_convergence_ablations,tab:token_count_ablation}). The $1024$-token
model is the full baseline.

\input{paper/figures/fig_token_count_ablation_compact}
\input{paper/tables/tab_token_count_ablation}

Even $64$ tokens remain competitive (HSS $0.4585$), indicating that a coarse
pooled summary already captures the dominant roof structure. $256$ tokens improve
on that but stay below the $1024$-token baseline ($0.4657$ vs.\ $0.4772$) while
slightly exceeding it in edge IoU, and $2048$ tokens give no further gain under
the same schedule at a higher attention cost.

\subsection{Qualitative Results}
\label{sec:qualitative}

\cref{fig:denoising_frames} visualizes the flow-matching trajectory for a
representative scene. The vertex slots begin as a diffuse cloud sampled from the
scene points and progressively contract onto the roof corners as the ODE is
integrated, with edges emerging once the corners stabilize. The two-stage design
is visible in the trajectory: Stage~1 fixes the global roof layout, and Stage~2
sharpens corner positions within the cropped support.
\cref{fig:qualitative_main} compares WireDiT with Hanning~\etal~\cite{hanning2026edge}.
WireDiT usually recovers the main roof layout more completely, while
Hanning~\etal sometimes align individual edges more precisely, consistent with
their edge-focused formulation and higher edge IoU (\cref{tab:main_results}).
Comparisons on the first 12 validation scenes, 11 challenging and failure
cases, and six additional denoising trajectories are provided in the
supplementary material.

%% file: paper/tables/tab_main_results.tex
\begin{table*}[t]
\centering
\small
\begin{tabular}{l c ccc ccc}
\toprule
 & Val & \multicolumn{3}{c}{Public} & \multicolumn{3}{c}{Private} \\
\cmidrule(lr){2-2}\cmidrule(lr){3-5}\cmidrule(lr){6-8}
Method & HSS $\uparrow$ & HSS $\uparrow$ & F1 $\uparrow$ & IoU $\uparrow$ & HSS $\uparrow$ & F1 $\uparrow$ & IoU $\uparrow$ \\
\midrule
\textit{Ours} & \textbf{0.5025} & \textbf{0.6068} & \textbf{0.7351} & 0.5252 & \textbf{0.6542} & \textbf{0.7907} & 0.5665 \\
Hanning et al.~\cite{hanning2026edge} & 0.4845 & 0.6067 & 0.7113 & \textbf{0.5375} & 0.6476 & 0.7506 & \textbf{0.5779} \\
Khanal~\cite{khanal2026s23dr} & -- & 0.5746 & 0.6639 & 0.5156 & 0.6060 & 0.6955 & 0.5451 \\
Chelani~\dag & -- & 0.5377 & 0.6119 & 0.489 & 0.5743 & 0.6407 & 0.5296 \\
Shokha~\dag & -- & 0.5009 & 0.5546 & 0.4667 & 0.5388 & 0.5899 & 0.5062 \\
Ivanyshyn et al.~\dag & -- & 0.4844 & 0.5298 & 0.4583 & 0.5157 & 0.5558 & 0.4913 \\
Juric et al.~\dag & -- & 0.4824 & 0.5411 & 0.4484 & 0.5152 & 0.5721 & 0.4798 \\
Moliashcha~\dag & -- & 0.4815 & 0.5187 & 0.4627 & 0.5152 & 0.5721 & 0.4798 \\
\bottomrule
\end{tabular}
\caption{Comparison with state-of-the-art methods on the HoHo~\cite{s23dr2026} dataset. HSS is the main ranking metric, F1 and IoU are its vertex
and edge terms respectively. \dag~denotes that method is not yet published, to the best of our knowledge. }
\label{tab:main_results}
\end{table*}

%% file: paper/tables/tab_building3d_tallinn.tex
\begin{table*}[t]
\centering
\small
\setlength{\tabcolsep}{5pt}
\begin{tabular}{l cc ccc ccc}
\toprule
& \multicolumn{2}{c}{Distance} & \multicolumn{3}{c}{Corner} & \multicolumn{3}{c}{Edge} \\
\cmidrule(lr){2-3}\cmidrule(lr){4-6}\cmidrule(lr){7-9}
Method & WED $\downarrow$ & ACO (m) $\downarrow$ & CP $\uparrow$ & CR $\uparrow$ & CF1 $\uparrow$ & EP $\uparrow$ & ER $\uparrow$ & EF1 $\uparrow$ \\
\midrule
EdgeDiff~\cite{liu2025edgediff} & 0.255 & 0.22 & 0.98 & 0.74 & 0.84 & \textbf{0.92} & 0.70 & 0.79 \\
EdgeDiff+GREO~\cite{liu2026edges} & 0.225 & 0.22 & \textbf{0.99} & 0.76 & 0.86 & \textbf{0.92} & \textbf{0.75} & \textbf{0.82} \\
\textit{WireDiT (ours)} & \textbf{0.216} & \textbf{0.17} & 0.97 & \textbf{0.84} & \textbf{0.90} & 0.91 & \textbf{0.75} & \textbf{0.82} \\
\bottomrule
\end{tabular}
\caption{Comparison on the Building3D~\cite{wang2023building3d} Tallinn test subset. We report all distance, corner, and edge metrics used by EdgeDiff~\cite{liu2025edgediff} and GREO~\cite{liu2026edges}. Best results are shown in bold.}
\label{tab:building3d_tallinn}
\vspace{-10pt}
\end{table*}

%% file: paper/tables/tab_experiments.tex
\begin{table}[t]
\centering
\footnotesize
\setlength{\tabcolsep}{3pt}
\resizebox{\columnwidth}{!}{%
\begin{tabular}{@{}lccccc@{}}
\toprule
Configuration & Val. HSS & Preproc. & Stage 1 & Stage 2 & Total \\
\midrule
Stage 1 & $0.4735\pm0.0017$ & 2.56s & 0.58s & -- & 3.14s \\
Stage 1 + Stage 2 & $0.4988\pm0.0017$ & 2.56s & 0.57s & 1.17s & 4.30s \\
16-sample ensemble & $\mathbf{0.5032\pm0.0014}$ & 2.56s & 0.58s & 2.38s & 5.52s \\
\bottomrule
\end{tabular}%
}
\vspace{-5pt}
\caption{Per-stage evaluation. Stage~2 and 16-sample consensus improve validation HSS. All scores are the mean and standard deviation over $10$ runs with different seeds; the full spread is in the supplementary material.}
\label{tab:experiments}
\end{table}

%% file: paper/figures/fig_input_and_feature_ladder_ablation_compact.tex
\pgfplotsset{
  tokconvsub/.style={
    height=0.50\columnwidth,
    width=0.55\columnwidth,
    xmin=0, xmax=2000,
    xlabel={Epoch},
    xlabel style={font=\small},
    ylabel style={font=\small},
    tick label style={font=\tiny},
    title style={font=\small, yshift=-0.5ex, align=center},
    xtick={0,1000,2000},
    xticklabels={0,1e3,2e3},
    grid=major,
    major grid style={draw=black!8},
    axis line style={draw=black!65},
    clip=true,
  },
}

\definecolor{tokSixtyFourColor}{RGB}{117,112,179}
\definecolor{tokTwoFiveSixColor}{RGB}{31,119,180}
\definecolor{tokTenTwentyFourColor}{RGB}{44,160,44}
\definecolor{tokTwentyFortyEightColor}{RGB}{214,39,40}
\definecolor{fzeroColor}{RGB}{117,112,179}
\definecolor{foneColor}{RGB}{31,119,180}
\definecolor{ftwoColor}{RGB}{150,150,150}
\definecolor{fthreeColor}{RGB}{44,160,44}
\definecolor{ffourColor}{RGB}{214,39,40}

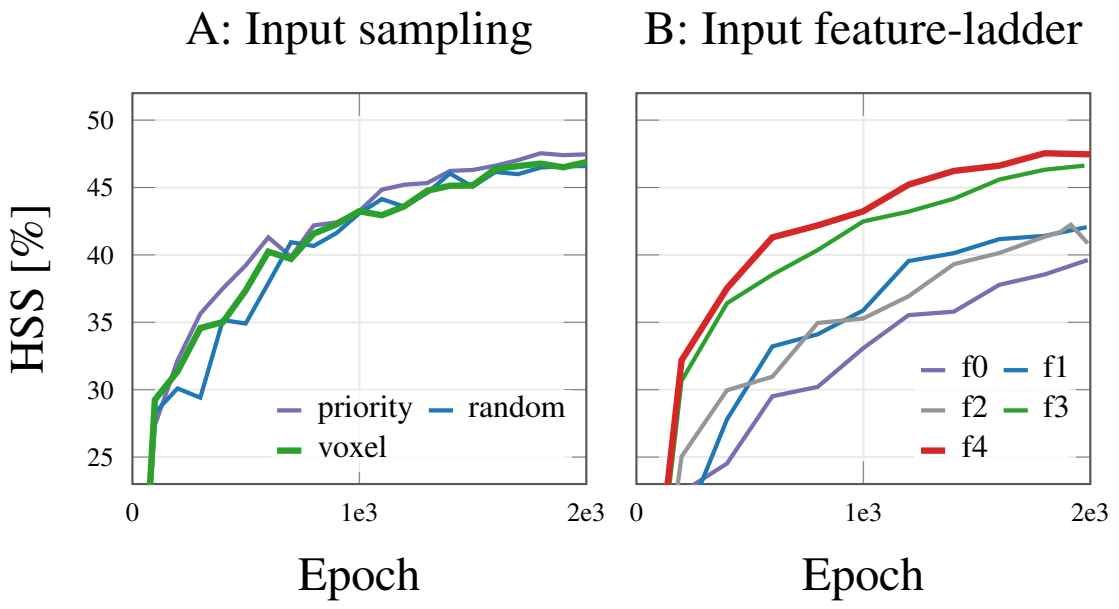
\begin{figure}[t]
\centering

\begin{tikzpicture}

\def\hssfzeroCoords{%
(4,0.0122)%
(199,0.2238)%
(399,0.2452)%
(599,0.2951)%
(799,0.3021)%
(999,0.3307)%
(1199,0.3553)%
(1399,0.3579)%
(1599,0.3778)%
(1799,0.3855)%
(1989,0.3962)%
}
\def\hssfoneCoords{%
(4,0.0112)%
(199,0.1949)%
(399,0.2779)%
(599,0.3321)%
(799,0.3411)%
(999,0.3588)%
(1199,0.3954)%
(1399,0.4013)%
(1599,0.4117)%
(1799,0.4141)%
(1984,0.4206)%
}
\def\hssftwoCoords{%
(4,0.0120)%
(199,0.2504)%
(399,0.2996)%
(599,0.3096)%
(799,0.3495)%
(999,0.3528)%
(1199,0.3693)%
(1399,0.3931)%
(1599,0.4014)%
(1799,0.4135)%
(1869,0.4171)%
(1914,0.4224)%
(1989,0.4086)%
}
\def\hssfthreeCoords{%
(4,0.0243)%
(199,0.3066)%
(399,0.3641)%
(599,0.3853)%
(799,0.4036)%
(999,0.4248)%
(1199,0.4321)%
(1399,0.4417)%
(1599,0.4559)%
(1799,0.4632)%
(1974,0.4662)%
}
\def\hssffourCoords{%
(9,0.0387)%
(199,0.3218)%
(399,0.3752)%
(599,0.4130)%
(799,0.4219)%
(999,0.4323)%
(1199,0.4521)%
(1399,0.4623)%
(1599,0.4662)%
(1799,0.4754)%
(1999,0.4746)%
}
\def\hssvoxelCoords{%
(4,0.0133)%
(99,0.2925)%
(199,0.3136)%
(299,0.3457)%
(399,0.3502)%
(499,0.3736)%
(599,0.4024)%
(699,0.3970)%
(799,0.4158)%
(899,0.4226)%
(999,0.4324)%
(1099,0.4294)%
(1199,0.4361)%
(1299,0.4476)%
(1399,0.4513)%
(1499,0.4515)%
(1599,0.4638)%
(1699,0.4659)%
(1799,0.4677)%
(1899,0.4650)%
(1999,0.4688)%
}

\def\hsspriorityCoords{%
(9,0.0387)%
(99,0.2736)%
(199,0.3218)%
(299,0.3563)%
(399,0.3752)%
(499,0.3922)%
(599,0.4130)%
(699,0.3986)%
(799,0.4219)%
(899,0.4241)%
(999,0.4323)%
(1099,0.4484)%
(1199,0.4521)%
(1299,0.4533)%
(1399,0.4623)%
(1499,0.4630)%
(1599,0.4662)%
(1699,0.4703)%
(1799,0.4754)%
(1899,0.4740)%
(1999,0.4746)%
}
\def\hssrandomCoords{%
(4,0.0208)%
(99,0.2830)%
(199,0.3009)%
(299,0.2941)%
(399,0.3516)%
(499,0.3491)%
(599,0.3790)%
(699,0.4094)%
(799,0.4066)%
(899,0.4162)%
(999,0.4307)%
(1099,0.4414)%
(1199,0.4358)%
(1299,0.4460)%
(1399,0.4604)%
(1499,0.4506)%
(1599,0.4615)%
(1699,0.4599)%
(1799,0.4648)%
(1899,0.4658)%
(1999,0.4659)%
}

\begin{axis}[
  tokconvsub,
  ymin=0.23, ymax=0.52,
  ylabel={HSS [\%]},
  title={A: Input sampling},
  ytick={0.25,0.30,0.35,0.40,0.45,0.50},
  yticklabels={25,30,35,40,45,50},
  legend pos=south east,
  legend columns=2,
  legend cell align={left},
  legend image code/.code={
    \draw[#1] (0cm,0cm) -- (0.16cm,0cm);
  },
  legend style={
    font=\fontsize{6.0}{4.8}\selectfont,
    draw=none,
    fill=white,
    fill opacity=0.80,
    text opacity=1,
    inner sep=0.6pt,
    nodes={inner sep=0.5pt, outer sep=0pt},
    row sep=0.1em,
    column sep=0.2em,
  },
]
\addplot[tokSixtyFourColor, thick, no markers] coordinates \hsspriorityCoords;
\addlegendentry{priority}

\addplot[tokTwoFiveSixColor, thick, no markers] coordinates \hssrandomCoords;
\addlegendentry{random}

\addplot[tokTenTwentyFourColor, very thick, no markers] coordinates \hssvoxelCoords;
\addlegendentry{voxel}

\end{axis}

\begin{axis}[
  tokconvsub,
  at={(0.4\columnwidth,0)}, %
  anchor=origin,
  ymin=0.23, ymax=0.52,
  title={B: Input feature-ladder},
  ytick={0.25, 0.30, 0.35, 0.40, 0.45, 0.50},
  yticklabels=\empty,
  legend pos=south east,
  legend columns=2,
  legend cell align={left},
  legend image code/.code={
    \draw[#1] (0cm,0cm) -- (0.16cm,0cm);
  },
  legend style={
    font=\fontsize{6.0}{4.8}\selectfont,
    draw=none,
    fill=white,
    fill opacity=0.80,
    text opacity=1,
    inner sep=0.6pt,
    nodes={inner sep=0.5pt, outer sep=0pt},
    row sep=0.1em,
    column sep=0.2em,
  },
]
\addplot[fzeroColor, thick, no markers] coordinates \hssfzeroCoords;
\addlegendentry{f0}

\addplot[foneColor, thick, no markers] coordinates \hssfoneCoords;
\addlegendentry{f1}

\addplot[ftwoColor, thick, no markers] coordinates \hssftwoCoords;
\addlegendentry{f2}

\addplot[fthreeColor, thick, no markers] coordinates \hssfthreeCoords;
\addlegendentry{f3}

\addplot[ffourColor, very thick, no markers] coordinates \hssffourCoords;
\addlegendentry{f4}

\end{axis}

\end{tikzpicture}\vspace{-10pt}

\caption{
HSS convergence for stage-1 input sampling (A) and gradual adding of input features (B); HoHo val set.
Validation metrics improve as feature groups are added cumulatively, with the largest jump from Gestalt roof semantics.
}
\label{fig:input_feature_ladder_convergence_ablations}
\end{figure}

%% file: paper/tables/tab_input_sampling_ablation.tex
\begin{table}[t]
\centering
\footnotesize
\setlength{\tabcolsep}{3pt}
\begin{tabular}{@{}lccc@{}}
\toprule
Sampler & Val. F1 & Val. HSS & Val. IoU \\
\midrule
Priority tiers & \textbf{0.5809} & \textbf{0.4772} & 0.4217 \\
Random & 0.5635 & 0.4730 & \textbf{0.4260} \\
Voxel + random & 0.5650 & 0.4721 & 0.4213 \\
\bottomrule
\end{tabular}
\vspace{-5pt}
\caption{Stage-1 input sampling ablation. Priority tiers give the best HSS,
while uniform random sampling is close and slightly improves edge IoU.}
\label{tab:input_sampling_ablation}
\vspace{-7.5pt}
\end{table}

%% file: paper/tables/tab_feature_ladder_ablation.tex
\begin{table}[t]
\centering
\footnotesize
\setlength{\tabcolsep}{3pt}
\begin{tabular}{@{}llccc@{}}
\toprule
Rung & Enabled features & Val. F1 & Val. HSS & Val. IoU \\
\midrule
f0 & geometry & 0.4520 & 0.3962 & 0.3724 \\
f1 & + RGB & 0.4964 & 0.4234 & 0.3912 \\
f2 & + ADE20k & 0.4942 & 0.4224 & 0.3886 \\
f3 & + Gestalt roof semantics & 0.5619 & 0.4729 & \textbf{0.4264} \\
f4 & + confidence scalars & \textbf{0.5809} & \textbf{0.4772} & 0.4217 \\
\bottomrule
\end{tabular}
\vspace{-5pt}
\caption{Feature-ladder ablation. Features are enabled cumulatively from
geometry to the full input. Gestalt roof semantics give the main gain, while
confidence scalars yield the best HSS.}
\label{tab:feature_ladder_ablation}
\end{table}

%% file: paper/figures/fig_denoising_frames.tex
\begin{figure*}[t]
\vspace{-15pt}
\centering
\setlength{\tabcolsep}{1.5pt}
\begin{tabular}{@{}ccccc@{}}
\includegraphics[width=0.19\textwidth,trim=0 0 0 70,clip]{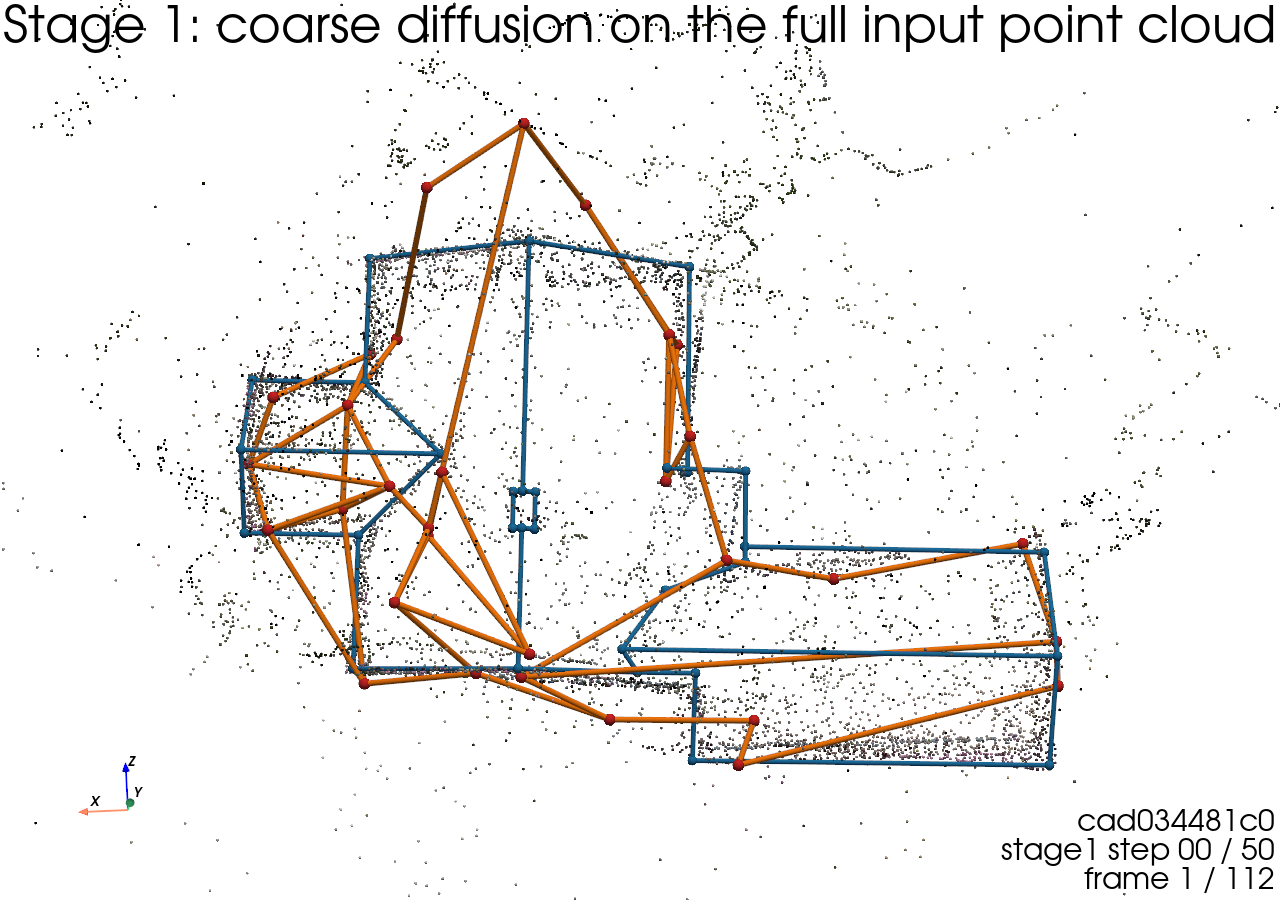} &
\includegraphics[width=0.19\textwidth,trim=0 0 0 70,clip]{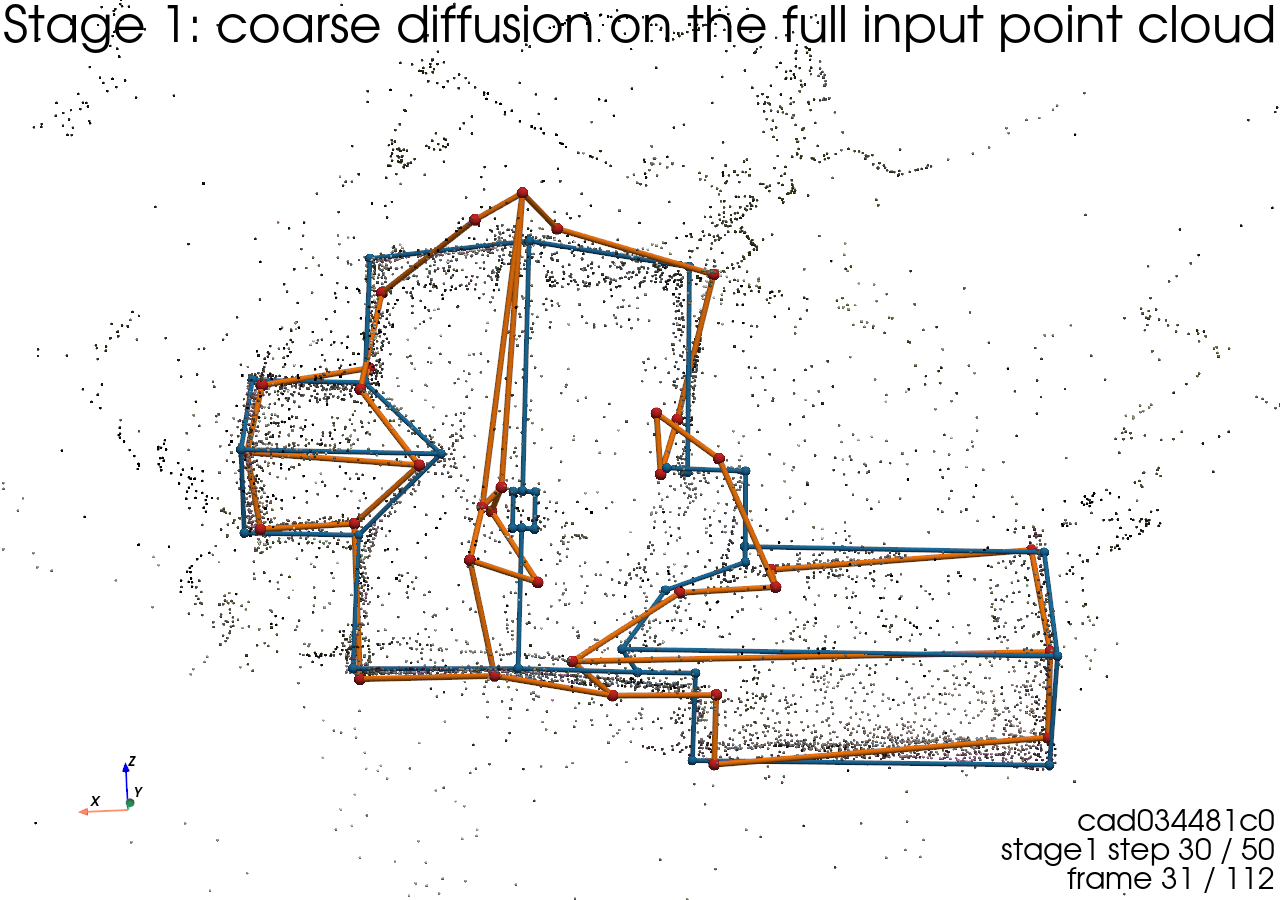} &
\includegraphics[width=0.19\textwidth,trim=0 0 0 70,clip]{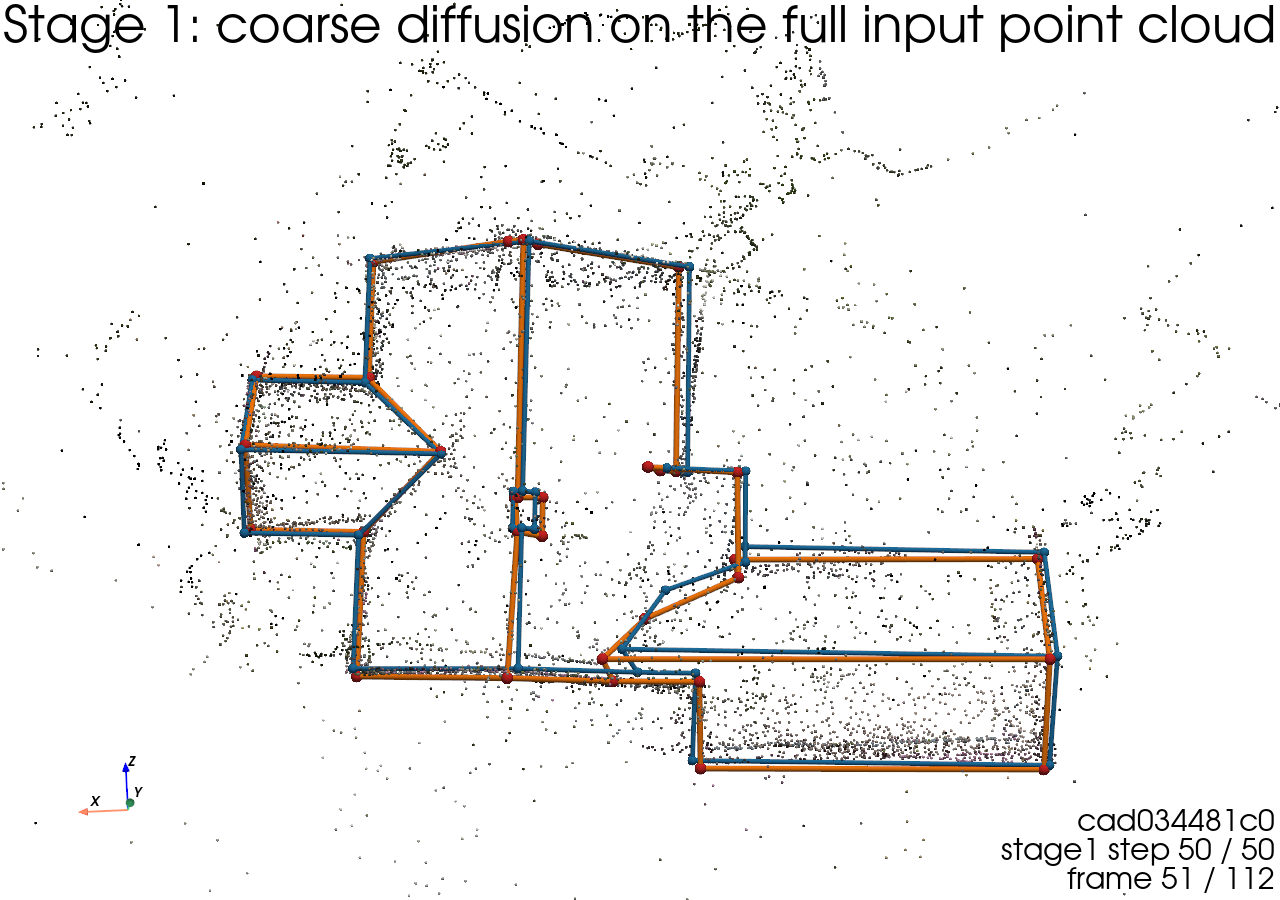} &
\includegraphics[width=0.19\textwidth,trim=0 0 0 70,clip]{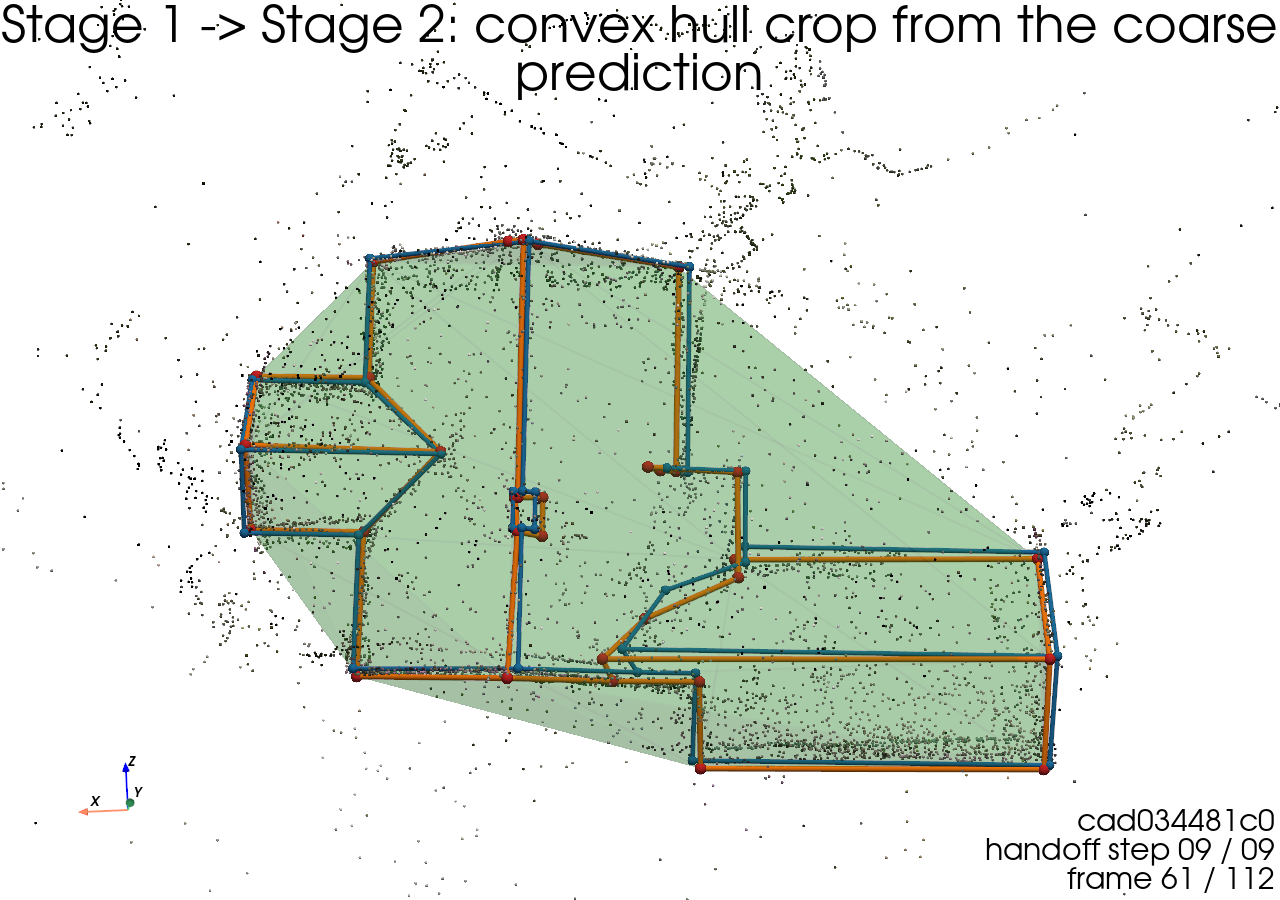} &
\includegraphics[width=0.19\textwidth,trim=0 0 0 70,clip]{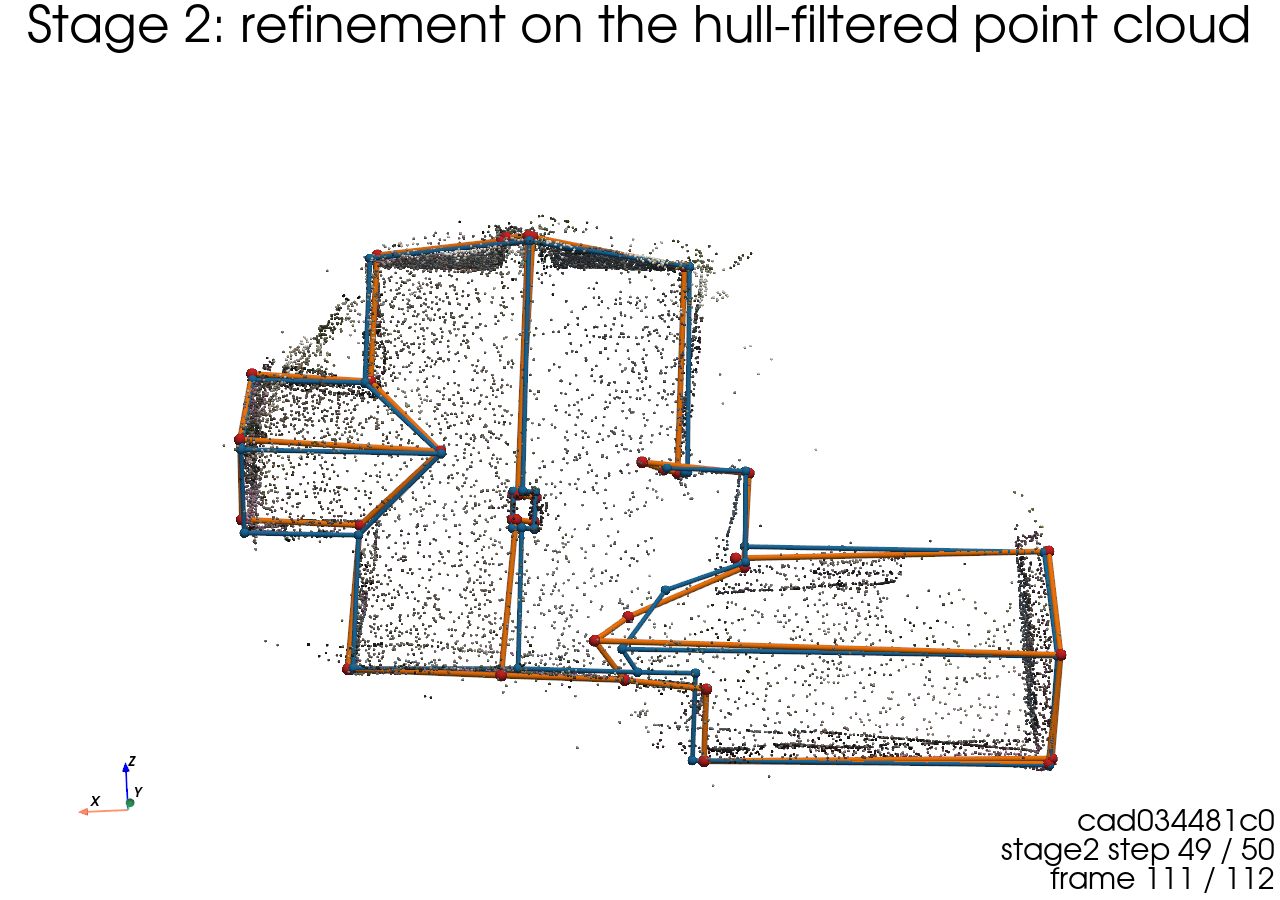} \\
{\scriptsize 00} & {\scriptsize 30} & {\scriptsize 50} & {\scriptsize 60} & {\scriptsize 110}
\end{tabular}
\vspace{-10pt}
\caption{Denoising trajectory: ground truth (blue) and prediction (orange).
Frames 00--50: Stage~1 on the full scene; 60: crop from the Stage~1 vertices;
110: after Stage~2 refinement.}
\vspace{-6pt}
\label{fig:denoising_frames}
\end{figure*}

%% file: paper/figures/fig_qualitative_comparison.tex
\newcommand{\mainqualpanel}[1]{%
\includegraphics[width=0.245\textwidth,trim=360 0 360 0,clip]{supplementary_figures/fig_s1_qualitative/#1.png}}
\begin{figure*}[t]
\centering
\mainqualpanel{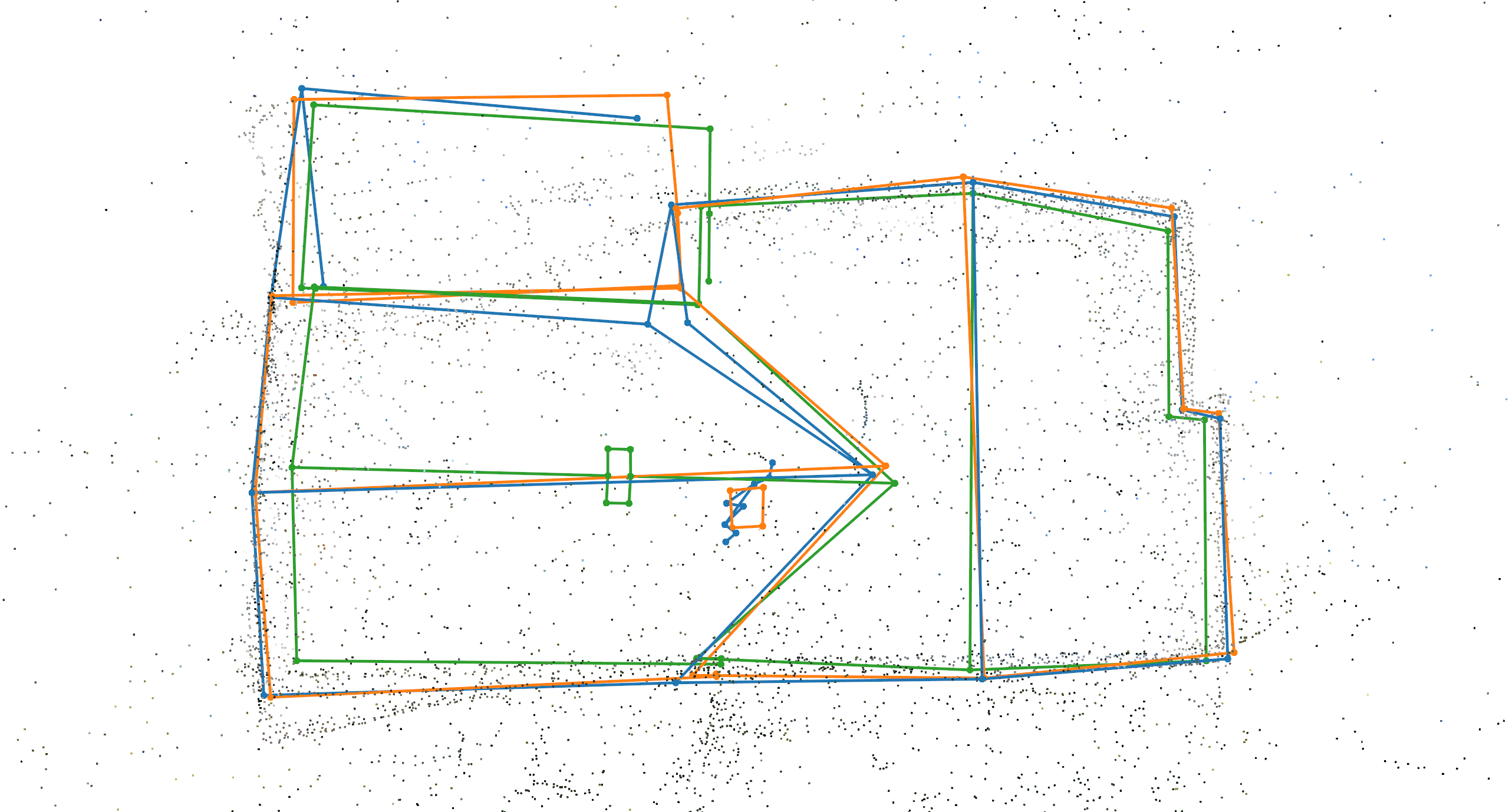}\hfill
\mainqualpanel{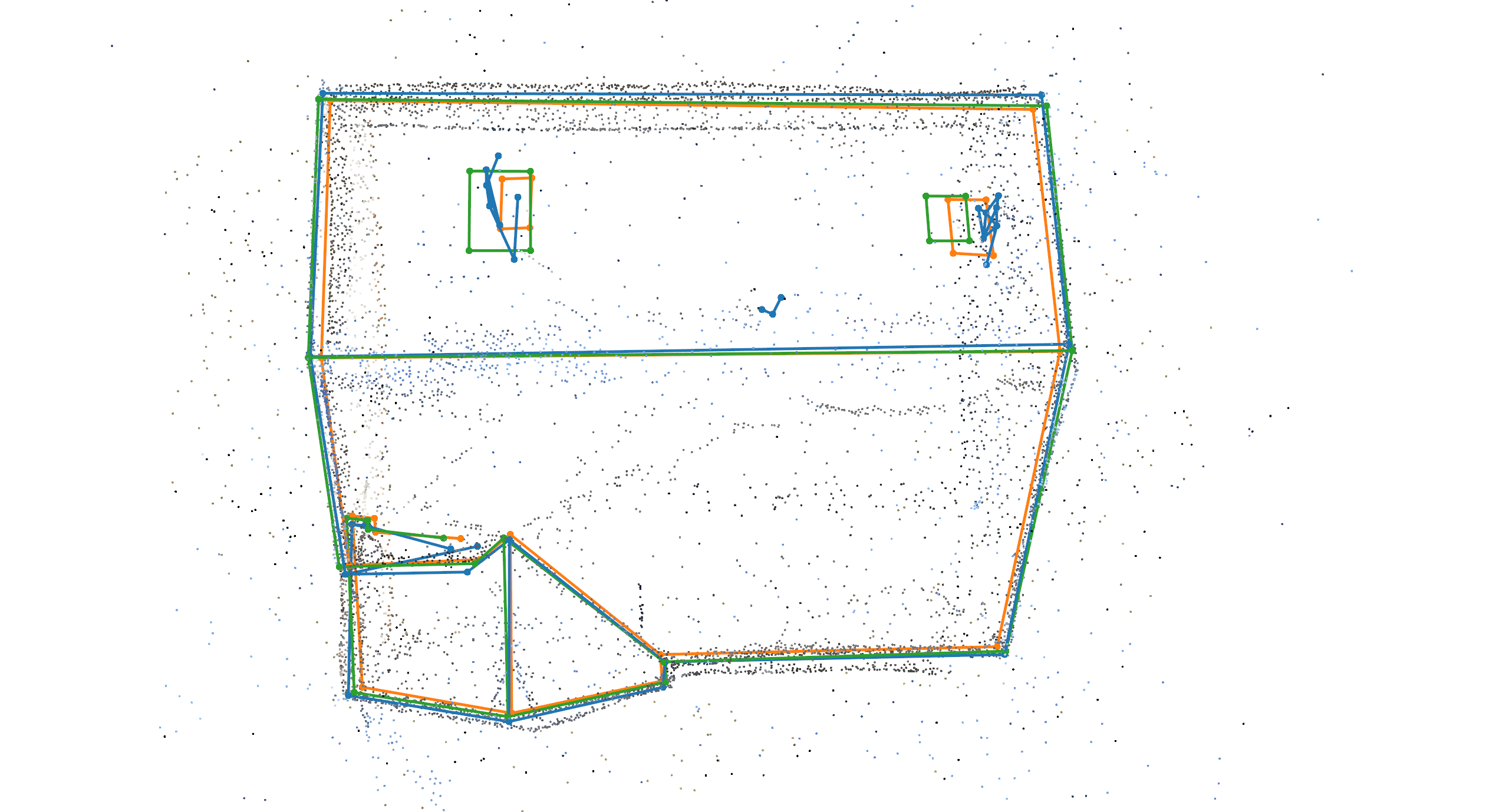}\hfill
\mainqualpanel{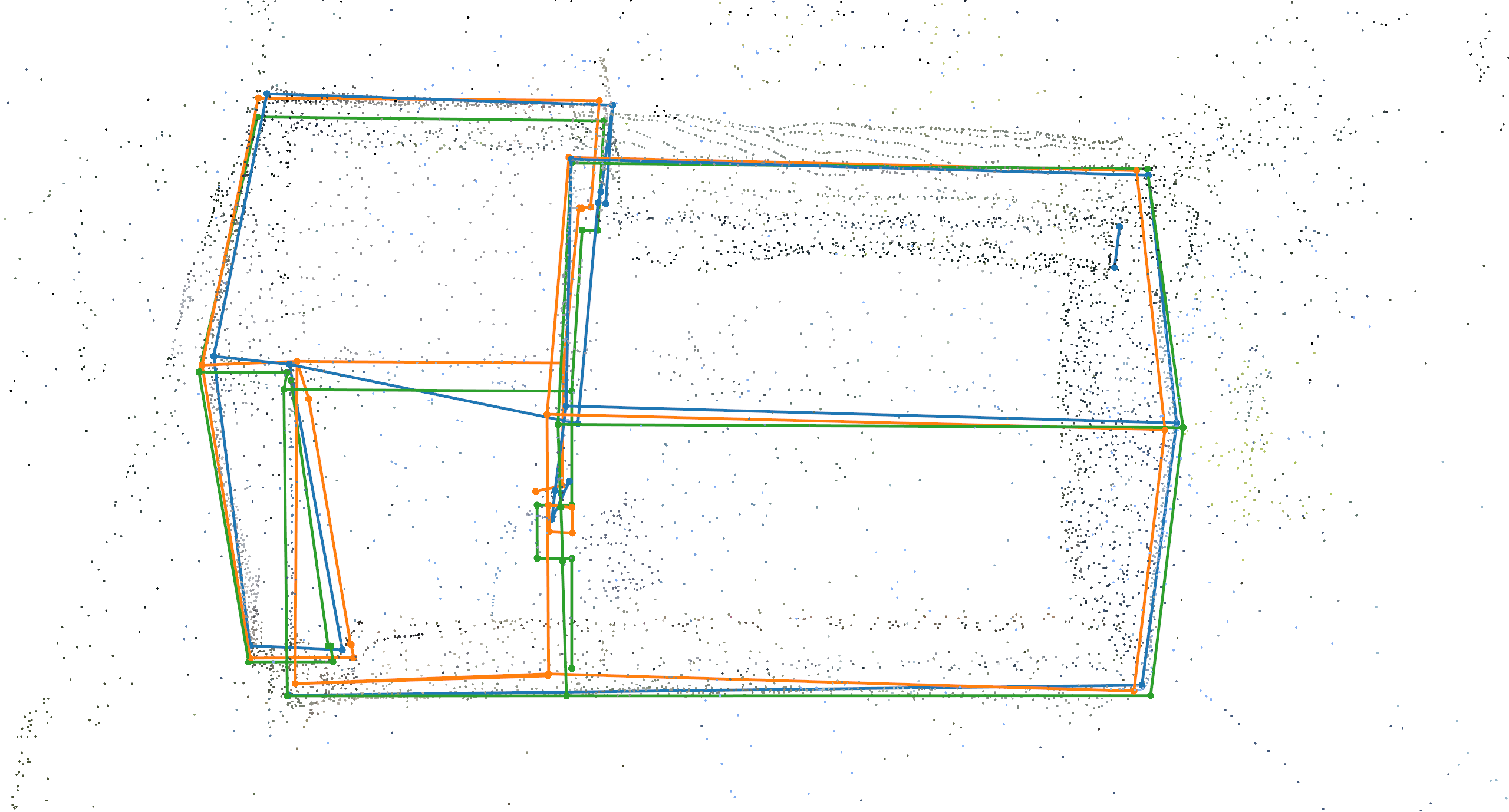}\hfill
\mainqualpanel{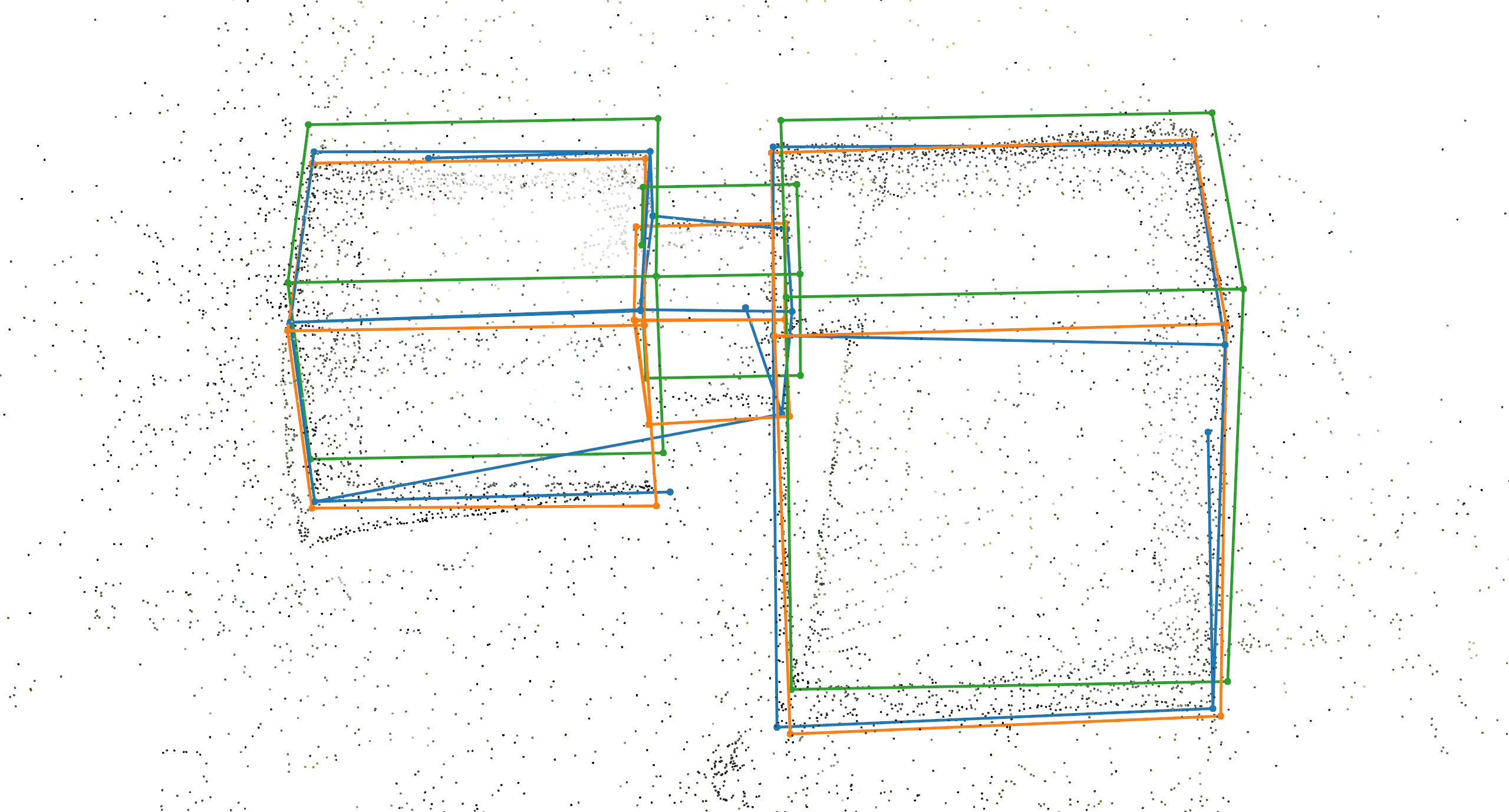}
\vspace{-5pt}
\caption{Qualitative comparison on HoHo validation scenes~\cite{s23dr2026}:
ground truth (\textcolor[RGB]{31,119,180}{blue}), WireDiT
(\textcolor[RGB]{255,127,14}{orange}), and Hanning~\etal~\cite{hanning2026edge}
(\textcolor[RGB]{44,160,44}{green}). More comparisons are in the supplementary material.}
\vspace{-10pt}
\label{fig:qualitative_main}
\end{figure*}

%% file: paper/tables/tab_scene_anchor_ablation.tex
\begin{table}[t]
\centering
\footnotesize
\setlength{\tabcolsep}{3pt}
\begin{tabular}{@{}lccc@{}}
\toprule
Scene tokens & Val. F1 & Val. HSS & Val. IoU \\
\midrule
Scene anchored & \textbf{0.5809} & \textbf{0.4772} & \textbf{0.4217} \\
Learned, no anchor & 0.4056 & 0.3639 & 0.3525 \\
\bottomrule
\end{tabular}
\vspace{-5pt}
\caption{Scene-token anchoring ablation. Anchoring scene tokens to sampled
points is critical; replacing anchors with learned tokens sharply degrades all
metrics.}
\label{tab:scene_anchor_ablation}
\vspace{-7.5pt}
\end{table}

%% file: paper/figures/fig_token_count_ablation_compact.tex
\pgfplotsset{
  tokconvsub/.style={
    height=0.50\columnwidth,
    width=0.55\columnwidth,
    xmin=0, xmax=2000,
    xlabel={Epoch},
    xlabel style={font=\small},
    ylabel style={font=\small},
    tick label style={font=\tiny},
    title style={font=\small, yshift=-0.5ex, align=center},
    xtick={0,1000,2000},
    xticklabels={0,1e3,2e3},
    grid=major,
    major grid style={draw=black!8},
    axis line style={draw=black!65},
    clip=true,
  },
}

\definecolor{tokSixtyFourColor}{RGB}{117,112,179}
\definecolor{tokTwoFiveSixColor}{RGB}{31,119,180}
\definecolor{tokTenTwentyFourColor}{RGB}{44,160,44}
\definecolor{tokTwentyFortyEightColor}{RGB}{214,39,40}

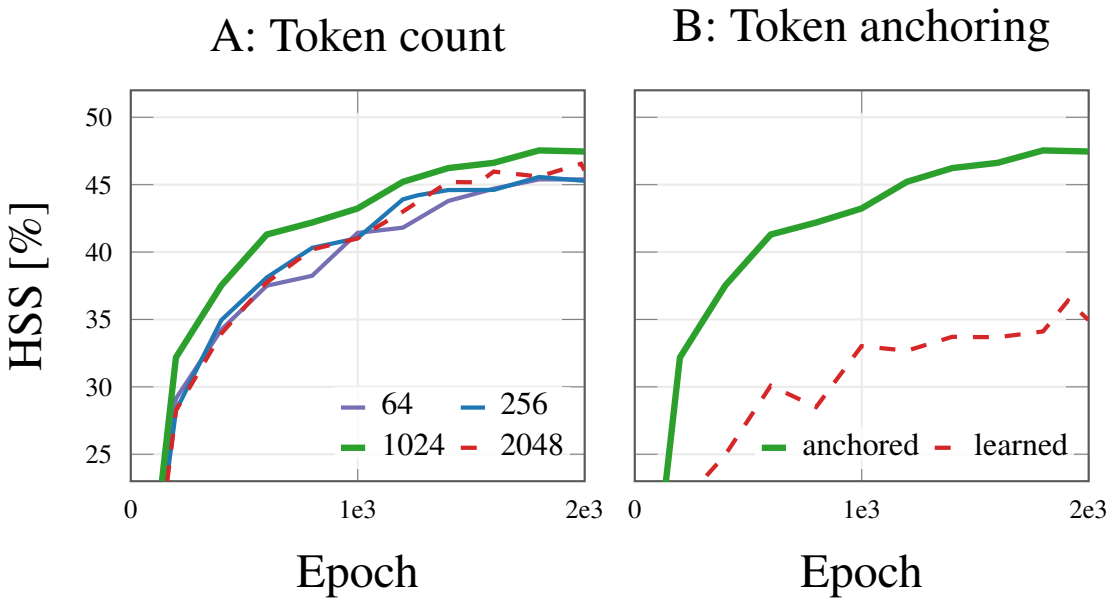
\begin{figure}[t]
\centering

\begin{tikzpicture}

\def\hsstoksixtyfourCoords{%
(153.0603,0.2300)(199,0.2913)(399,0.3424)(599,0.3750)(799,0.3824)
(999,0.4142)(1199,0.4181)(1399,0.4379)(1599,0.4470)
(1799,0.4539)(1999,0.4539)
}

\def\hsstoktwosixCoords{%
(158.4845,0.2300)(199,0.2824)(399,0.3495)(599,0.3811)(799,0.4031)
(999,0.4103)(1199,0.4391)(1264,0.4421)(1399,0.4460)
(1599,0.4461)(1799,0.4557)(1999,0.4528)
}

\def\hsstoktenCoords{%
(137.3893,0.2300)(199,0.3218)(399,0.3752)(599,0.4130)(799,0.4219)
(999,0.4323)(1199,0.4521)(1399,0.4623)(1599,0.4662)
(1799,0.4754)(1999,0.4746)
}

\def\hsstoktwokCoords{%
(160.8304,0.2300)(199,0.2824)(399,0.3395)(599,0.3775)(799,0.4019)
(999,0.4101)(1199,0.4300)(1399,0.4520)(1534,0.4517)
(1599,0.4597)(1799,0.4560)(1984,0.4655)(1999,0.4606)
}

\def\hssnoanchorCoords{%
(4,0.0126)%
(99,0.1949)%
(199,0.2121)%
(399,0.2496)%
(599,0.3008)%
(799,0.2850)%
(999,0.3302)%
(1199,0.3268)%
(1399,0.3371)%
(1599,0.3368)%
(1799,0.3411)%
(1909,0.3639)%
(1999,0.3496)%
}

\def\hssanchorCoords{%
(9,0.0387)%
(199,0.3218)%
(399,0.3752)%
(599,0.4130)%
(799,0.4219)%
(999,0.4323)%
(1199,0.4521)%
(1399,0.4623)%
(1599,0.4662)%
(1799,0.4754)%
(1999,0.4746)%
}

\begin{axis}[
  tokconvsub,
  ymin=0.23, ymax=0.52,
  ylabel={HSS [\%]},
  title={A: Token count},
  ytick={0.25,0.30,0.35,0.40,0.45,0.50},
  yticklabels={25,30,35,40,45,50},
  legend pos=south east,
  legend columns=2,
  legend cell align={left},
  legend image code/.code={
    \draw[#1] (0cm,0cm) -- (0.16cm,0cm);
  },
  legend style={
    font=\fontsize{6.0}{4.8}\selectfont,
    draw=none,
    fill=white,
    fill opacity=0.80,
    text opacity=1,
    inner sep=0.6pt,
    nodes={inner sep=0.5pt, outer sep=0pt},
    row sep=0.1em,
    column sep=0.2em,
  },
]
\addplot[tokSixtyFourColor, thick, no markers] coordinates \hsstoksixtyfourCoords;
\addlegendentry{64}

\addplot[tokTwoFiveSixColor, thick, no markers] coordinates \hsstoktwosixCoords;
\addlegendentry{256}

\addplot[tokTenTwentyFourColor, very thick, no markers] coordinates \hsstoktenCoords;
\addlegendentry{1024}

\addplot[tokTwentyFortyEightColor, thick, dashed, no markers] coordinates \hsstoktwokCoords;
\addlegendentry{2048}
\end{axis}

\begin{axis}[
  tokconvsub,
  at={(0.4\columnwidth,0)}, %
  anchor=origin,
  ymin=0.23, ymax=0.52,
  title={B: Token anchoring},
  ytick={0.25, 0.30, 0.35, 0.40, 0.45, 0.50},
  yticklabels=\empty,
  legend pos=south east,
  legend columns=2,
  legend cell align={left},
  legend image code/.code={
    \draw[#1] (0cm,0cm) -- (0.16cm,0cm);
  },
  legend style={
    font=\fontsize{6.0}{4.8}\selectfont,
    draw=none,
    fill=white,
    fill opacity=0.80,
    text opacity=1,
    inner sep=0.6pt,
    nodes={inner sep=0.5pt, outer sep=0pt},
    row sep=0.1em,
    column sep=0.2em,
  },
]
\addplot[tokTenTwentyFourColor, very thick, no markers] coordinates \hssanchorCoords;
\addlegendentry{anchored}

\addplot[tokTwentyFortyEightColor, thick, dashed, no markers] coordinates \hssnoanchorCoords;
\addlegendentry{learned}
\end{axis}

\end{tikzpicture}
\vspace{-7.5pt}
\caption{
HSS convergence under different scene-token counts (A) and with and without anchoring (B).
HSS on HoHo val set.
The 1024-token with anchoring curve (green) is the used baseline.
}
\label{fig:scene_token_convergence_ablations}
\vspace{-7.5pt}
\end{figure}

%% file: paper/tables/tab_token_count_ablation.tex
\begin{table}[t]
\centering
\footnotesize
\setlength{\tabcolsep}{3pt}
\begin{tabular}{@{}lccc@{}}
\toprule
Tokens & Val. F1 & Val. HSS & Val. IoU \\
\midrule
64 & 0.5435 & 0.4585 & 0.4175 \\
256 & 0.5517 & 0.4657 & \textbf{0.4232} \\
1024 & \textbf{0.5809} & \textbf{0.4772} & 0.4217 \\
2048 & 0.5536 & 0.4655 & 0.4176 \\
\bottomrule
\end{tabular}
\caption{Scene-token count ablation. The 1024-token baseline gives the best
HSS, while 256 tokens reaches the highest edge IoU. Increasing to 2048 tokens
does not improve validation HSS under the same schedule.}
\label{tab:token_count_ablation}
\vspace{-15pt}
\end{table}

%% file: paper/sections/05_conclusion.tex
\section{Conclusion}
\label{sec:conclusion}

WireDiT formulates ground-level wireframe reconstruction as conditional
vertex-set generation: a fixed set of 3D vertex slots denoised by a
flow-matching DiT conditioned on scene tokens anchored to real scene points,
then refined by a hull-cropped second pass and a multi-sample consensus.

It sets the state of the art on HoHo ($\mathrm{HSS}=0.654$, vertex
$F_1=0.791$) on previously unseen houses, and improves WED, ACO, and corner F1
and recall on Building3D Tallinn, while denoising each wireframe in seconds.
Our ablations show that anchoring scene tokens to real 3D points is the single
largest architectural contributor to quality, and that Gestalt roof semantics
give the largest gain from the input.

%% file: paper/sections/acknowledgements.tex
\noindent
\textbf{Acknowledgements}.
This work was supported by the Czech Science Foundation under Grant No. 24-10738M and by BMK, BMAW, and the State of Upper Austria within the framework of the SCCH competence center INTEGRATE [Project 1.6 TFI (Transferable Intelligence)], which is part of the FFG COMET Competence Centers for Excellent Technologies Programme, and by the Czech Technical University student grant SGS26/074/OHK3/1T/13. The support of the Ministry of Education, Youth and Sports of the Czech Republic through the e-INFRA CZ project (ID 90254) is also gratefully acknowledged.

%% file: suppl_text.tex
\newcommand{\qualpanel}[1]{%
  \begin{minipage}[t]{0.332\textwidth}
    \centering
    \includegraphics[width=\linewidth,trim=360 0 360 0,clip]{supplementary_figures/fig_s1_qualitative/#1.png}
  \end{minipage}%
}

\newcommand{\challengepanel}[1]{%
  \begin{minipage}[t]{0.332\textwidth}
    \centering
    \includegraphics[width=\linewidth,trim=360 0 360 0,clip]{supplementary_figures/fig_s2_qualitative_challenging/#1.png}
  \end{minipage}%
}

\newcommand{\bthreepanel}[1]{%
  \begin{minipage}[t]{0.332\textwidth}
    \centering
    \includegraphics[width=\linewidth,trim=250 0 250 0,clip]{supplementary_figures/fig_s3_qualitative_b3d_test/#1.png}
  \end{minipage}%
}

\newcommand{\bfourpanel}[1]{%
  \begin{minipage}[t]{0.332\textwidth}
    \centering
    \includegraphics[width=\linewidth,trim=250 0 250 0,clip]{supplementary_figures/fig_s4_qualitative_b3d_val/#1.png}
  \end{minipage}%
}

\newcommand{\badgtpanel}[2]{%
  \begin{minipage}[t]{0.325\textwidth}
    \centering
    \includegraphics[width=\linewidth,trim=120 20 120 20,clip]{supplementary_figures/fig_s6_bad_gt/#1.png}
    \\[0.5mm]
    {\scriptsize \texttt{#1} --- #2}
  \end{minipage}%
}

\newcommand{\suppdenoisinggrid}[1]{%
\centering
\setlength{\tabcolsep}{1.5pt}
\begin{tabular}{@{}cccc@{}}
\includegraphics[width=0.235\textwidth,trim=0 0 0 70,clip]{supplementary_figures/fig_s5_denoising/#1/frame_0000.png} &
\includegraphics[width=0.235\textwidth,trim=0 0 0 70,clip]{supplementary_figures/fig_s5_denoising/#1/frame_0010.png} &
\includegraphics[width=0.235\textwidth,trim=0 0 0 70,clip]{supplementary_figures/fig_s5_denoising/#1/frame_0020.png} &
\includegraphics[width=0.235\textwidth,trim=0 0 0 70,clip]{supplementary_figures/fig_s5_denoising/#1/frame_0030.png} \\
{\scriptsize 00} & {\scriptsize 10} & {\scriptsize 20} & {\scriptsize 30} \\
\includegraphics[width=0.235\textwidth,trim=0 0 0 70,clip]{supplementary_figures/fig_s5_denoising/#1/frame_0040.png} &
\includegraphics[width=0.235\textwidth,trim=0 0 0 70,clip]{supplementary_figures/fig_s5_denoising/#1/frame_0050.png} &
\includegraphics[width=0.235\textwidth,trim=0 0 0 70,clip]{supplementary_figures/fig_s5_denoising/#1/frame_0060.png} &
\includegraphics[width=0.235\textwidth,trim=0 0 0 70,clip]{supplementary_figures/fig_s5_denoising/#1/frame_0070.png} \\
{\scriptsize 40} & {\scriptsize 50} & {\scriptsize 60} & {\scriptsize 70} \\
\includegraphics[width=0.235\textwidth,trim=0 0 0 70,clip]{supplementary_figures/fig_s5_denoising/#1/frame_0080.png} &
\includegraphics[width=0.235\textwidth,trim=0 0 0 70,clip]{supplementary_figures/fig_s5_denoising/#1/frame_0090.png} &
\includegraphics[width=0.235\textwidth,trim=0 0 0 70,clip]{supplementary_figures/fig_s5_denoising/#1/frame_0100.png} &
\includegraphics[width=0.235\textwidth,trim=0 0 0 70,clip]{supplementary_figures/fig_s5_denoising/#1/frame_0110.png} \\
{\scriptsize 80} & {\scriptsize 90} & {\scriptsize 100} & {\scriptsize 110}
\end{tabular}%
}

\newcommand{\suppdenoisingpair}[4]{%
\begin{figure*}[p]
\vspace{-15pt}
\suppdenoisinggrid{#1}
\vspace{3pt}

\suppdenoisinggrid{#2}
\vspace{-10pt}
\caption{Additional denoising trajectories on validation set of HoHo dataset~\cite{s23dr2026}. Blue wireframe represents
ground truth, and orange wireframe represents the predicted wireframe. Frames
00--50 show Stage~1 on the full scene, frame 60 shows the crop derived from the
Stage~1 vertices, and frames 70--110 show Stage~2 refinement inside the crop.}
\vspace{-15pt}
\label{#4}
\end{figure*}%
}

\maketitlesupplementary

\section{Inference-Time HSS Convergence}

The denoising dynamics in \cref{fig:hss_convergence} match the qualitative
trajectories in
\cref{fig:denoising_additional_1_2,fig:denoising_additional_3_4,fig:denoising_additional_5_6}:
the score rises sharply over the early Stage~1 ODE steps and then plateaus, with
Stage~2 providing a smaller, late refinement once the encoder is restricted to
the cropped roof volume.

\input{paper/figures/fig_hss_convergence}

\section{Gestalt Semantics and Sampling}
\label{sec:gestalt_taxonomy}

For each camera view, HoHo~\cite{s23dr2026} labels every pixel as one of $28$
roof or building parts. These are not roof types, but they describe local
components: for example, \emph{apex} and \emph{eave end point} indicate likely
wireframe vertices; \emph{ridge}, \emph{valley}, and \emph{eave} indicate likely
edges; and labels such as \emph{roof}, \emph{window}, and \emph{brick} provide
context about the building. We transfer these 2D labels to the 3D points, so
each point carries a simple semantic cue in addition to its position and color.

We use the labels both as input features and to decide which points to keep in
the fixed-size Stage~1 input. The table below gives all $28$ labels. Tier~1
contains the clearest vertex and edge cues and is sampled first. Tier~2 contains
useful but less reliable structural cues and is sampled next. The remaining
labels still provide context, but receive no sampling priority. The $13$ labels
in Tiers~1 and~2 also define the candidate points used to place the encoder's
spatial anchors.

\input{paper/tables/tab_gestalt_taxonomy}

Because Tier~2 labels are less reliable, we keep a Tier~2 point only when its
ADE20k~\cite{zhou2017ade20k} label also describes a built structure:
\texttt{wall}, \texttt{building}, \texttt{house}, \texttt{window},
\texttt{door}, \texttt{column}, \texttt{skyscraper}, or \texttt{stairs}.
This second label removes many false detections on vegetation and street
clutter. If either half of the point budget is still short, we fill it by
resampling points already selected for that half.

\section{Run-to-Run Variance}
\label{sec:variance}

Our sampler is stochastic, so we ran the whole pipeline $10$ times with different
seeds and scored every run on the HoHo validation split~\cite{s23dr2026}.
\cref{tab:variance} compares Stage~1 alone, the two-stage pipeline, and the full
$16$-sample ensemble. The seed changes HSS by at most $0.0017$, and the ensemble
is the best configuration in all $10$ runs. It also lowers
the per-scene standard deviation across runs from $0.0234$ to $0.0144$, so a
single prediction depends much less on the random slot initialization. Corner F1
and edge IoU are equally stable, e.g. $0.6095{\pm}0.0029$ and
$0.4405{\pm}0.0008$ for the ensemble.

\input{paper/tables/tab_variance}

\section{Additional Qualitative Results}

\begin{figure*}[p]
  \centering
  \begin{minipage}[t]{\textwidth}
  \centering
  {\small
    \textcolor[RGB]{31,119,180}{\rule{2.4mm}{2.4mm}}~Ground truth
    \hspace{8mm}
    \textcolor[RGB]{255,127,14}{\rule{2.4mm}{2.4mm}}~WireDiT (ours)
    \hspace{8mm}
    \textcolor[RGB]{44,160,44}{\rule{2.4mm}{2.4mm}}~Hanning~\etal~\cite{hanning2026edge}
  }

  \vspace{1mm}
  \qualpanel{01be0610fd5}\hfill
  \qualpanel{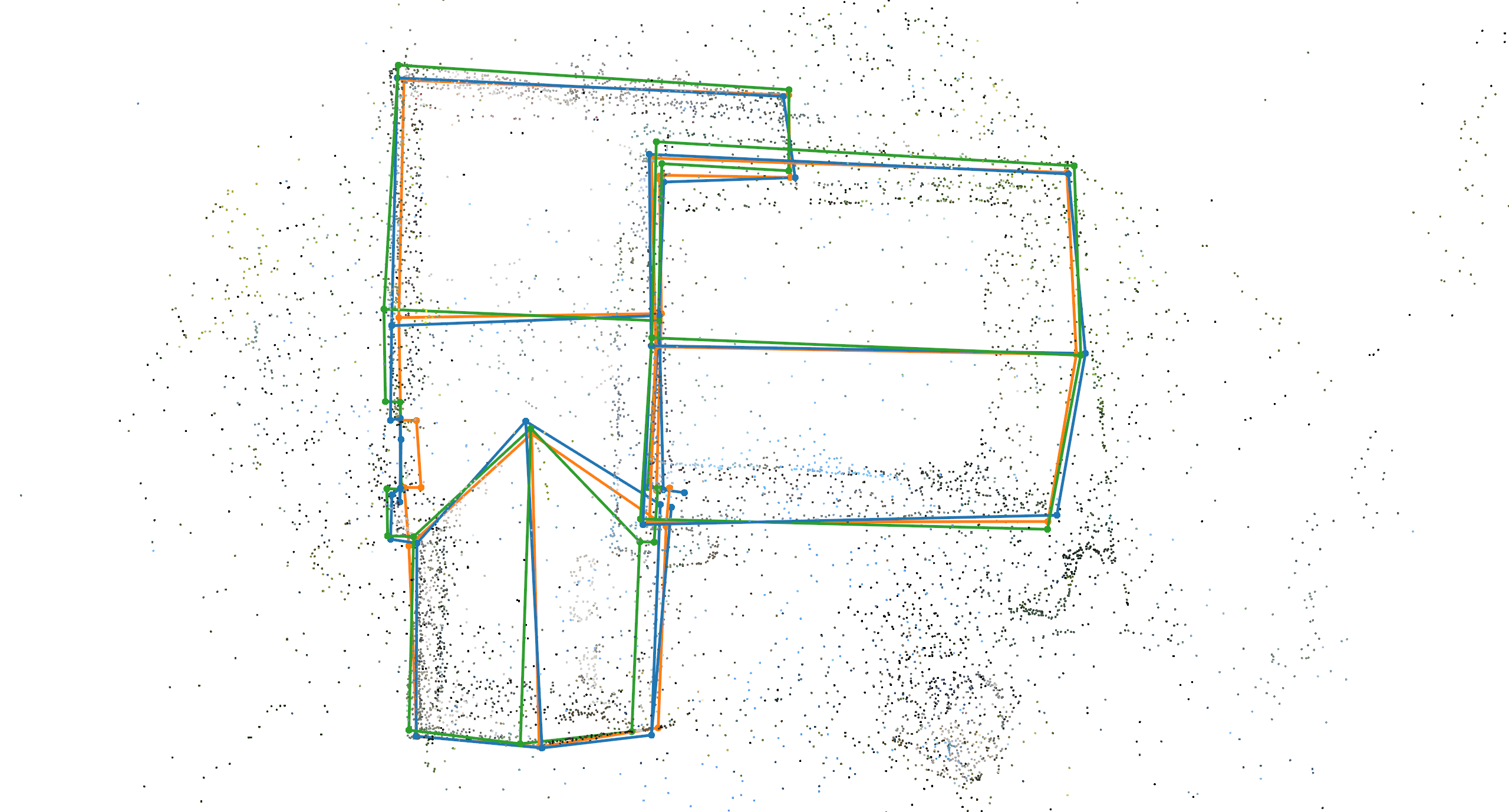}\hfill
  \qualpanel{043fa463212}

  \vspace{0.6mm}
  \qualpanel{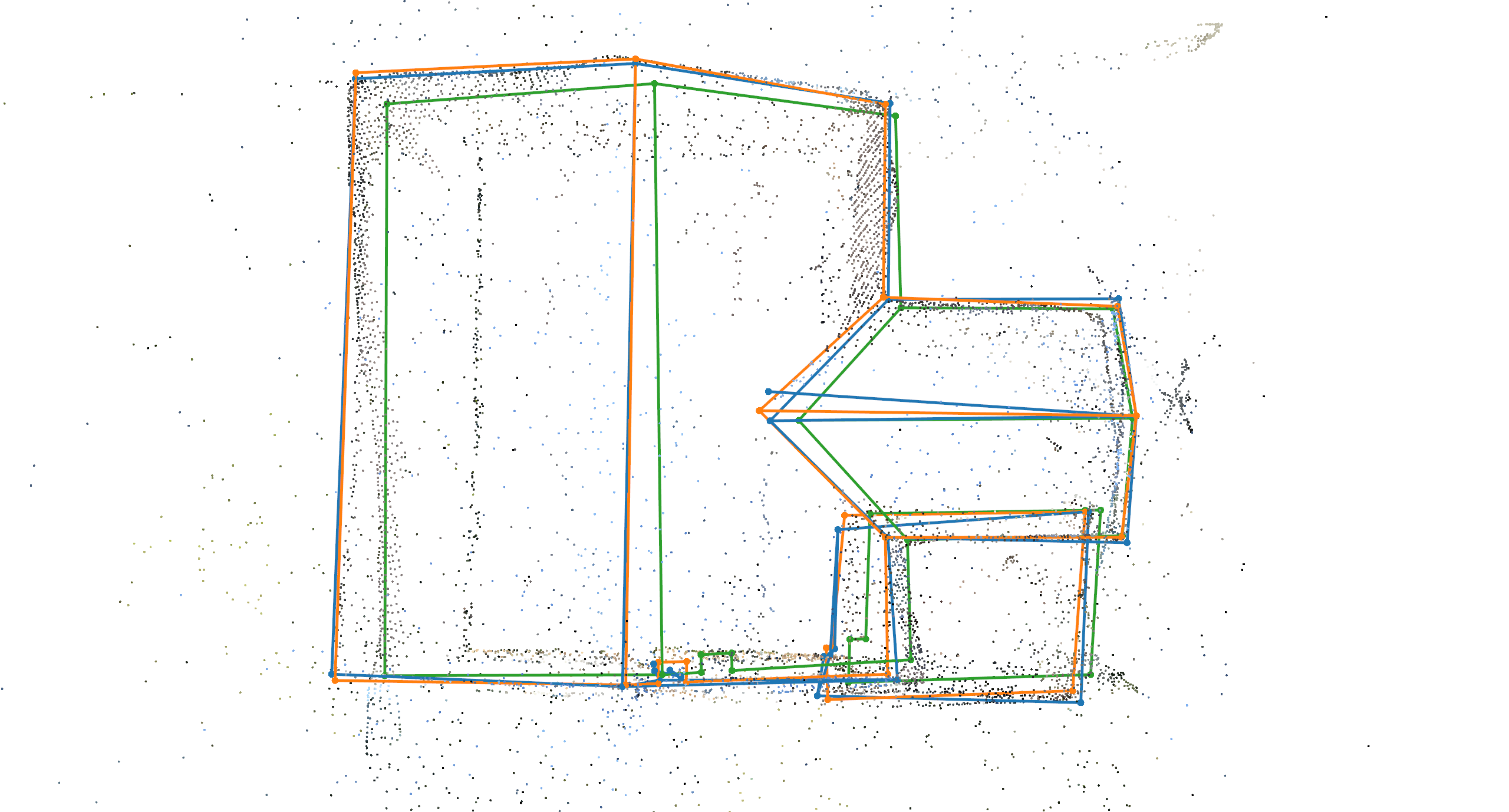}\hfill
  \qualpanel{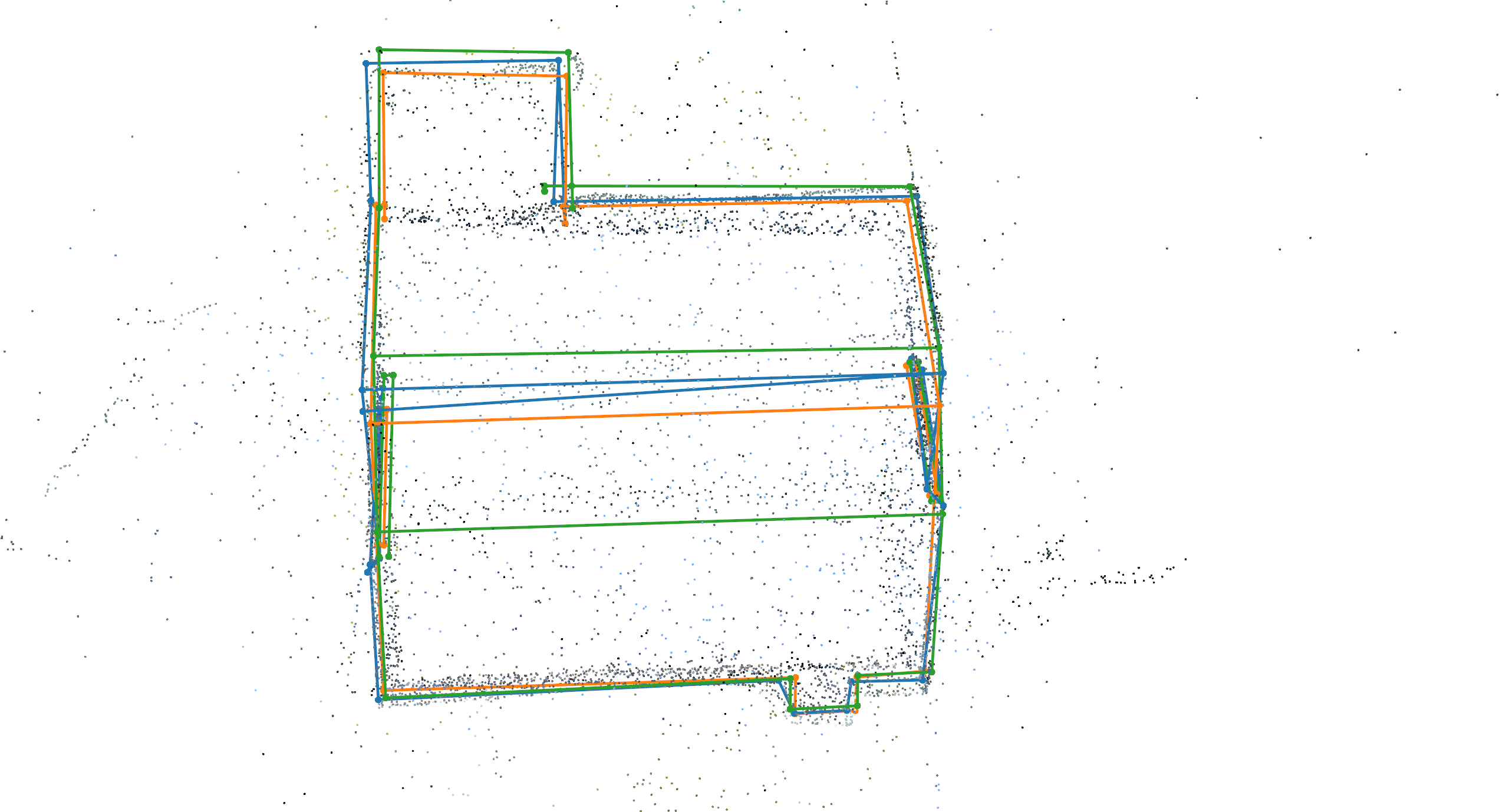}\hfill
  \qualpanel{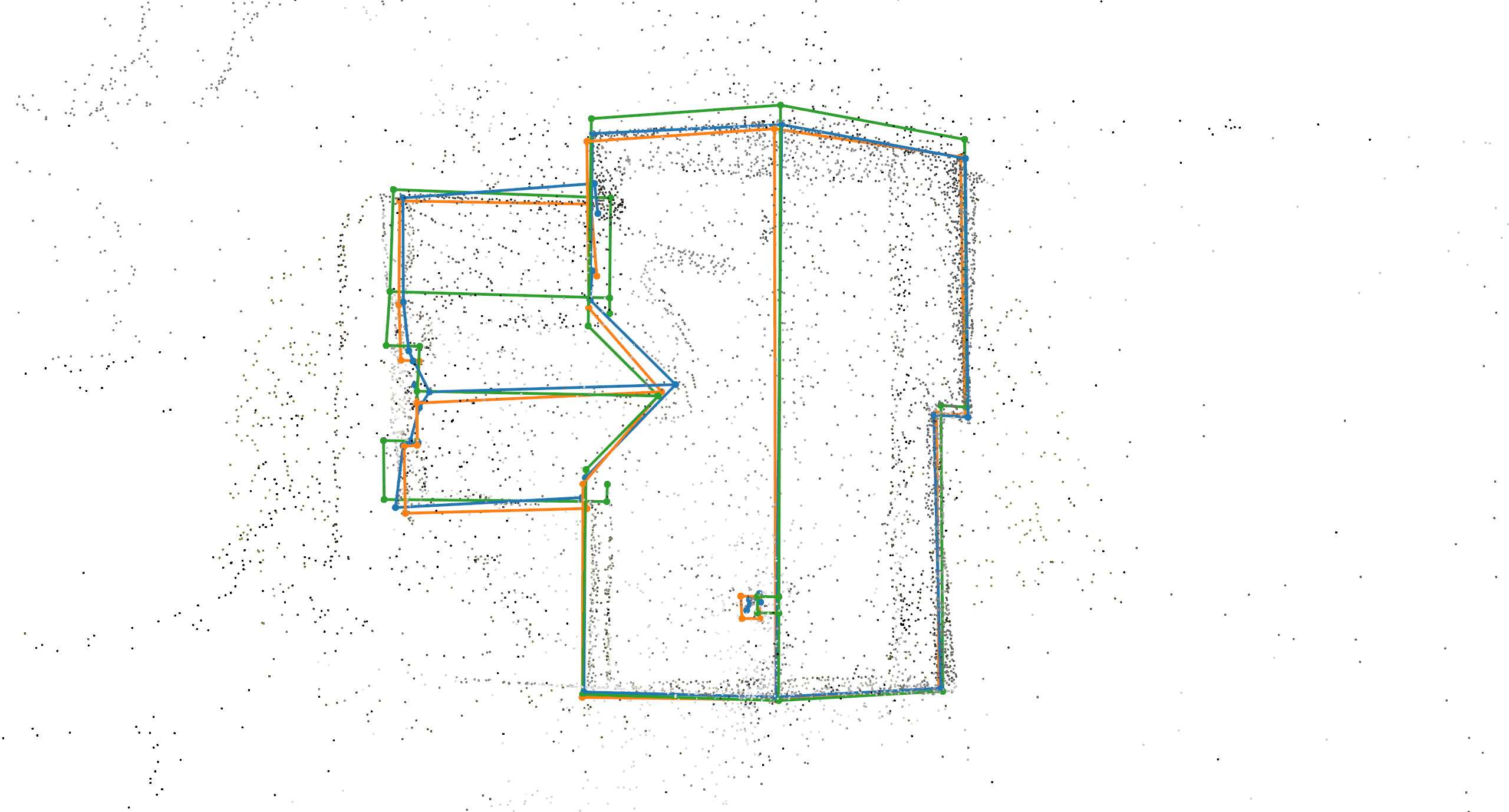}

  \vspace{0.6mm}
  \qualpanel{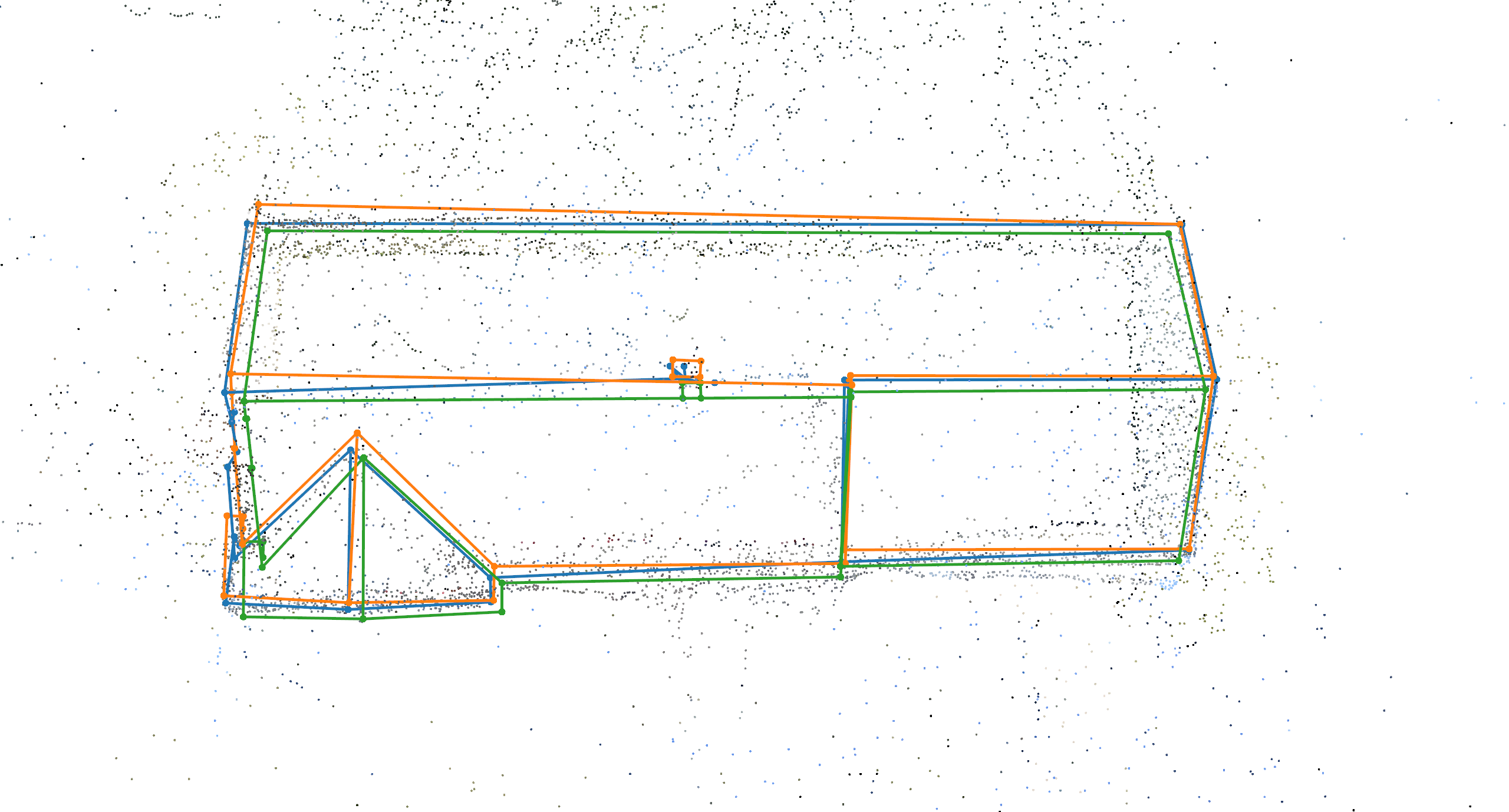}\hfill
  \qualpanel{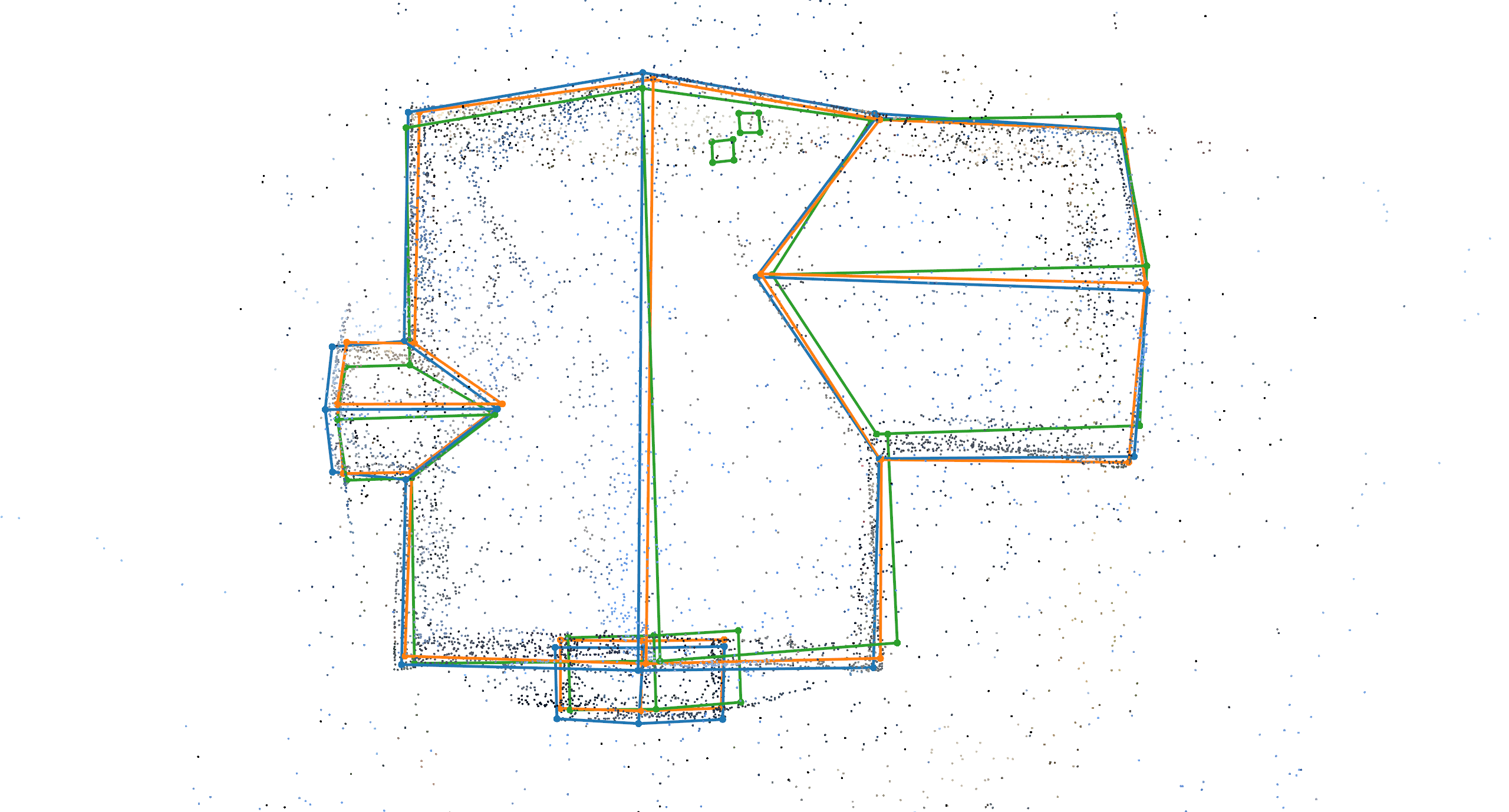}\hfill
  \qualpanel{0c36b0e22d1}

  \vspace{0.6mm}
  \qualpanel{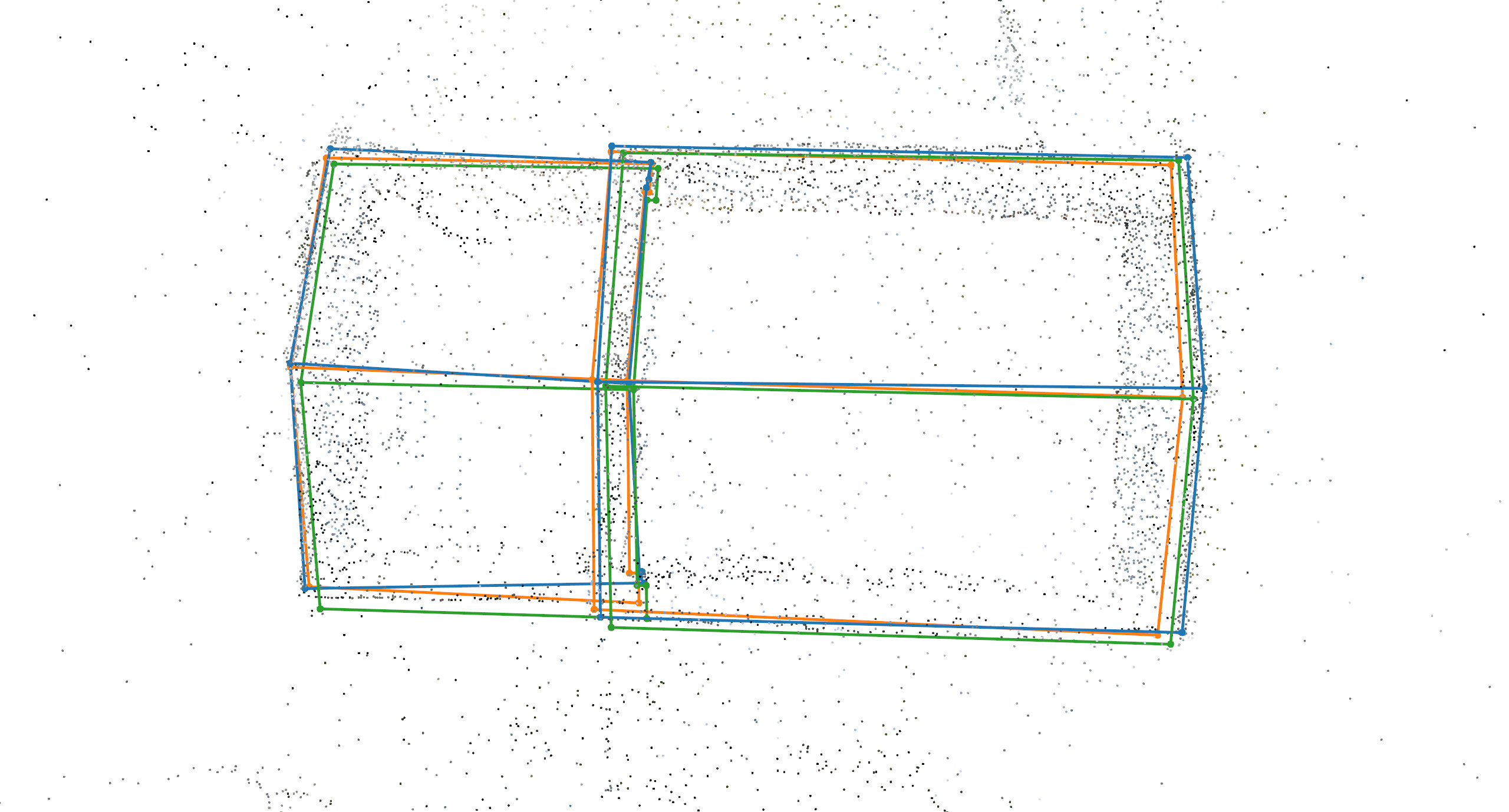}\hfill
  \qualpanel{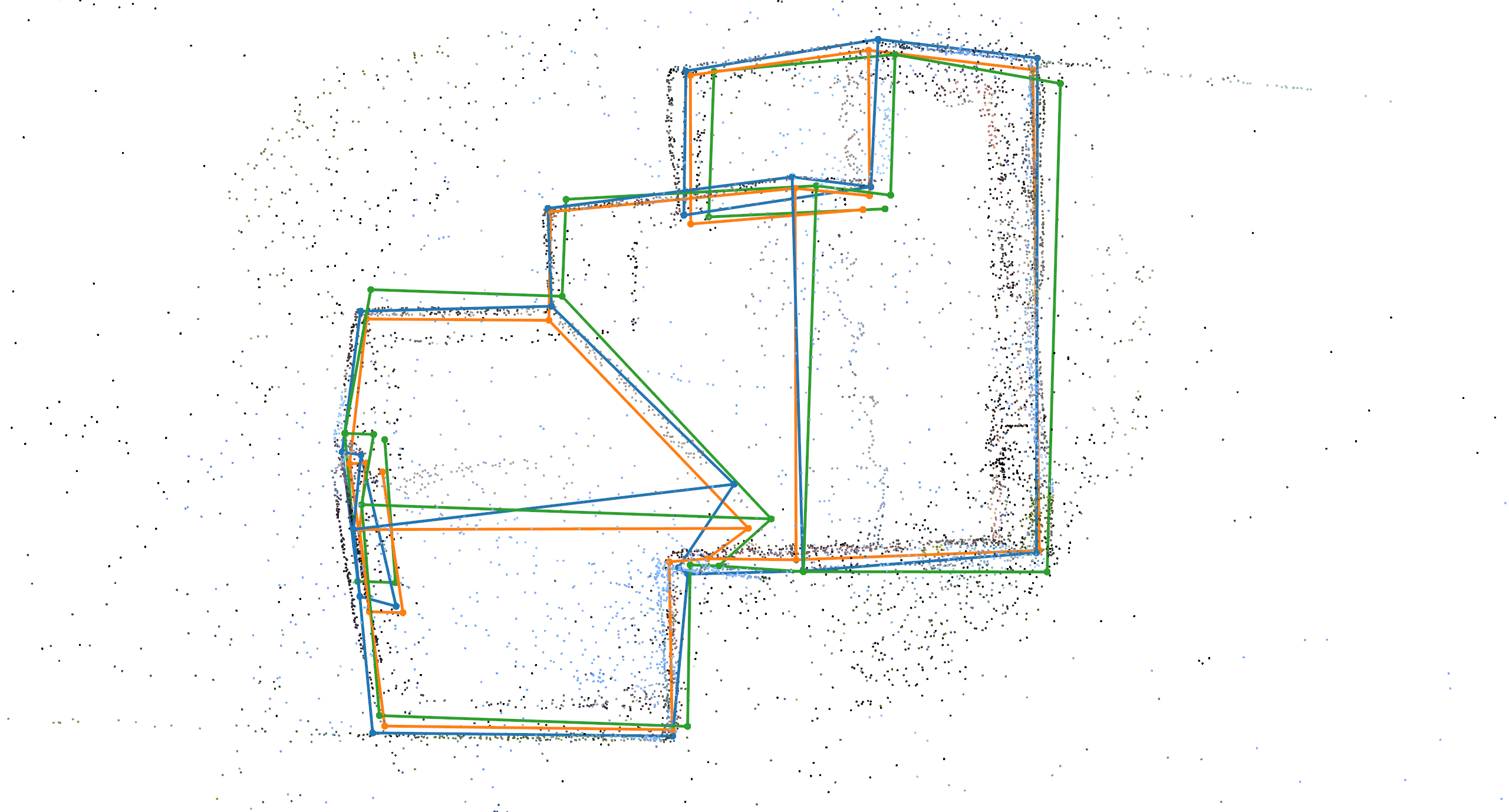}\hfill
  \qualpanel{11dc4981174}

  \vspace{1mm}
  \caption{Qualitative comparison on the first 12 samples of the HoHo
  validation split~\cite{s23dr2026}. Each panel overlays the ground truth
  (blue), WireDiT (orange), and Hanning~\etal~\cite{hanning2026edge} (green) on
  the input point cloud. We use the best model for each method. Overall, our reconstructions look slightly better as a whole, but remain somewhat misaligned in several examples. Four of these scenes also appear in \cref{fig:qualitative_main} of the main paper.}
  \label{fig:qualitative_first_twelve}
  \end{minipage}
\end{figure*}

Figure~\ref{fig:qualitative_first_twelve} compares our results with
Hanning~\etal~\cite{hanning2026edge} on the HoHo validation
set~\cite{s23dr2026}. To avoid cherry-picking, we simply take the first 12
validation samples. We use our best model and the best model from
Hanning~\etal, and show both predictions together with the ground truth from the same viewpoint.

Overall, our reconstructions look a slightly better as a whole and usually follow
the main roof structure more closely. They are, however, still slightly misaligned in
some examples, even when the predicted structure is otherwise correct.
Hanning~\etal sometimes align individual edges better, which agrees with their
edge-focused formulation and the quantitative results in the main paper.

\subsection{Challenging and Failure Cases}

\begin{figure*}[p]
  \centering
  \begin{minipage}[t]{\textwidth}
  \centering
  {\small
    \textcolor[RGB]{31,119,180}{\rule{2.4mm}{2.4mm}}~Ground truth
    \hspace{8mm}
    \textcolor[RGB]{255,127,14}{\rule{2.4mm}{2.4mm}}~WireDiT (ours)
    \hspace{8mm}
    \textcolor[RGB]{44,160,44}{\rule{2.4mm}{2.4mm}}~Hanning~\etal~\cite{hanning2026edge}
  }

  \vspace{1mm}
  \challengepanel{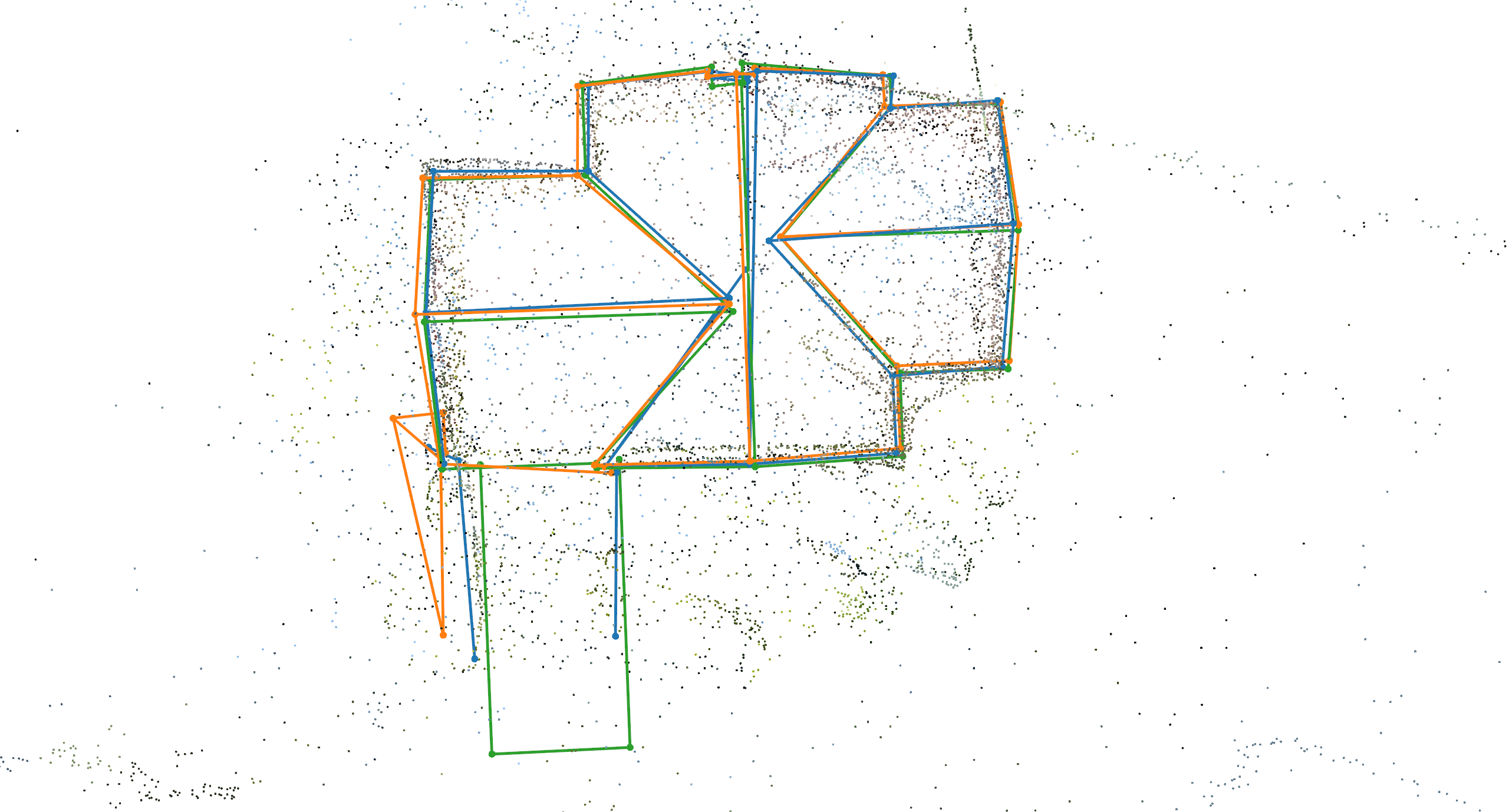}\hfill
  \challengepanel{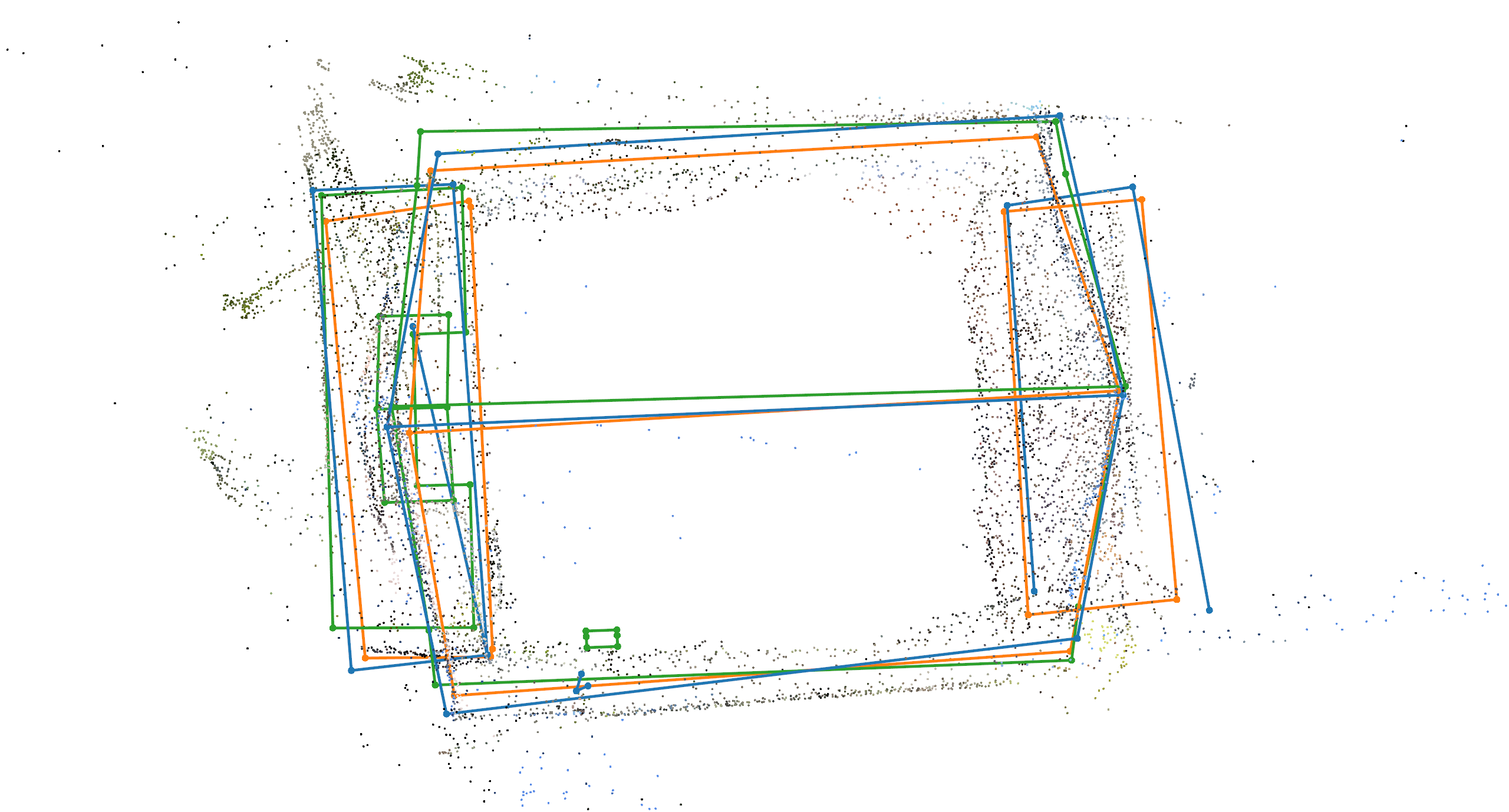}\hfill
  \challengepanel{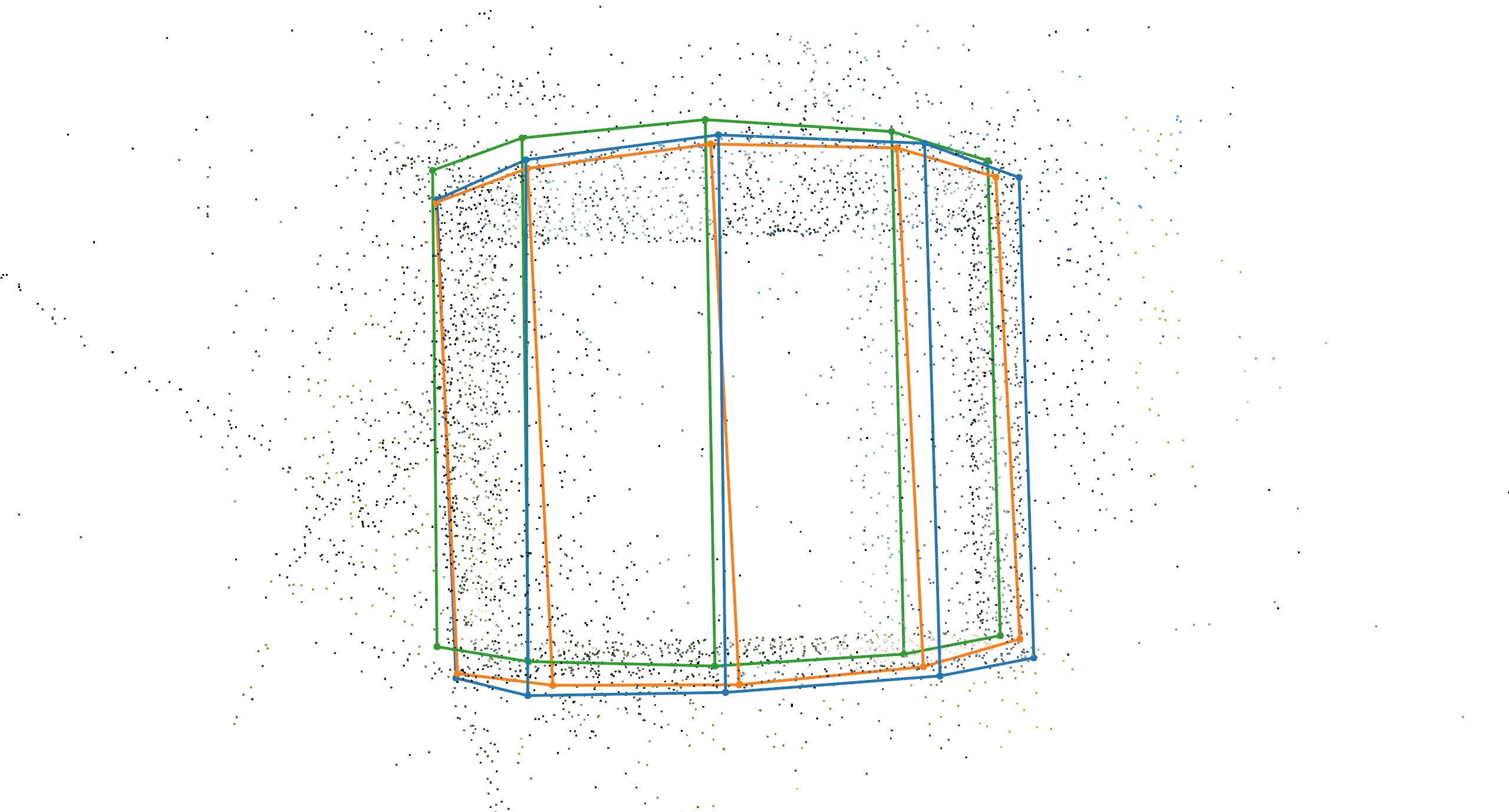}

  \vspace{0.6mm}
  \challengepanel{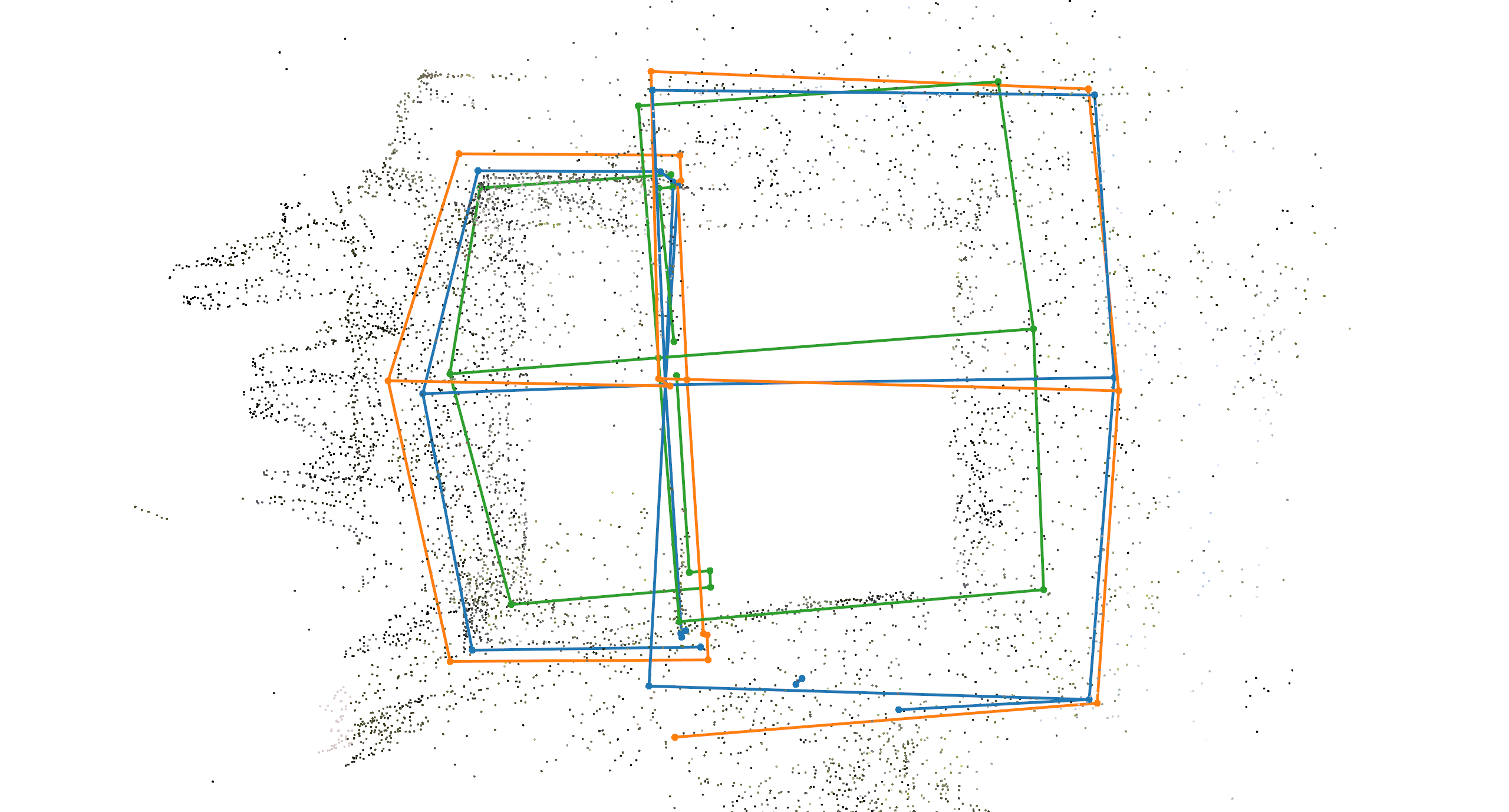}\hfill
  \challengepanel{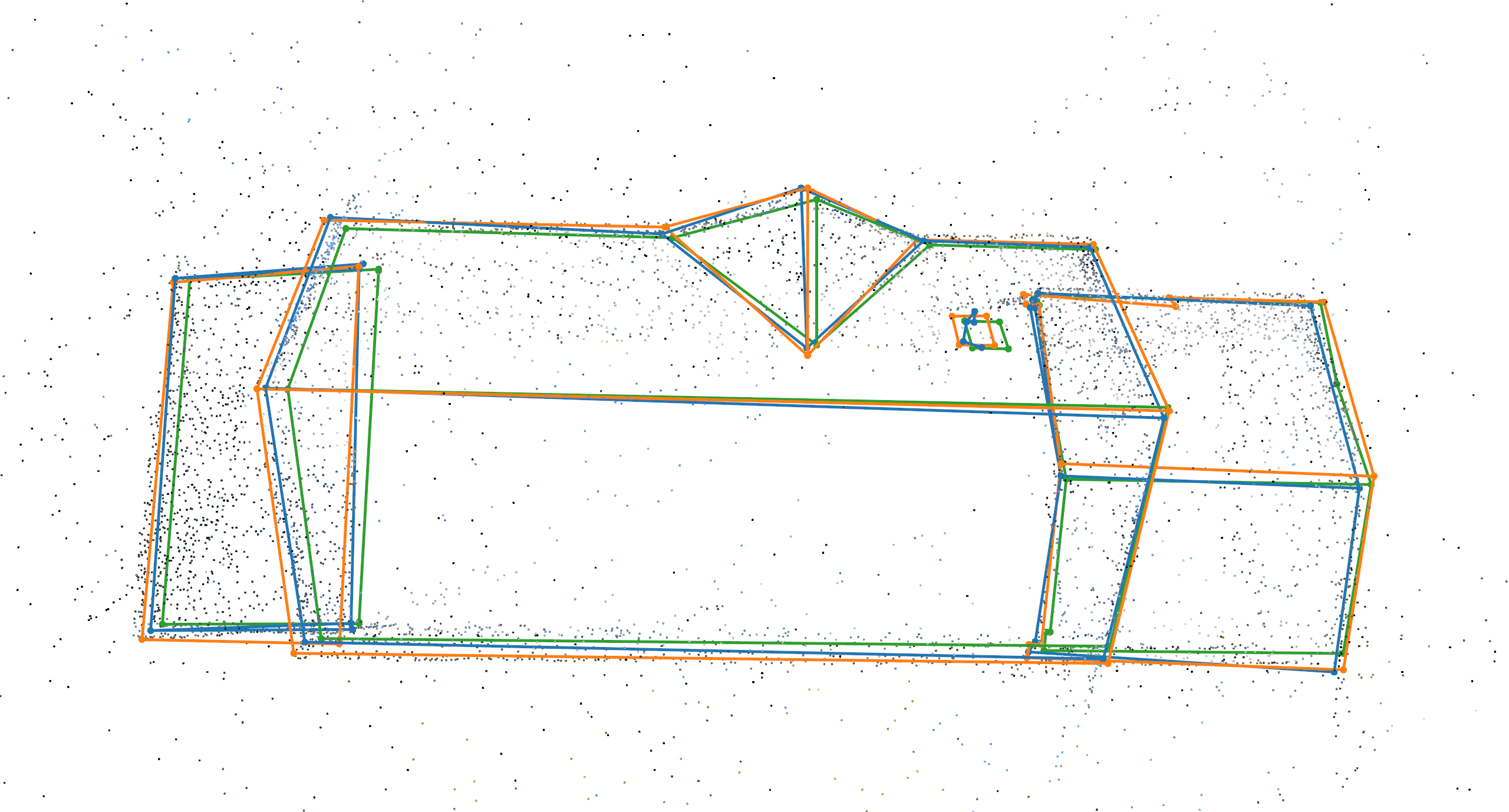}\hfill
  \challengepanel{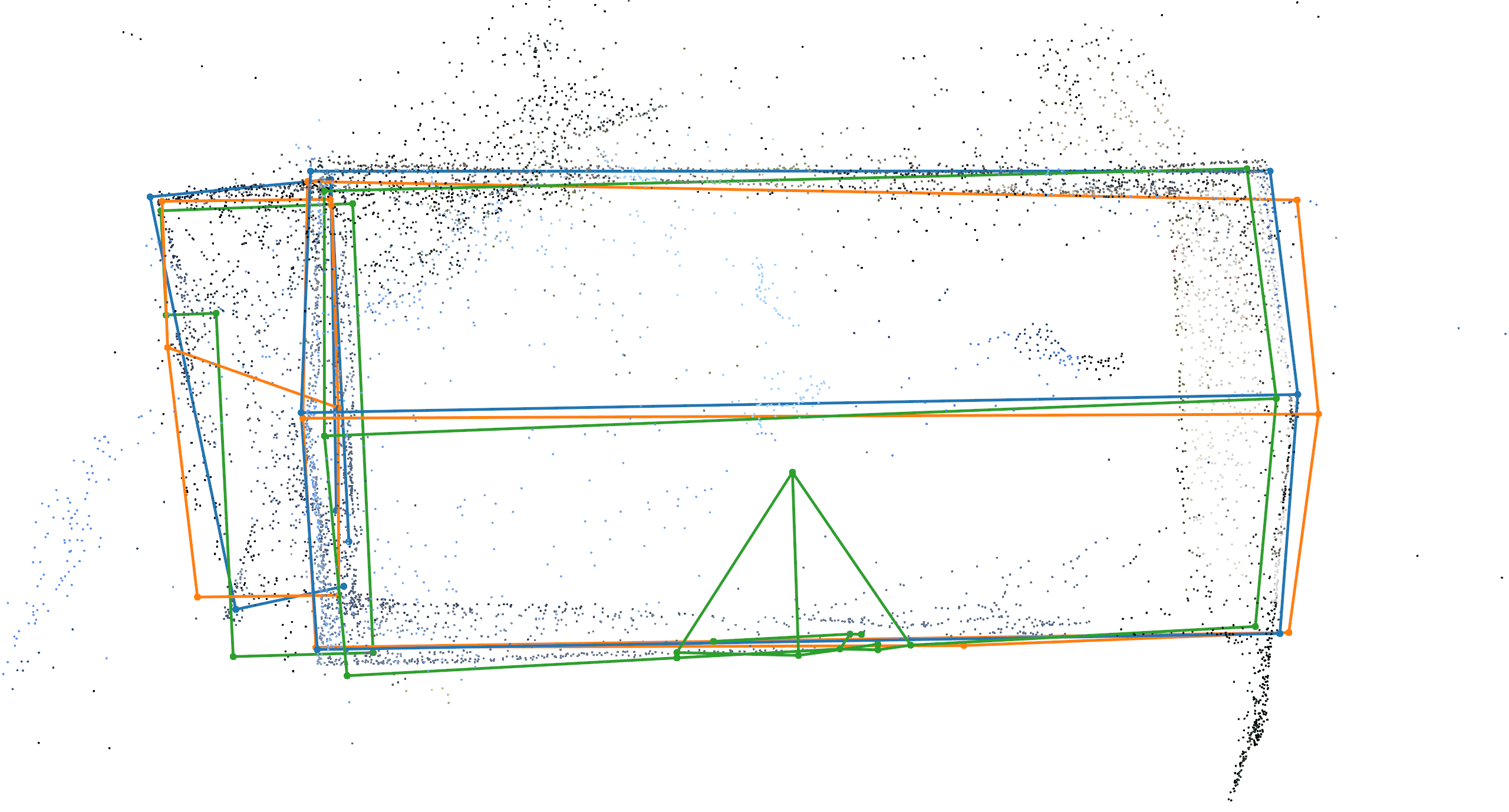}

  \vspace{0.6mm}
  \challengepanel{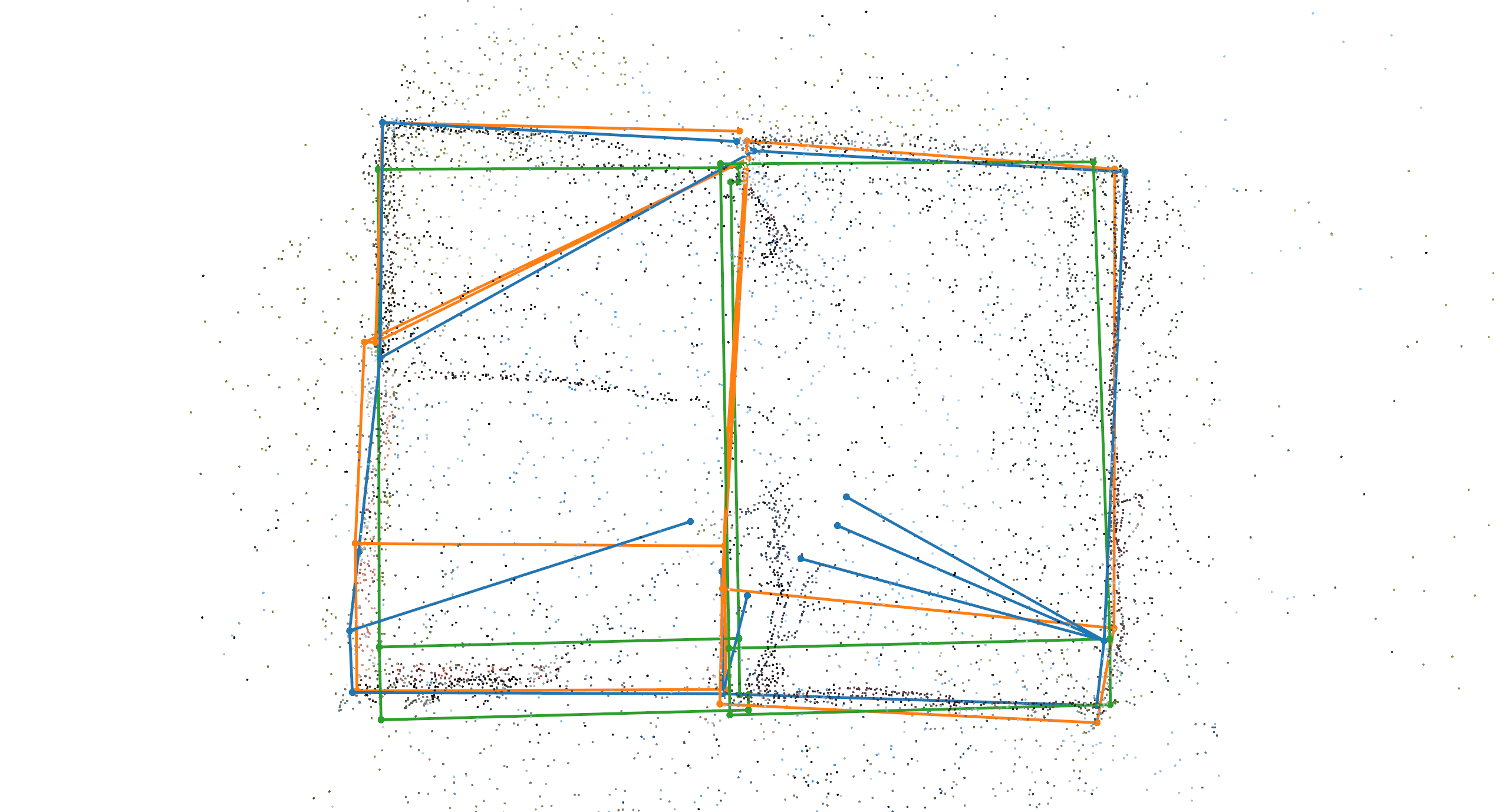}\hfill
  \challengepanel{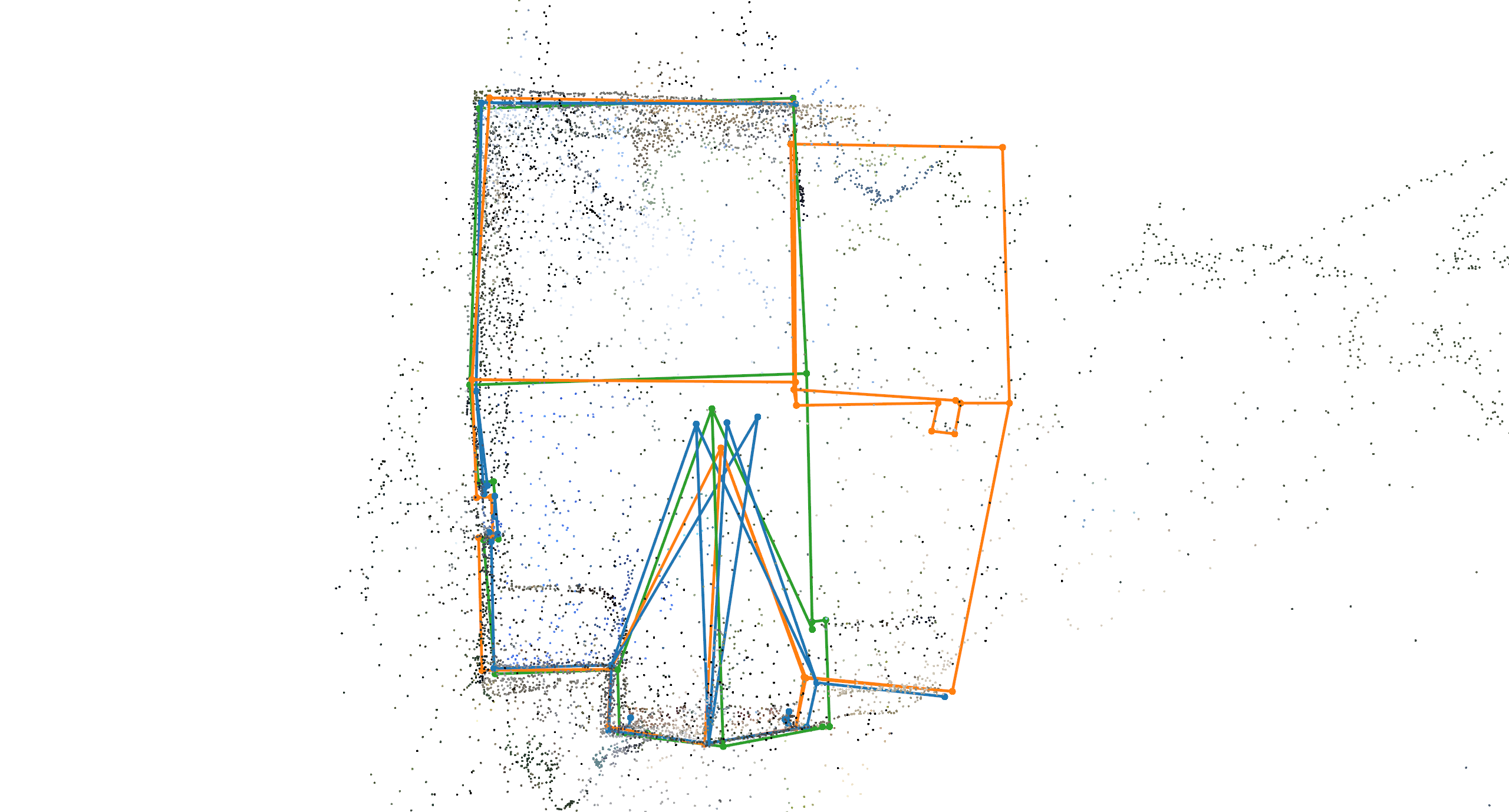}\hfill
  \challengepanel{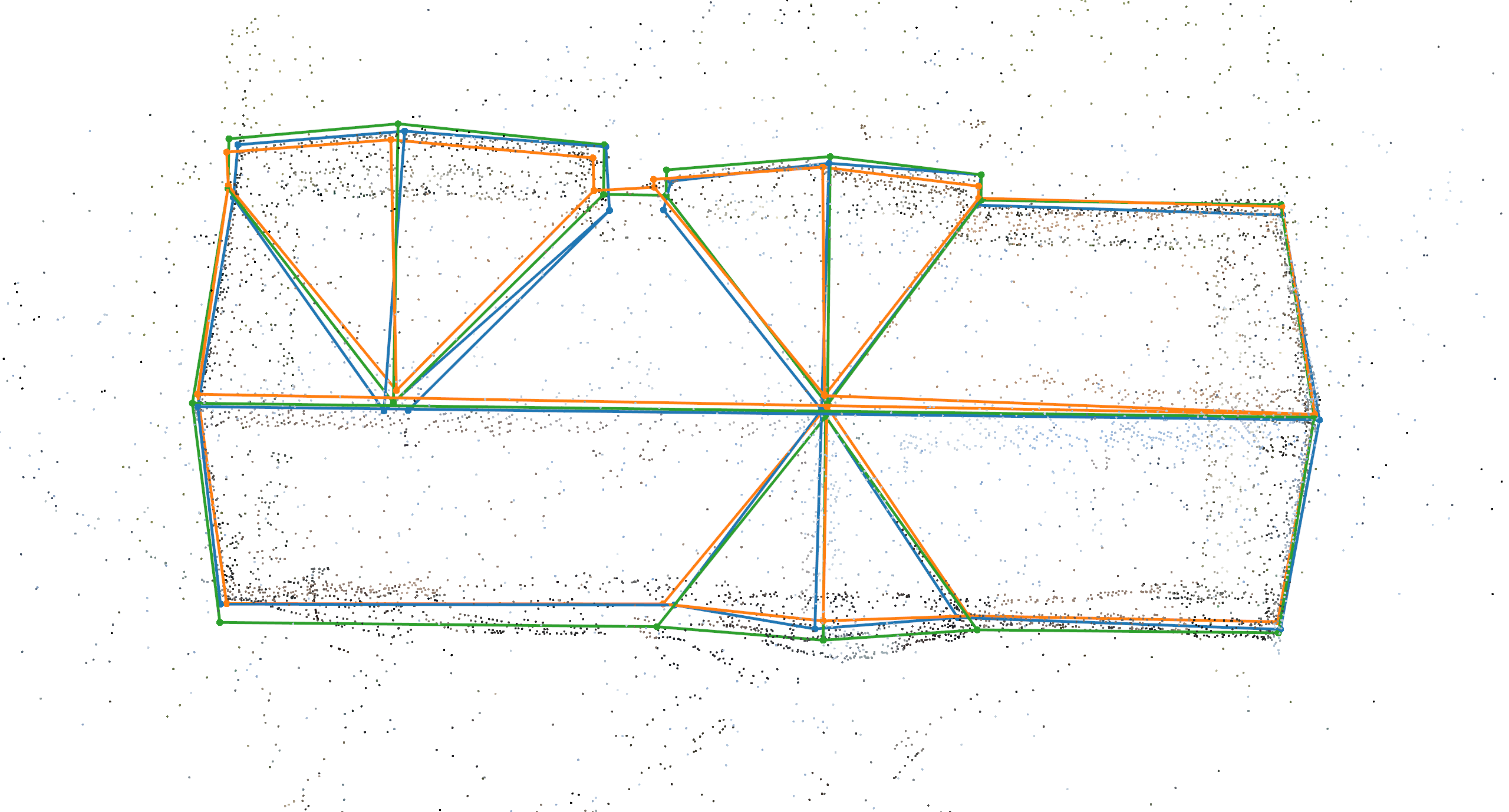}

  \vspace{0.6mm}
  \hfill
  \challengepanel{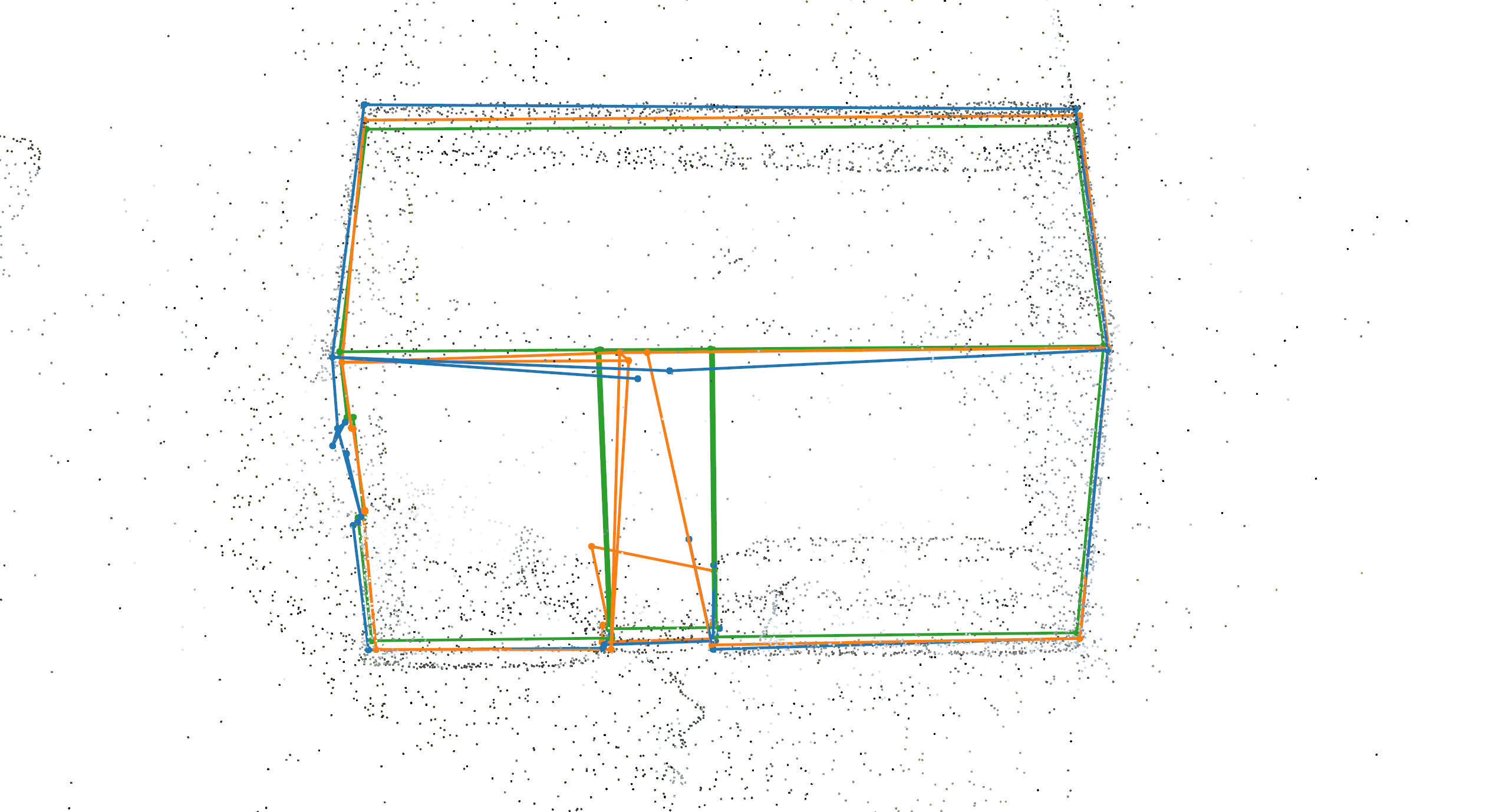}\hfill
  \challengepanel{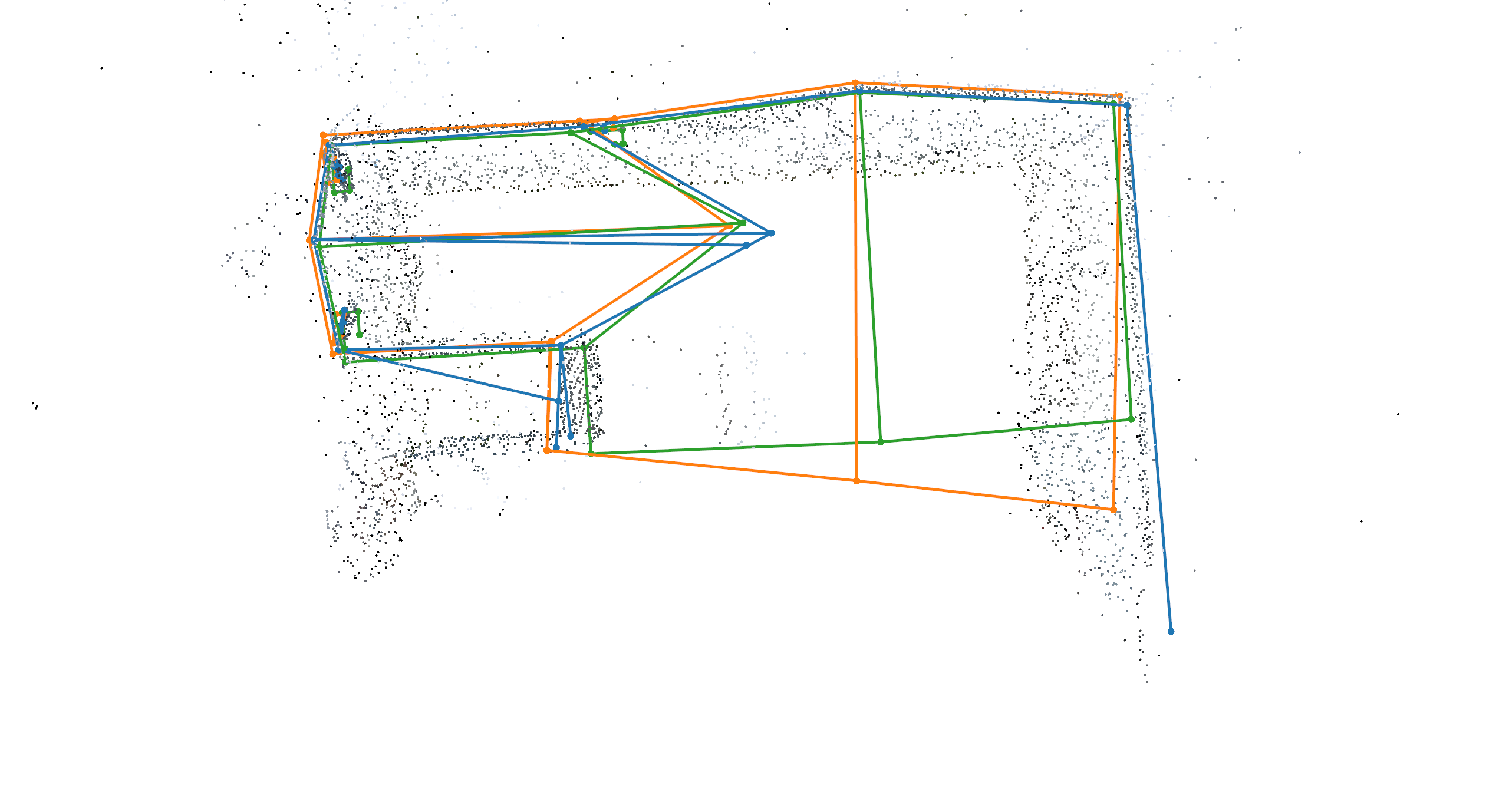}\hfill\null

  \vspace{1mm}
  \caption{11 selected challenging and failure cases from the HoHo validation
  set~\cite{s23dr2026}. Each panel overlays the ground truth (blue), WireDiT
  (orange), and Hanning~\etal~\cite{hanning2026edge} (green) on the input point
  cloud. The examples show errors under noisy or incomplete observations,
  complex roof topology, difficult junctions, and small structures.}
  \label{fig:qualitative_challenging}
  \end{minipage}
\end{figure*}

Figure~\ref{fig:qualitative_challenging} adds more examples
to Figure~\ref{fig:qualitative_first_twelve} with 11 selected
challenging or failure cases from the same HoHo validation set~\cite{s23dr2026}. These scenes
include noisy or incomplete point support, large multi-part roof layouts,
difficult roof junctions, and small structures. We again compare the best WireDiT and Hanning~\etal models against the ground truth from an identical viewpoint.

WireDiT often recovers the main roof layout even in these difficult scenes, but the examples also show its limitations. The most common errors are local vertex and edge misalignment, and missing or spurious edges near complex junctions and small structures. Neither method dominates every case:
Hanning~\etal can align some local edges more accurately, while also producing
incorrect connectivity or larger structural errors in other examples.
These cases motivate future work as problem is not solved yet.

\section{GT Noise in the HoHo Training Split}
\label{sec:gt_noise}

\begin{figure*}[t]
  \centering
  \begin{minipage}[t]{\textwidth}
  \centering
  {\small
    \textcolor[RGB]{44,160,44}{\rule{2.4mm}{2.4mm}}~Ground-truth wireframe
    \hspace{8mm}
    \textcolor[RGB]{80,80,80}{\rule{2.4mm}{2.4mm}}~Input point cloud
  }

  \vspace{1mm}
  \badgtpanel{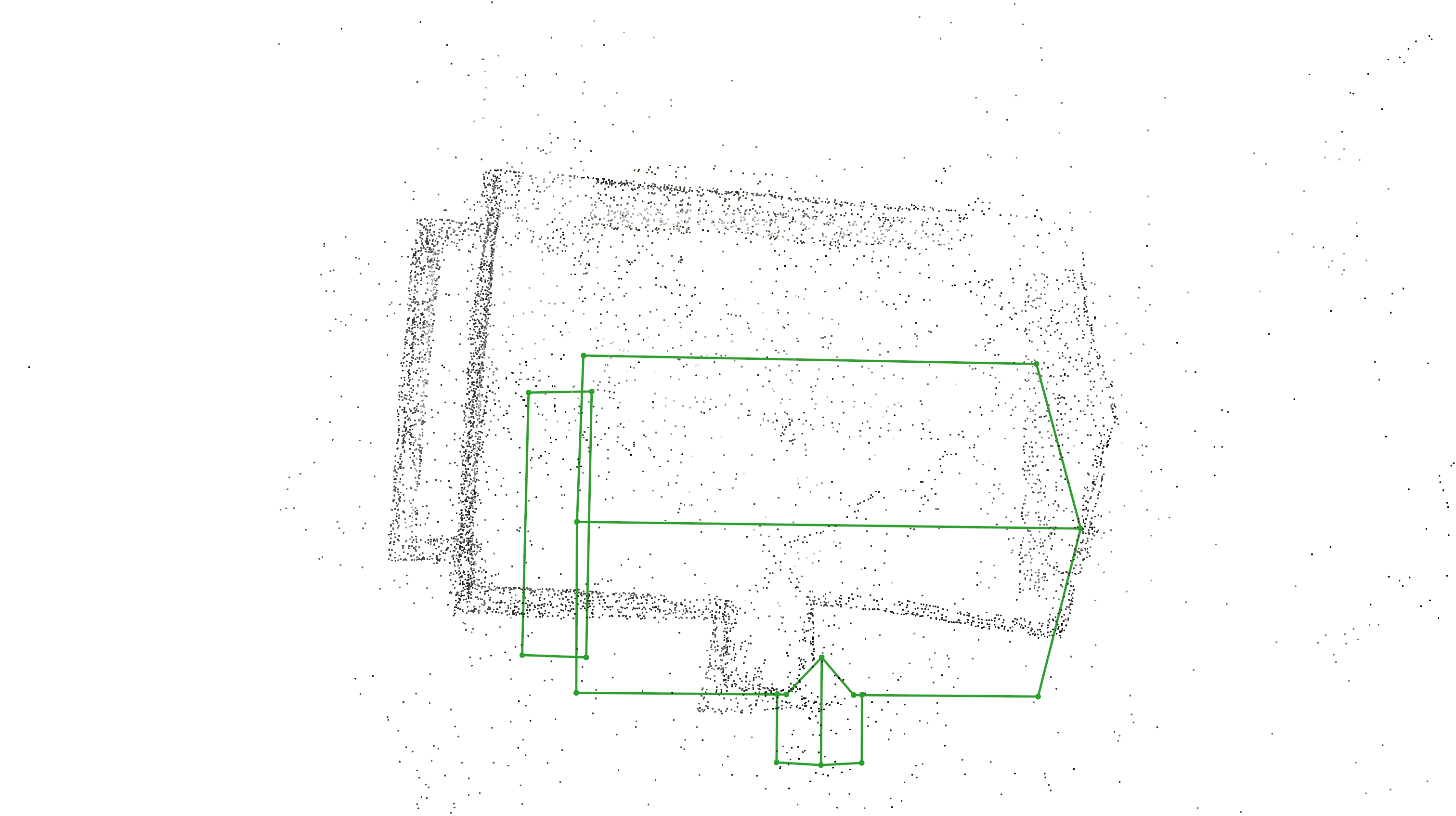}{GT displaced by $16$~m}\hfill
  \badgtpanel{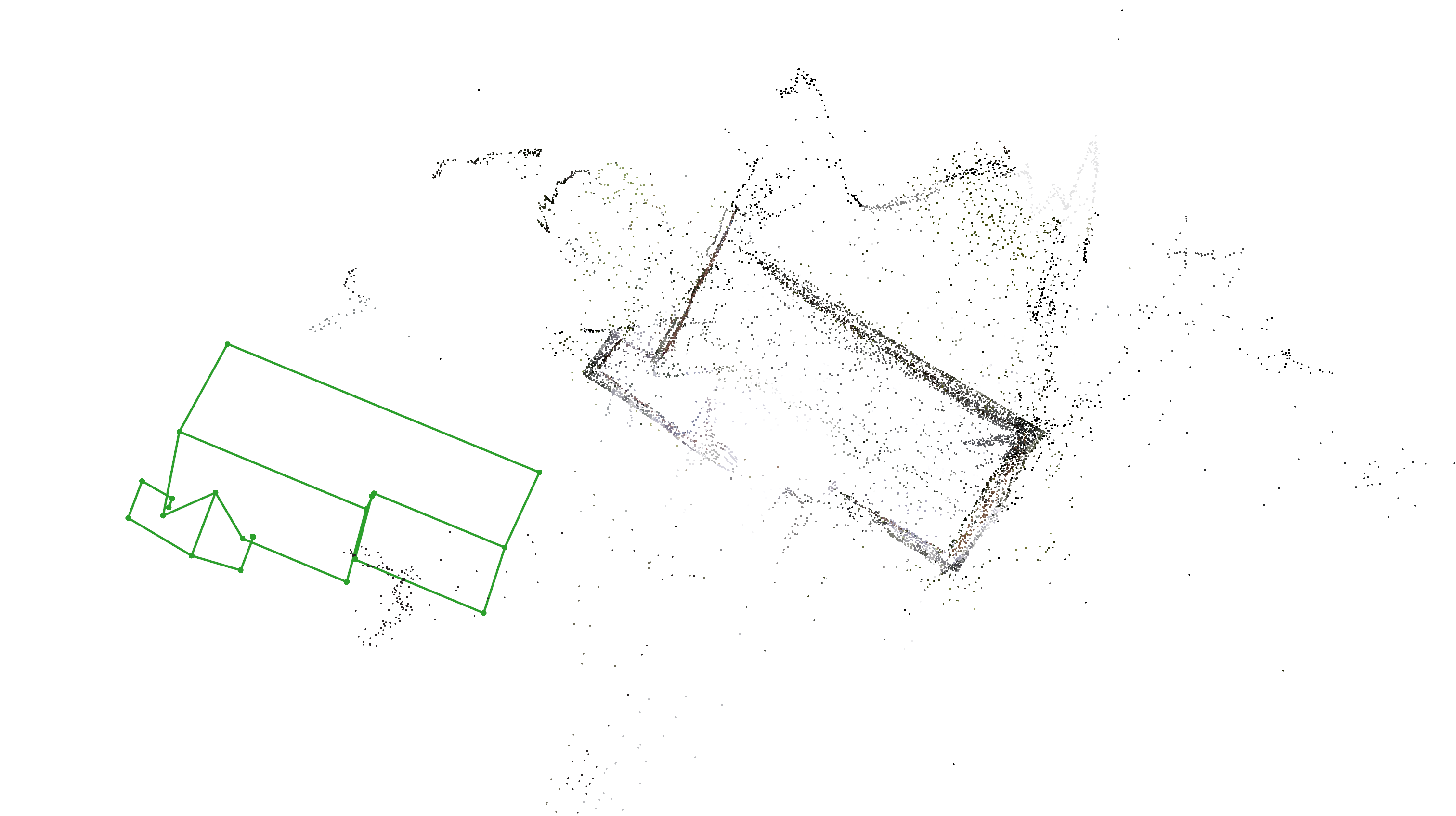}{GT displaced by $34$~m}\hfill
  \badgtpanel{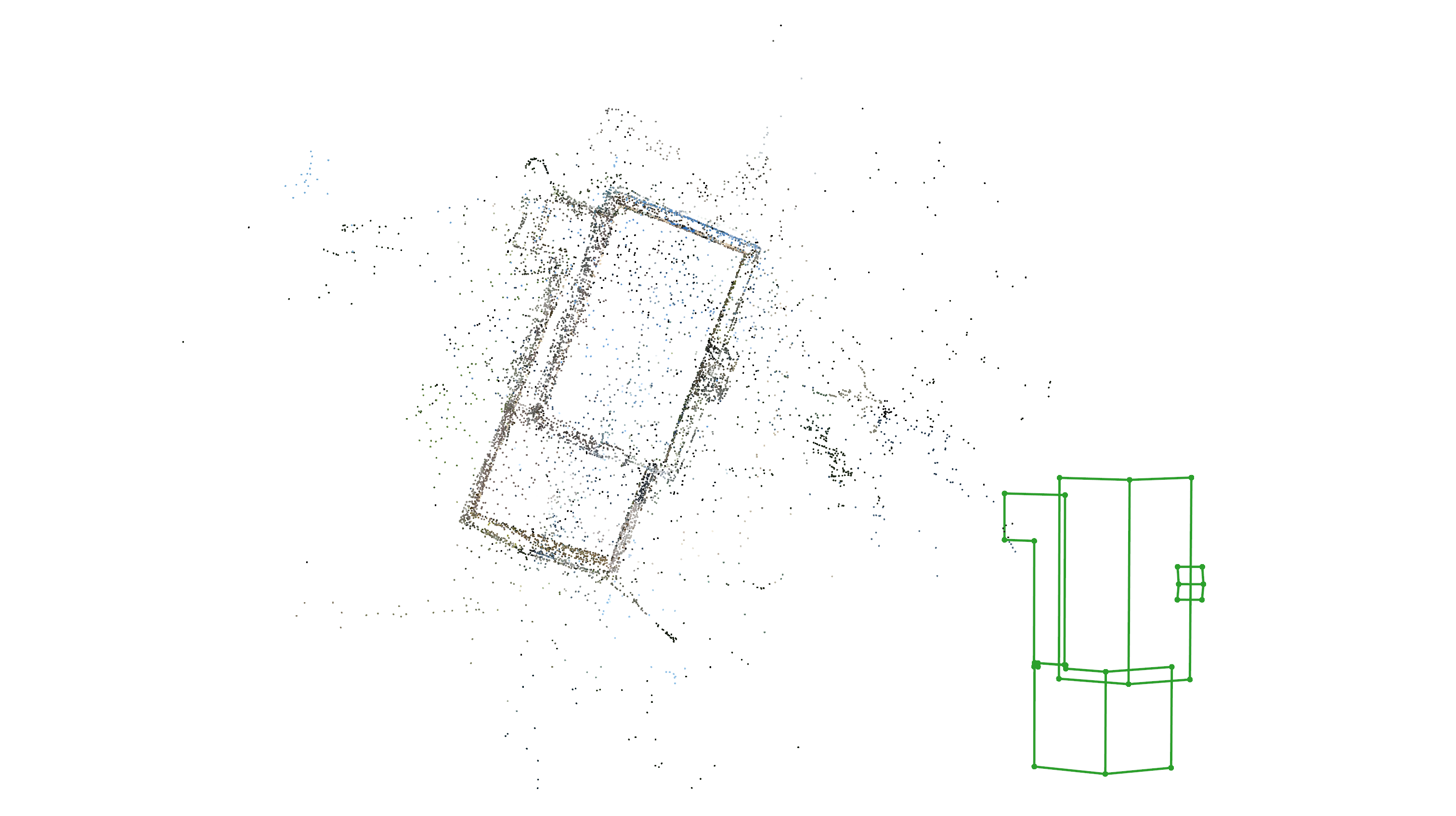}{GT displaced by $43$~m}

  \vspace{1.2mm}
  \badgtpanel{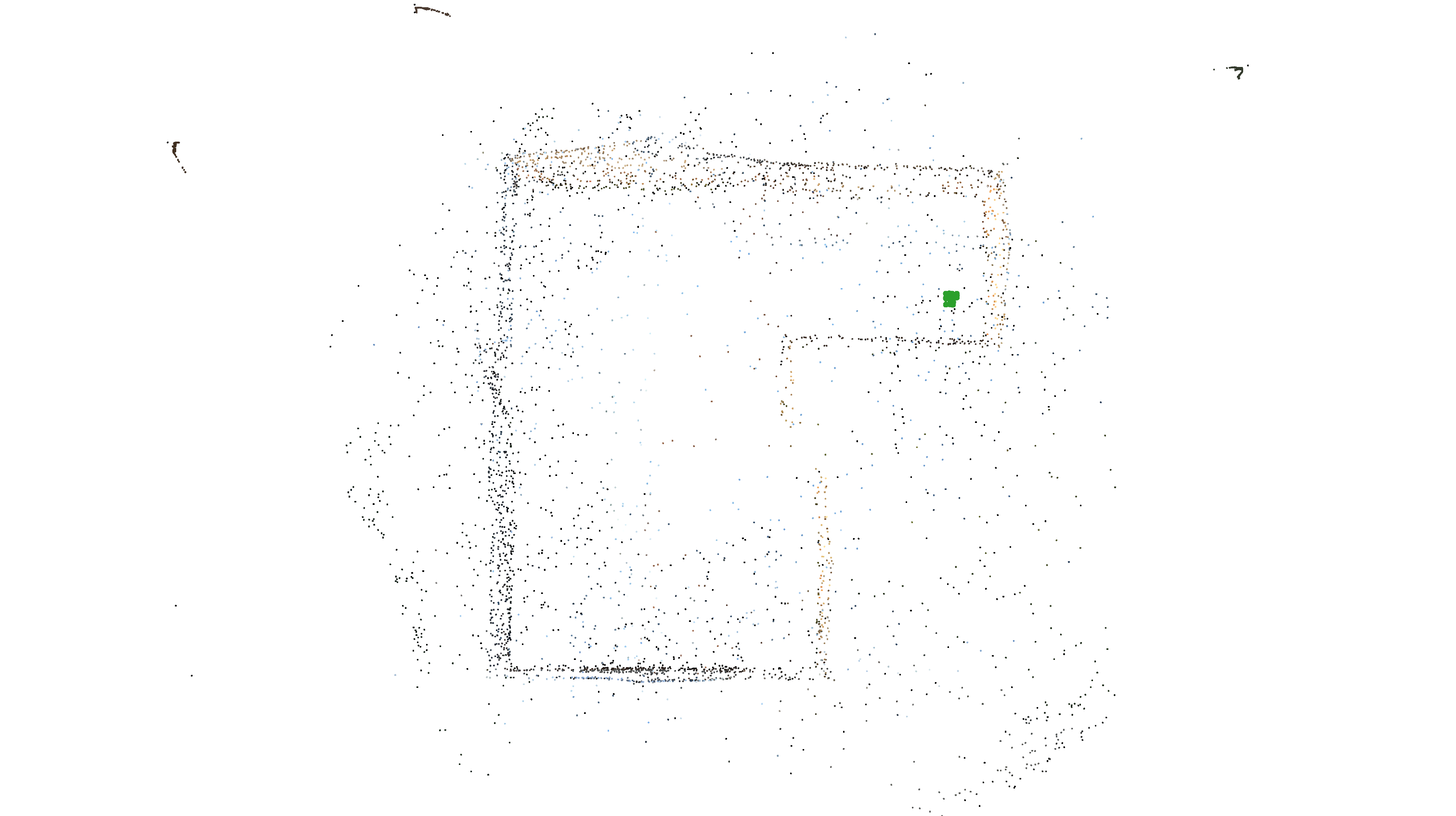}{cloud diverged over $0.7$~km}\hfill
  \badgtpanel{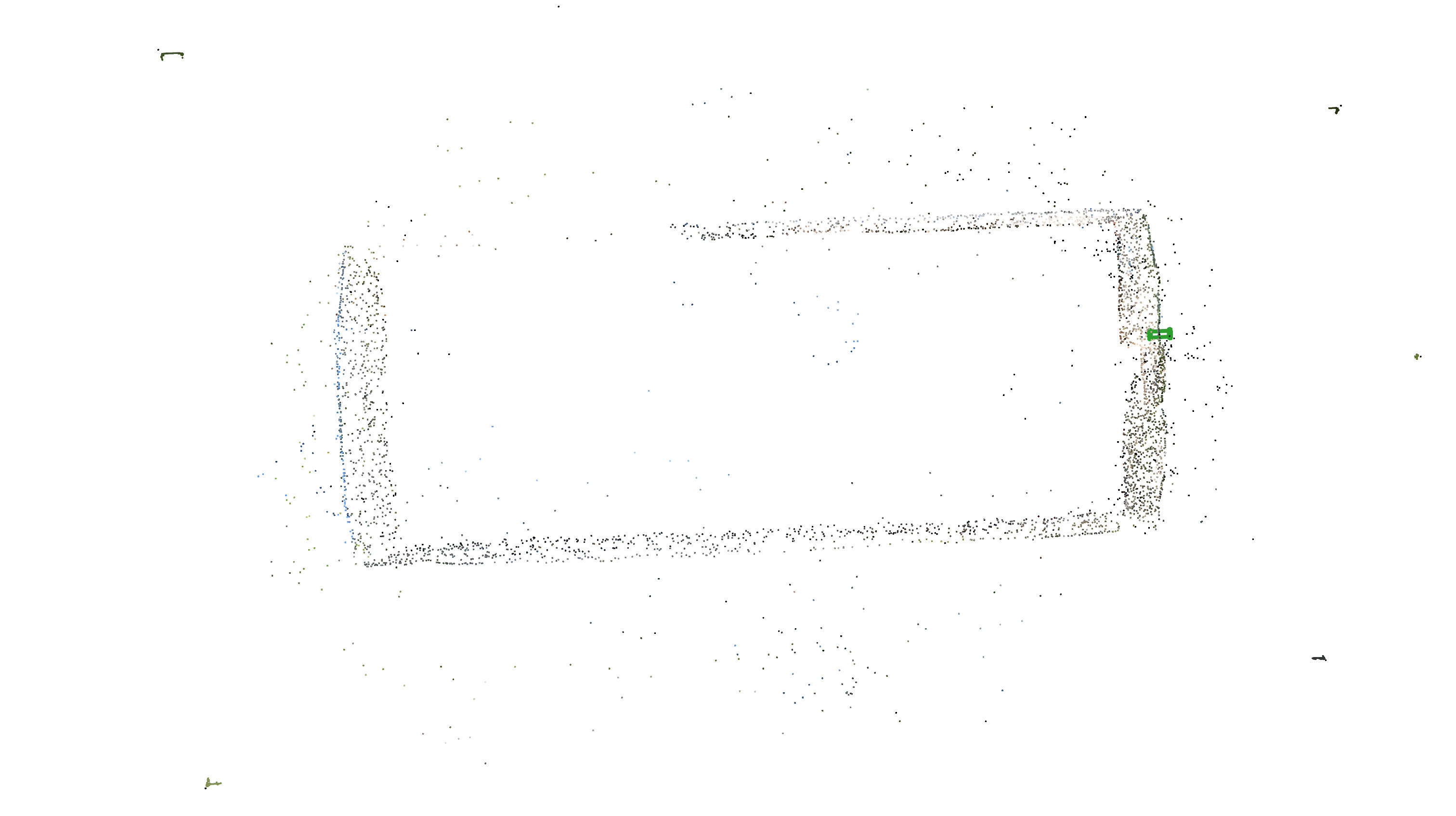}{cloud diverged over $0.9$~km}\hfill
  \badgtpanel{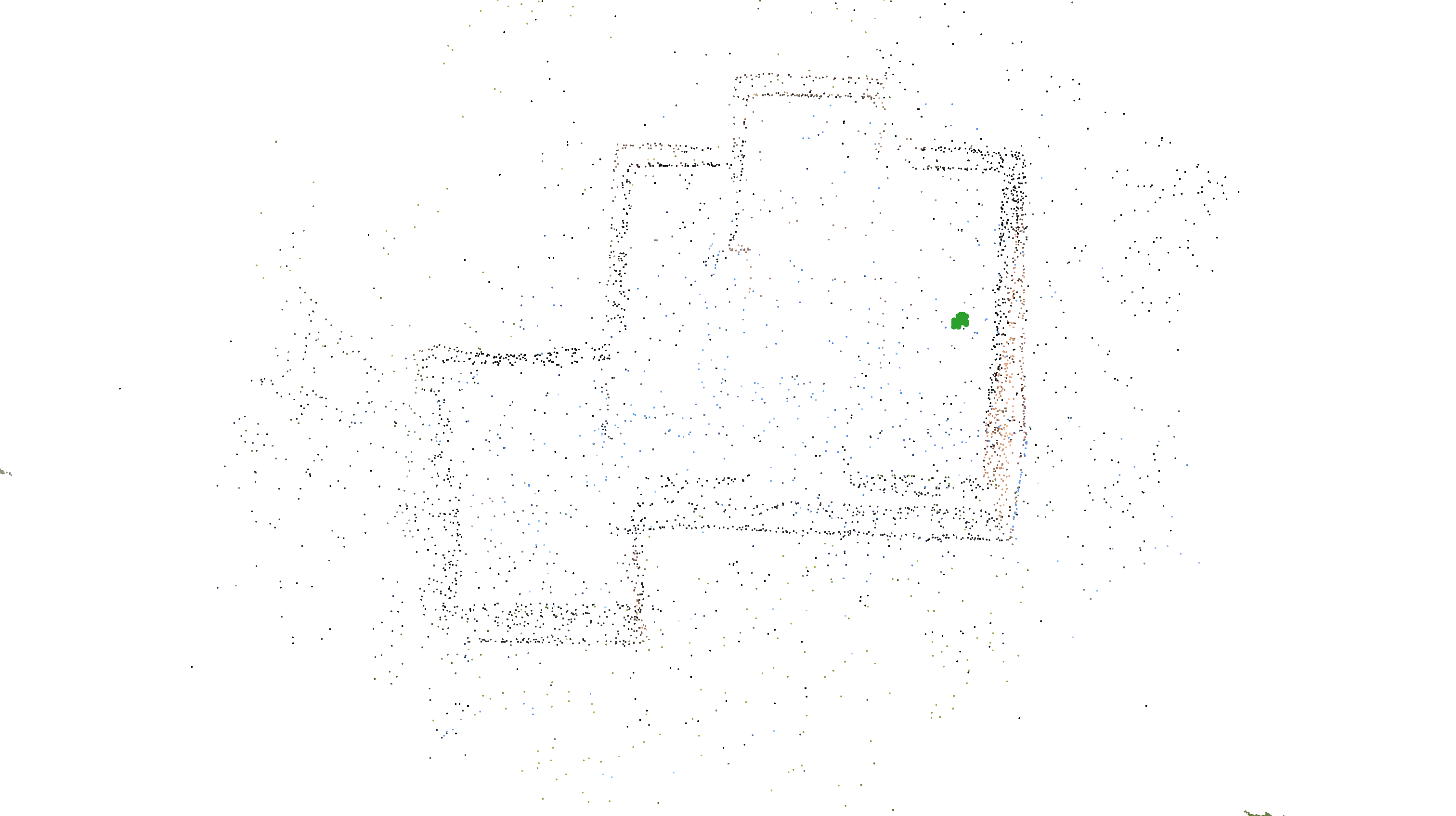}{cloud diverged over $0.9$~km}

  \vspace{1mm}
  \caption{Misleading ground truth in the HoHo training
  set~\cite{s23dr2026}. All six samples score $\mathrm{HSS}=0.000$ when evaluated with predictions of our best model. \textbf{Top row:} the annotation is structurally correct but offset from the observations. \textbf{Bottom row:} the point cloud is of a different scale than ground-truth wireframe. Such samples provide targets that are unpredictable from the input and
  are removed before training.}
  \label{fig:bad_gt_train}
  \end{minipage}
\end{figure*}

Beyond the model errors discussed above, a small fraction of the HoHo training
samples~\cite{s23dr2026} carry ground-truth annotations that cannot be matched to the observed geometry at all. This motivates the preprocessing sanity check described in the main paper, which removes the $115$ training scenes where our best model scores below $\mathrm{HSS}{=}0.05$. Such a sample is unlearnable by the network: the target is
not supported by any evidence in the input. Figure~\ref{fig:bad_gt_train} shows
six removed scenes, all of which score exactly $\mathrm{HSS}=0.000$, to show typical errors in the annotations.

Two distinct failure modes appear. In the first (top row), the wireframe
annotation is structurally plausible but displaced with respect to the point cloud. The building outline and roof topology are
correct, yet no vertex lies anywhere near the surface that supports it. 

In the second (bottom row), the recovered
point clouds are of a different scale compared to the ground-truth wireframe. Here, the failure is in
the point cloud rather than the annotation, but the effect on training is the same.

Both modes inject targets that are unpredictable from the input: a diffusion model
trained on them is asked to denoise towards a location for which the encoder
sees no evidence, so the resulting gradient signal is misleading. Filtering them out is therefore not a form of cherry-picking but a
removal of corrupted supervision. 

It is worth mentioning that such misleading scenes are also present in the validation set. To maintain reproducibility and fair comparison, we evaluate on the original, non-filtered set. To further support the community, the list of the corrupted training samples will be released with the code.

\section{Building3D Tallinn Implementation Details}
\label{sec:b3d_details}

On Building3D~\cite{wang2023building3d} we train a \emph{single-stage} variant of
WireDiT on the $29{,}347$ Tallinn training buildings, holding out $3{,}271$ of
them as a validation split for model selection; the results reported in the main
paper are measured on the official $3{,}472$-building test set.
The airborne clouds are rotated from their original Z-up
frame into the model's Y-up convention, and each building is normalized by its
median and $95$th-percentile radius as on HoHo. Each input is $8{,}192$ sampled
LiDAR returns carrying XYZ, RGB, NIR, and intensity; no roof-semantic channels
are used, since the Gestalt and ADE20k labels of \cref{sec:gestalt_taxonomy}
exist only in the ground-level setting. We train for $2{,}500$ epochs
with AdamW~\cite{loshchilov2017decoupled}, global batch size $256$, peak learning
rate $5.8\cdot10^{-4}$, linear warmup followed by cosine decay, and bfloat16
precision. At inference we fuse $64$ yaw-rotated predictions by
confidence-weighted corner clustering and edge voting, which replaces the medoid
consensus used on HoHo.

\section{Building3D Tallinn Qualitative Results}

\begin{figure*}[p]
  \centering
  \begin{minipage}[t]{\textwidth}
  \centering
  {\small
    \textcolor[RGB]{90,90,90}{\rule{2.4mm}{2.4mm}}~Input point cloud
    \hspace{8mm}
    \textcolor[RGB]{255,127,14}{\rule{2.4mm}{2.4mm}}~WireDiT prediction
  }

  \vspace{1mm}
  \bthreepanel{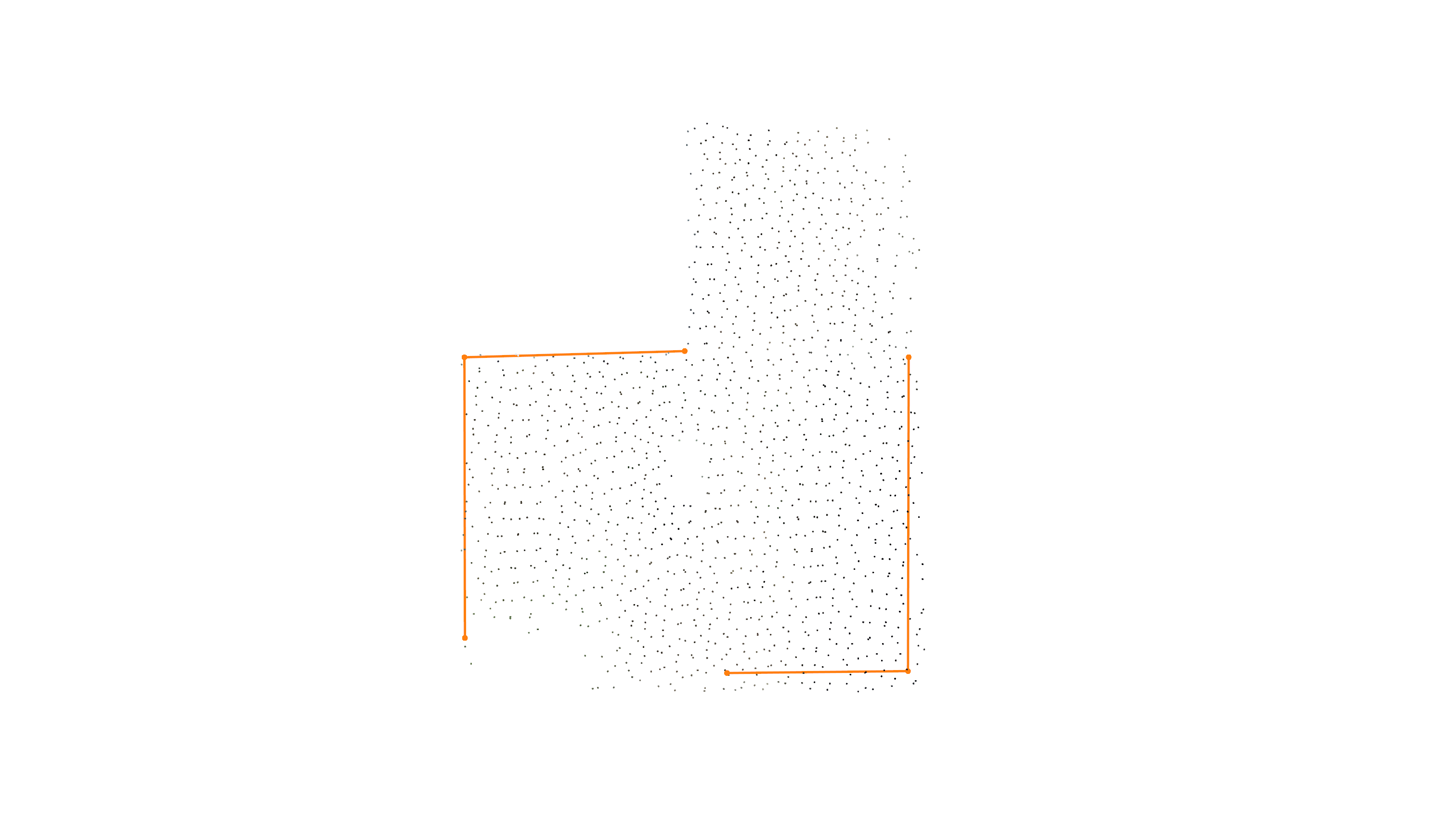}\hfill
  \bthreepanel{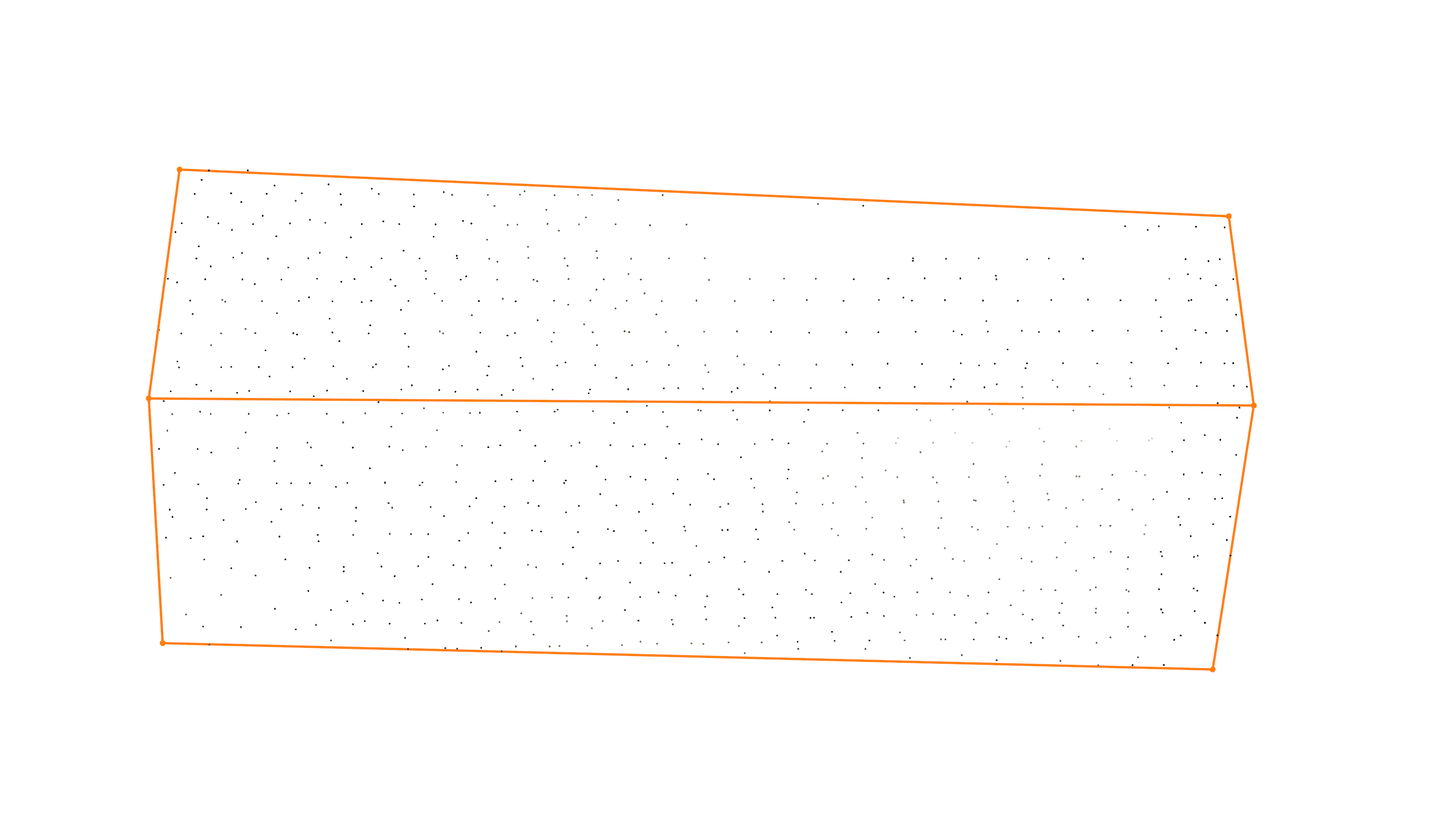}\hfill
  \bthreepanel{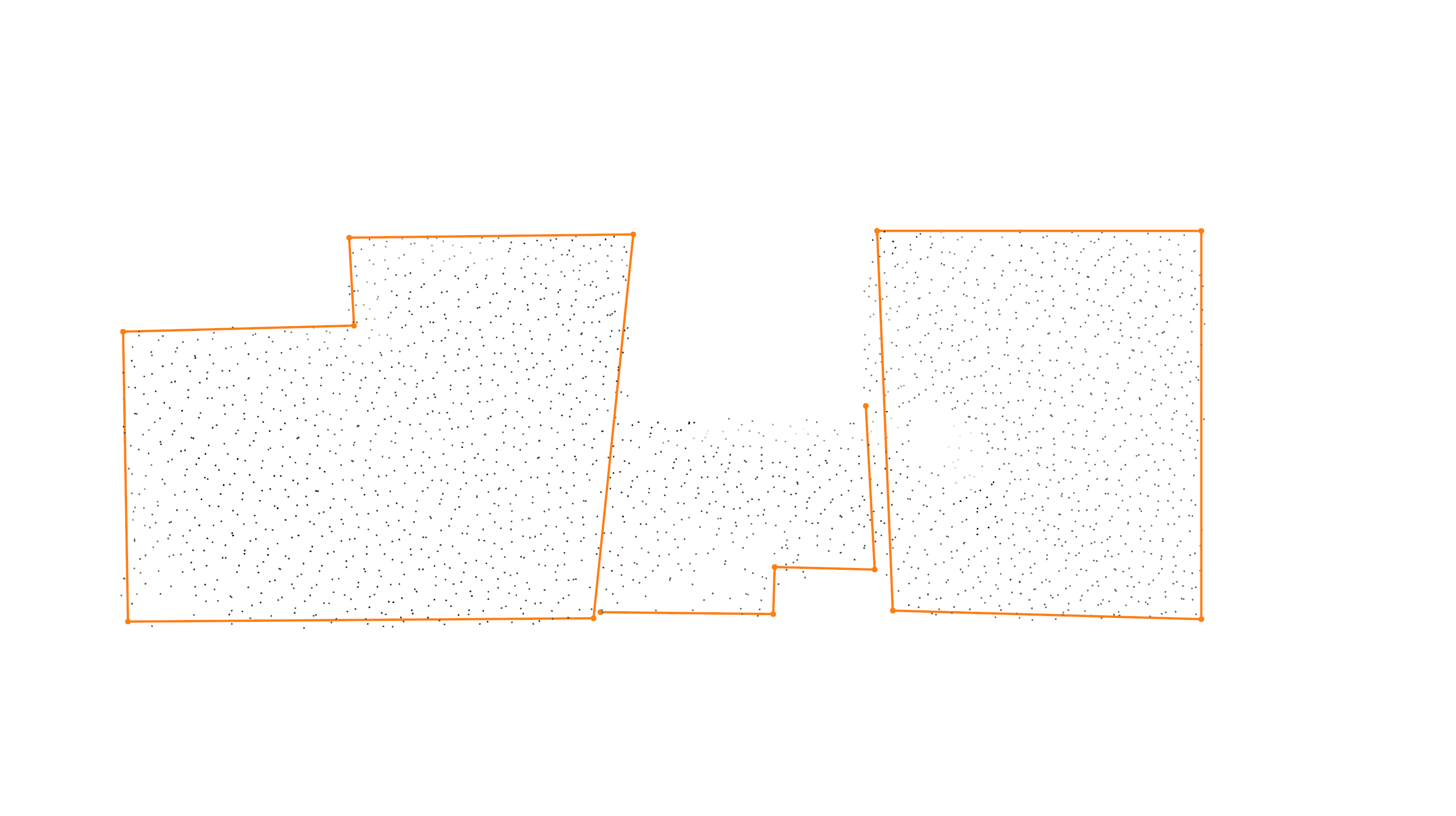}

  \vspace{0.6mm}
  \bthreepanel{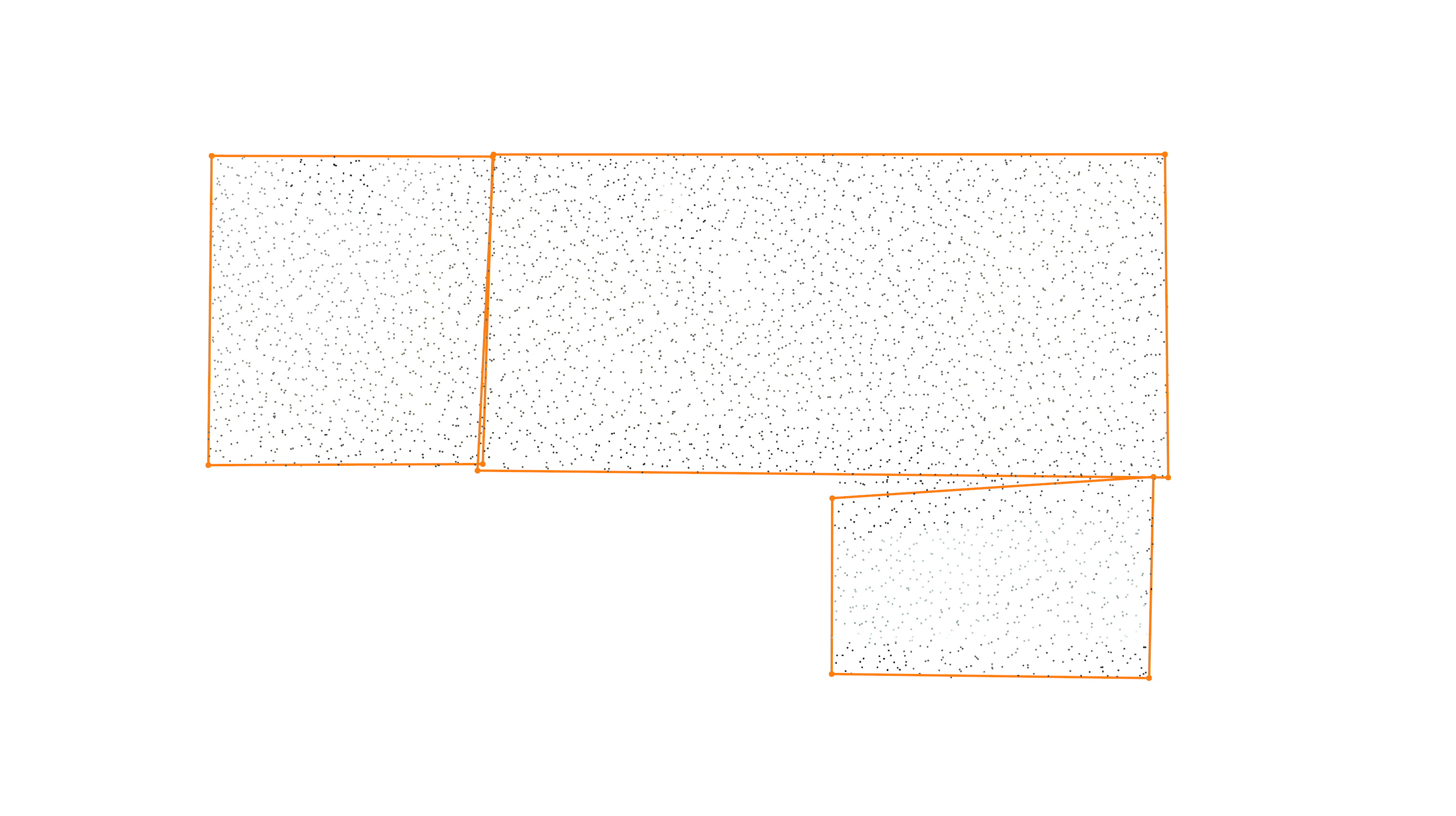}\hfill
  \bthreepanel{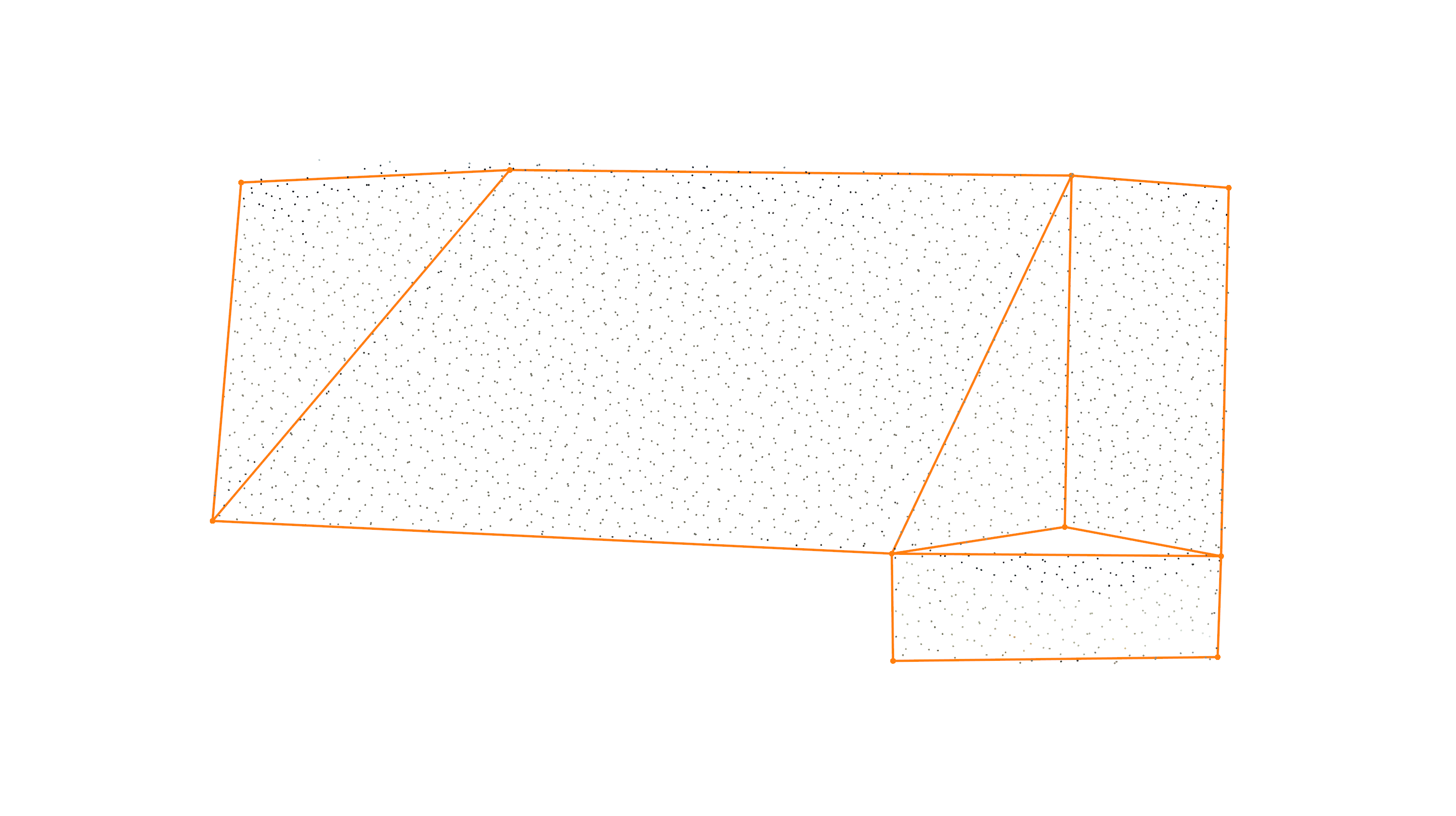}\hfill
  \bthreepanel{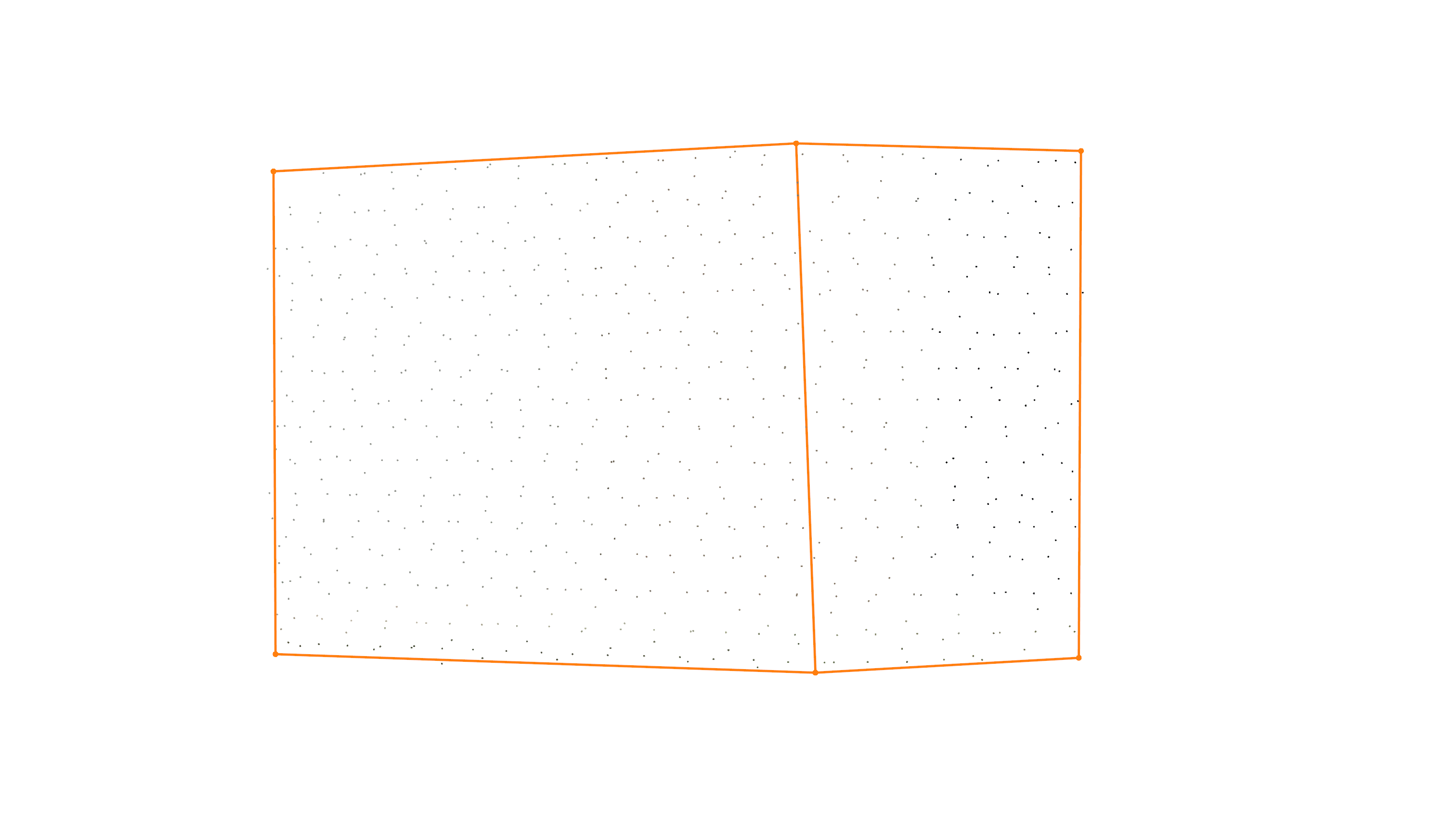}

  \vspace{0.6mm}
  \bthreepanel{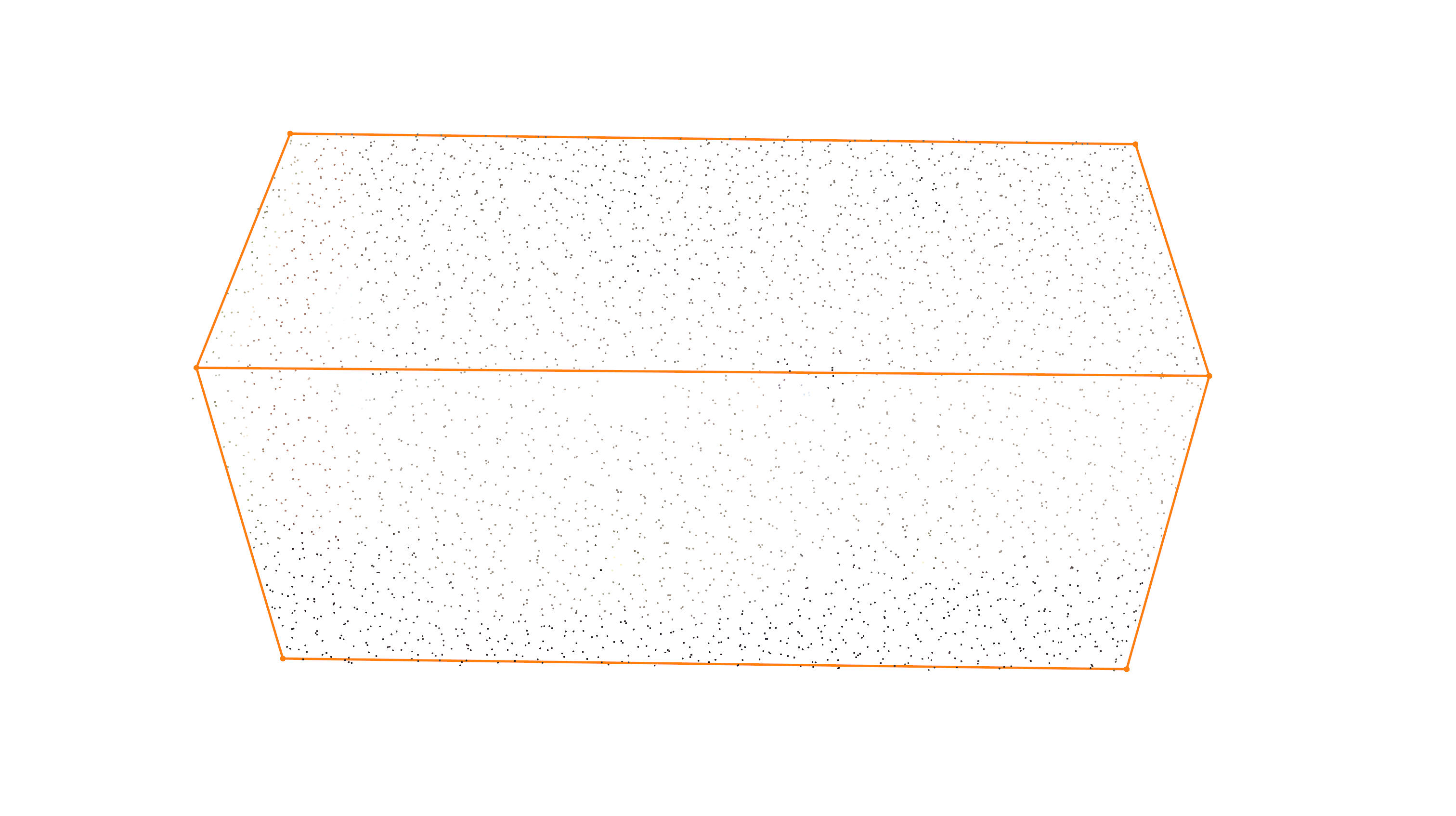}\hfill
  \bthreepanel{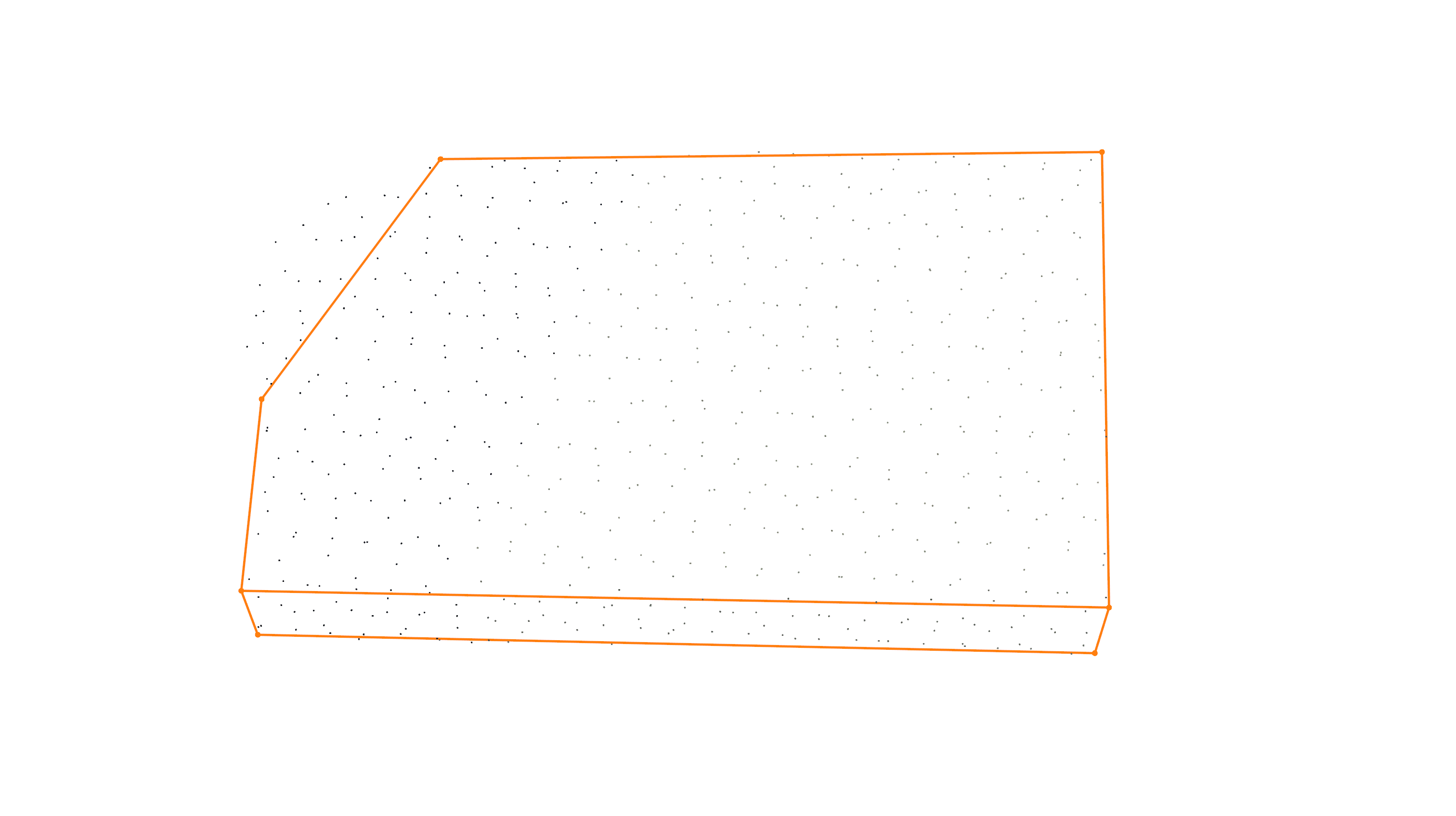}\hfill
  \bthreepanel{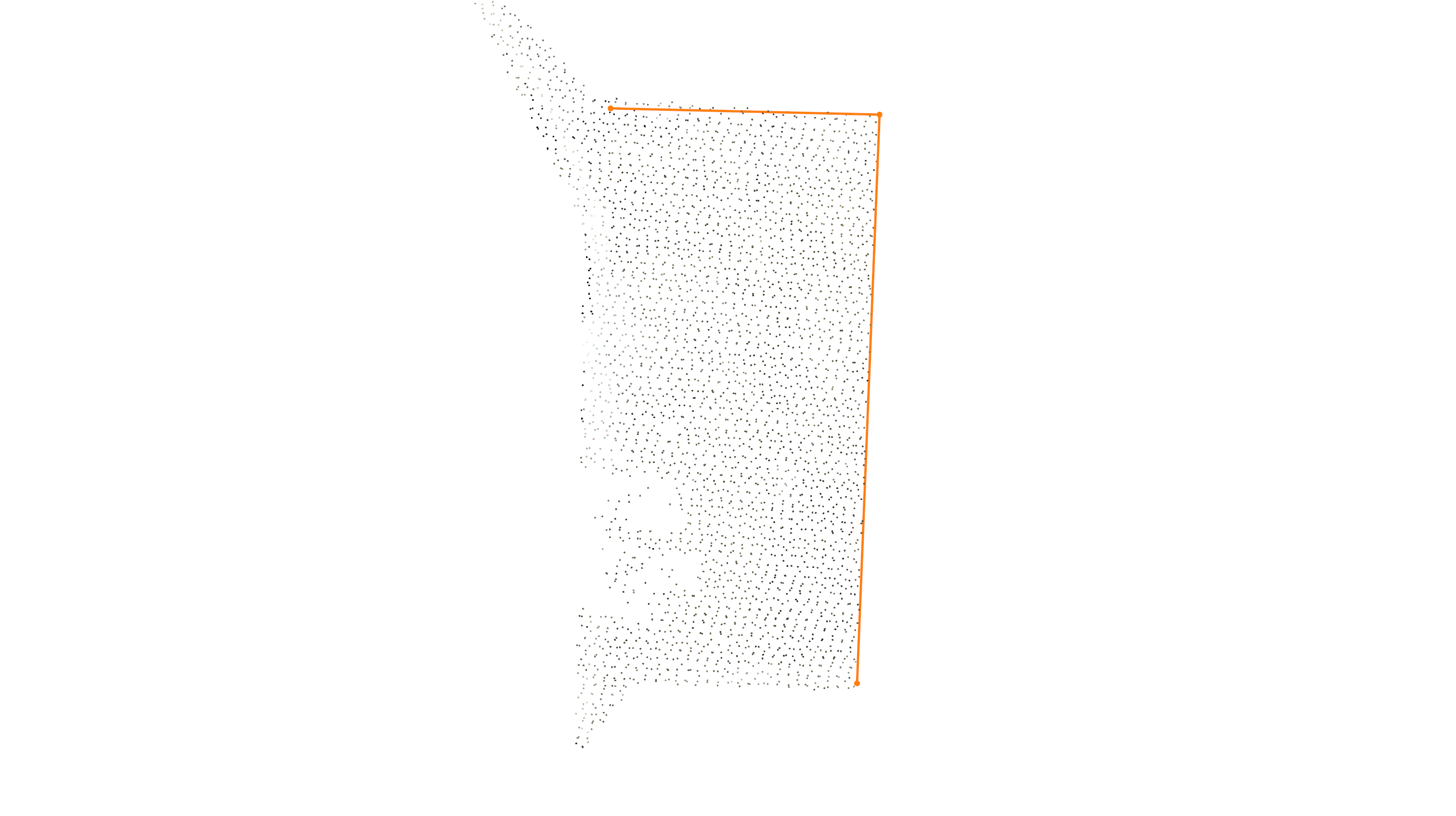}

  \vspace{0.6mm}
  \bthreepanel{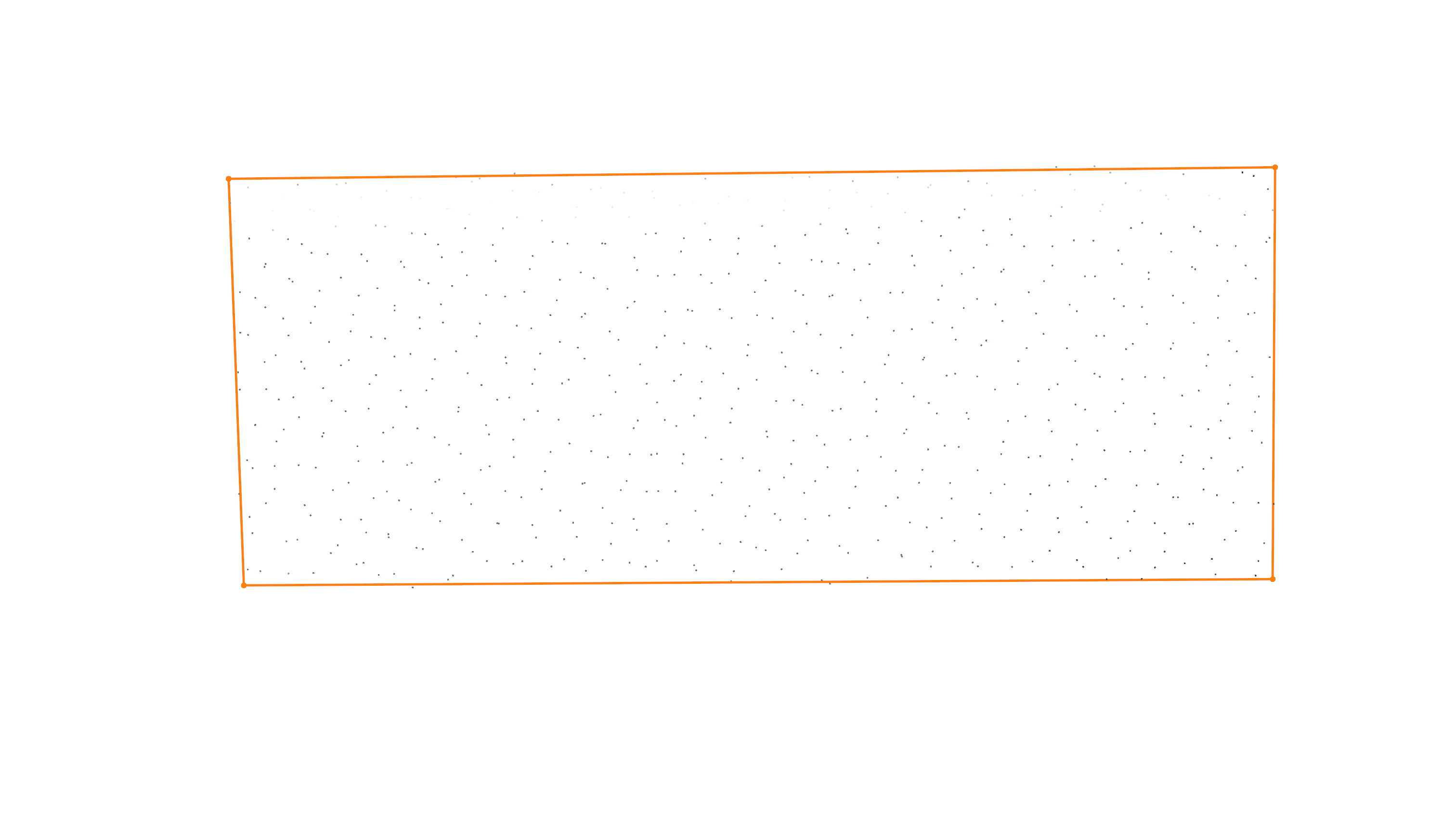}\hfill
  \bthreepanel{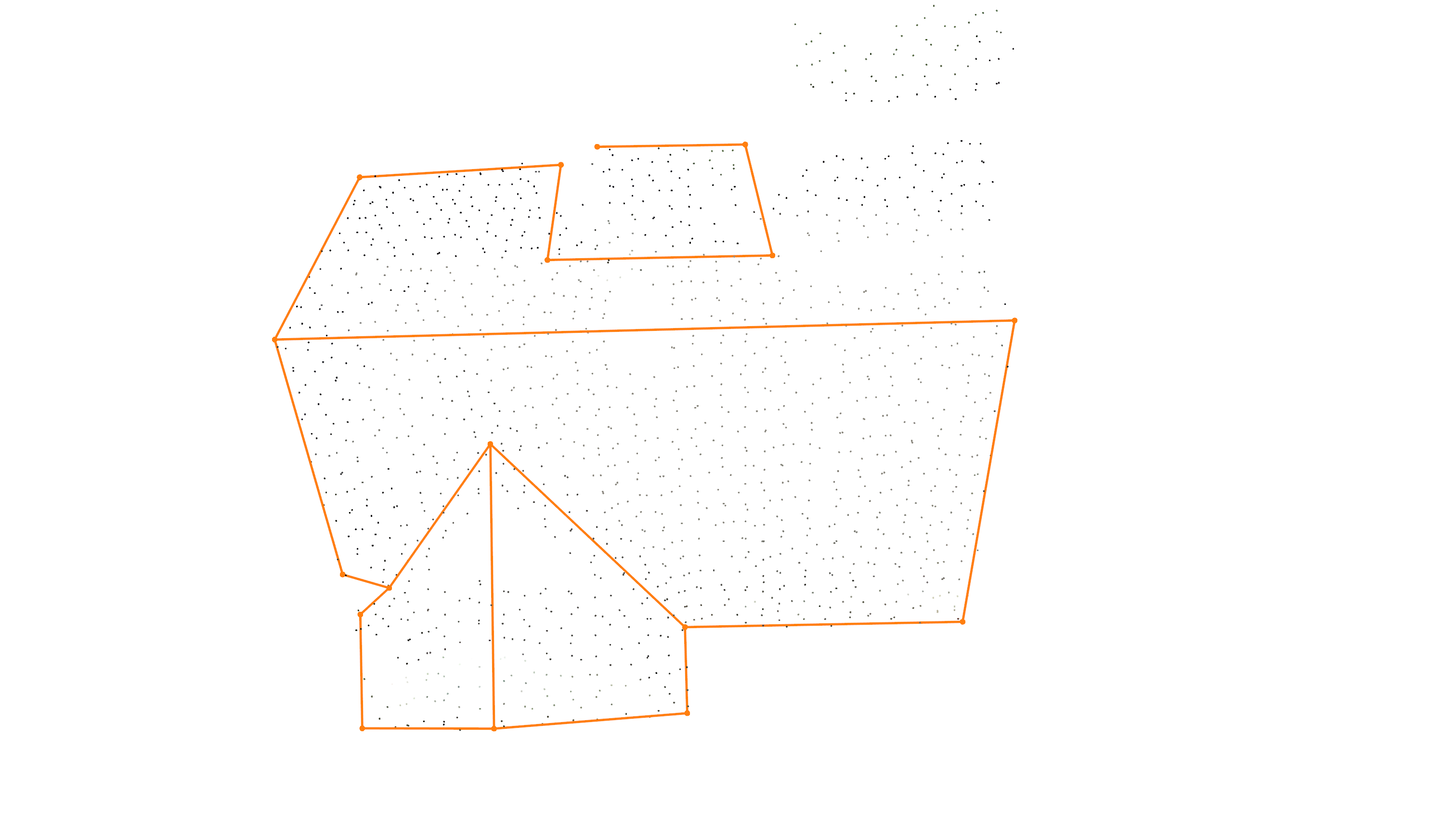}\hfill
  \bthreepanel{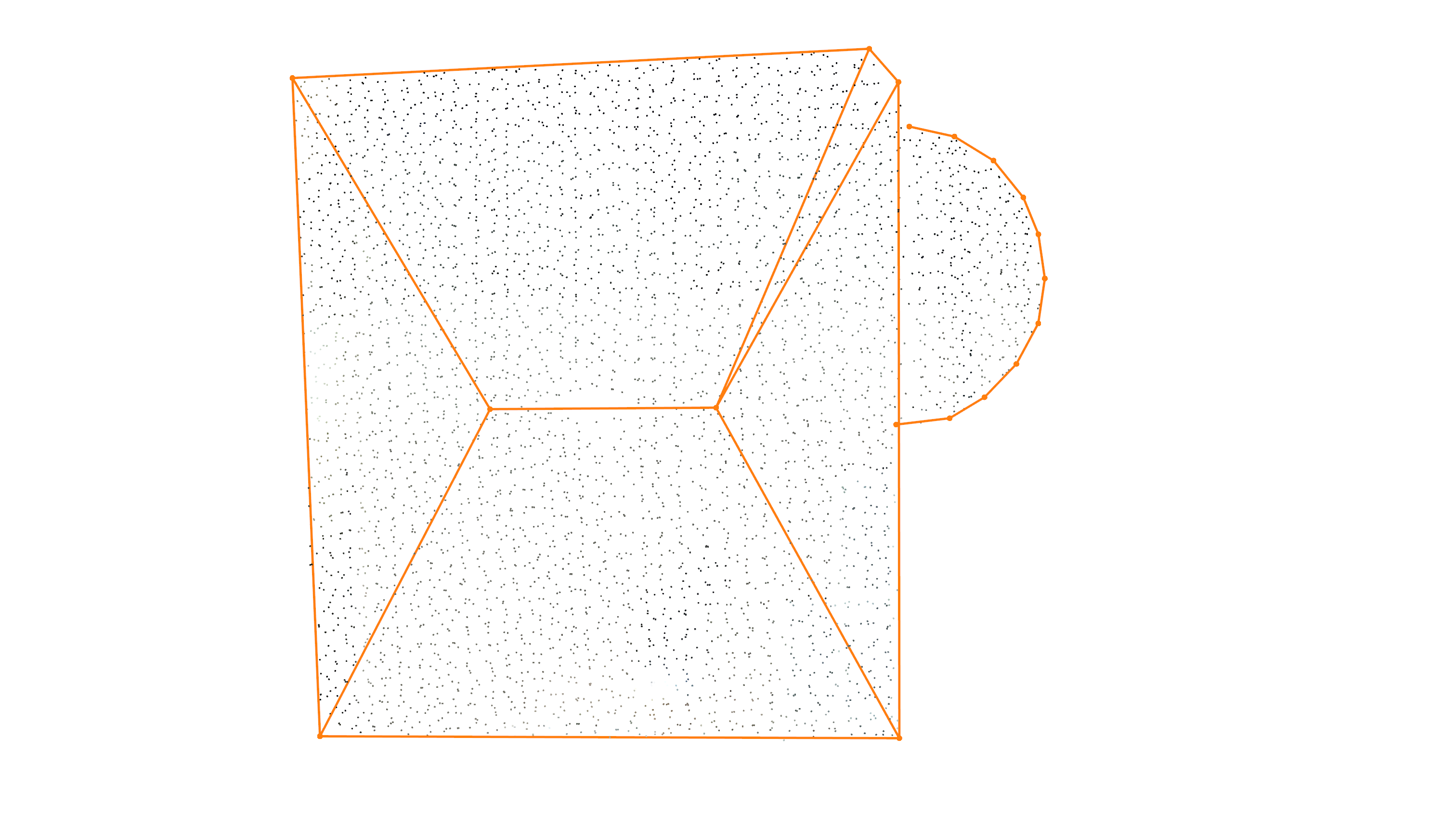}

  \vspace{1mm}
  \caption{Qualitative results on the first 12 samples of the Building3D
  Tallinn test set~\cite{wang2023building3d}. Each panel shows the
  WireDiT prediction (orange) on the aerial LiDAR point cloud. The
  selection avoids cherry-picking and includes varied building
  footprints and roof structures.}
  \label{fig:qualitative_building3d}
  \end{minipage}
\end{figure*}

Figure~\ref{fig:qualitative_building3d} shows the first 12 samples of the Building3D Tallinn test set~\cite{wang2023building3d}, following the same non-cherry-picked protocol as Figure~\ref{fig:qualitative_first_twelve}. The
orange WireDiT predictions are shown in the aerial LiDAR point clouds.
The examples range from simple rectangular roofs to stepped and non-convex footprints, multiple components, and roofs with internal ridge structure.
WireDiT generally follows the observed roof extent and produces compact
wireframes across these different geometries, qualitatively complementing the
Building3D metrics reported in the main paper. Unfortunately, neither EdgeDiff~\cite{liu2025edgediff} nor GREO~\cite{liu2026edges} published code, so side-by-side comparison is not possible. 

\subsection{Validation-Set Comparisons}

\begin{figure*}[p]
  \centering
  \begin{minipage}[t]{\textwidth}
  \centering
  {\small
    \textcolor[RGB]{90,90,90}{\rule{2.4mm}{2.4mm}}~Input point cloud
    \hspace{8mm}
    \textcolor[RGB]{44,160,44}{\rule{2.4mm}{2.4mm}}~Ground truth
    \hspace{8mm}
    \textcolor[RGB]{255,127,14}{\rule{2.4mm}{2.4mm}}~WireDiT prediction
  }

  \vspace{1mm}
  \bfourpanel{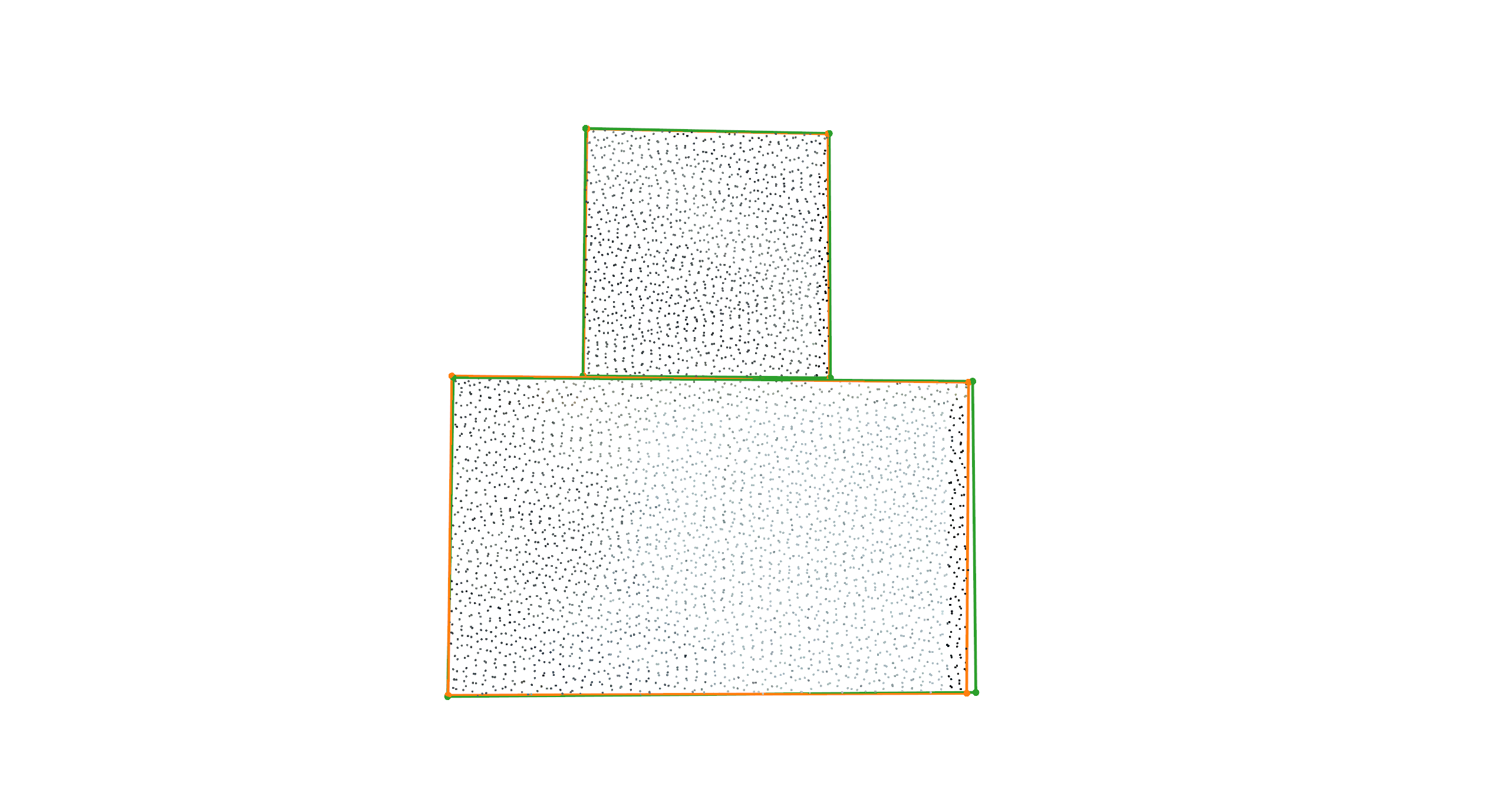}\hfill
  \bfourpanel{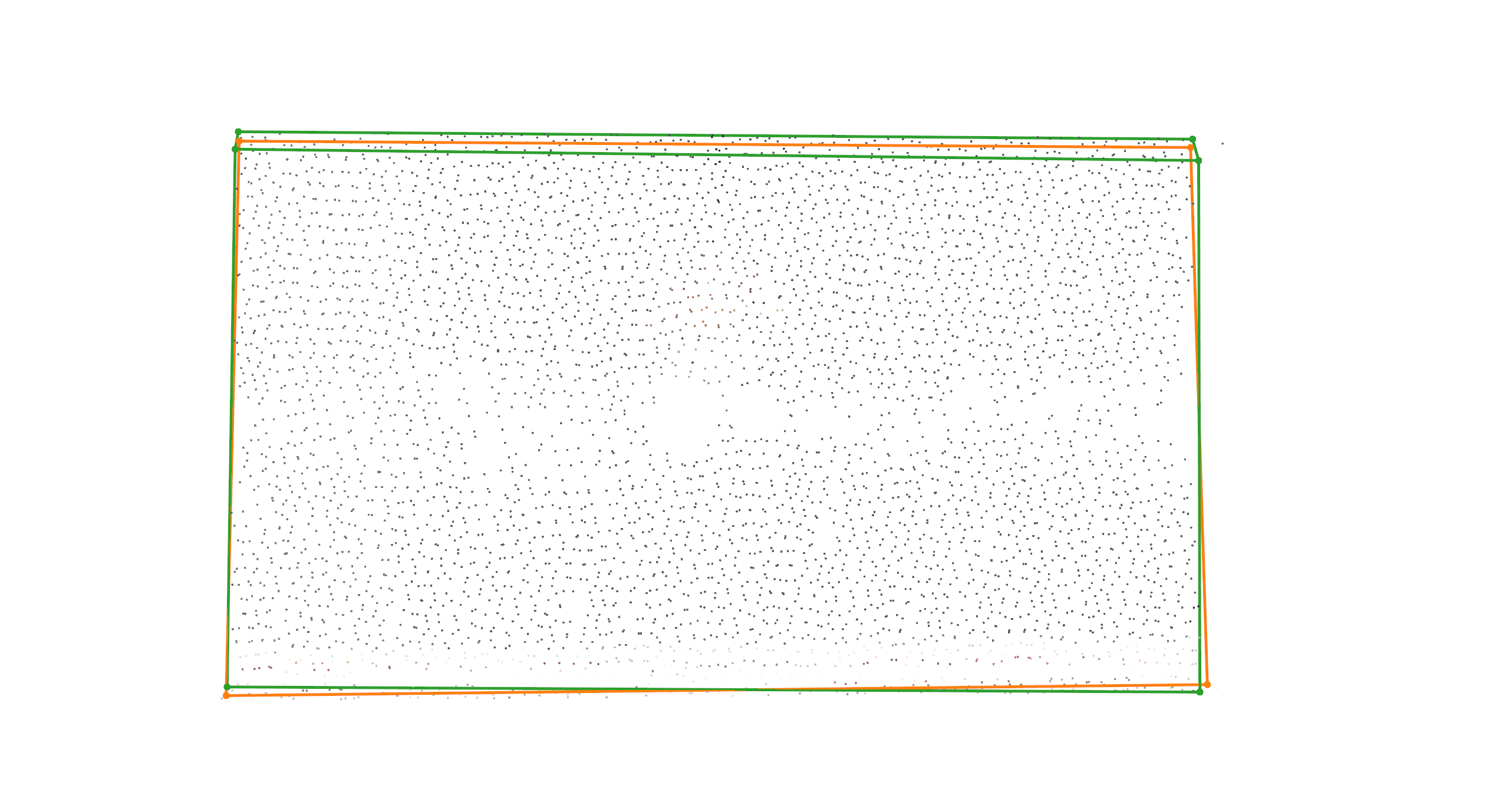}\hfill
  \bfourpanel{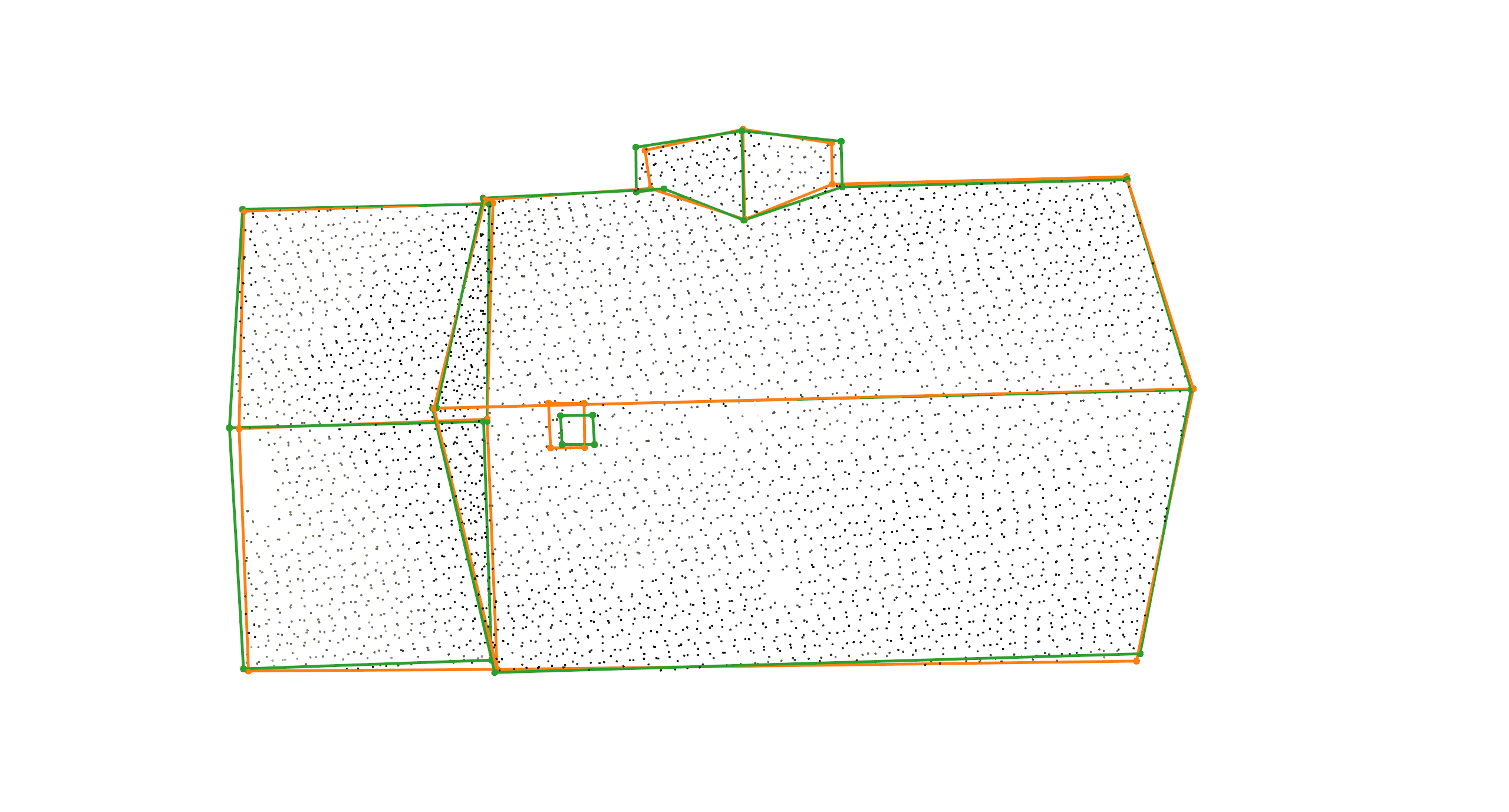}

  \vspace{0.6mm}
  \bfourpanel{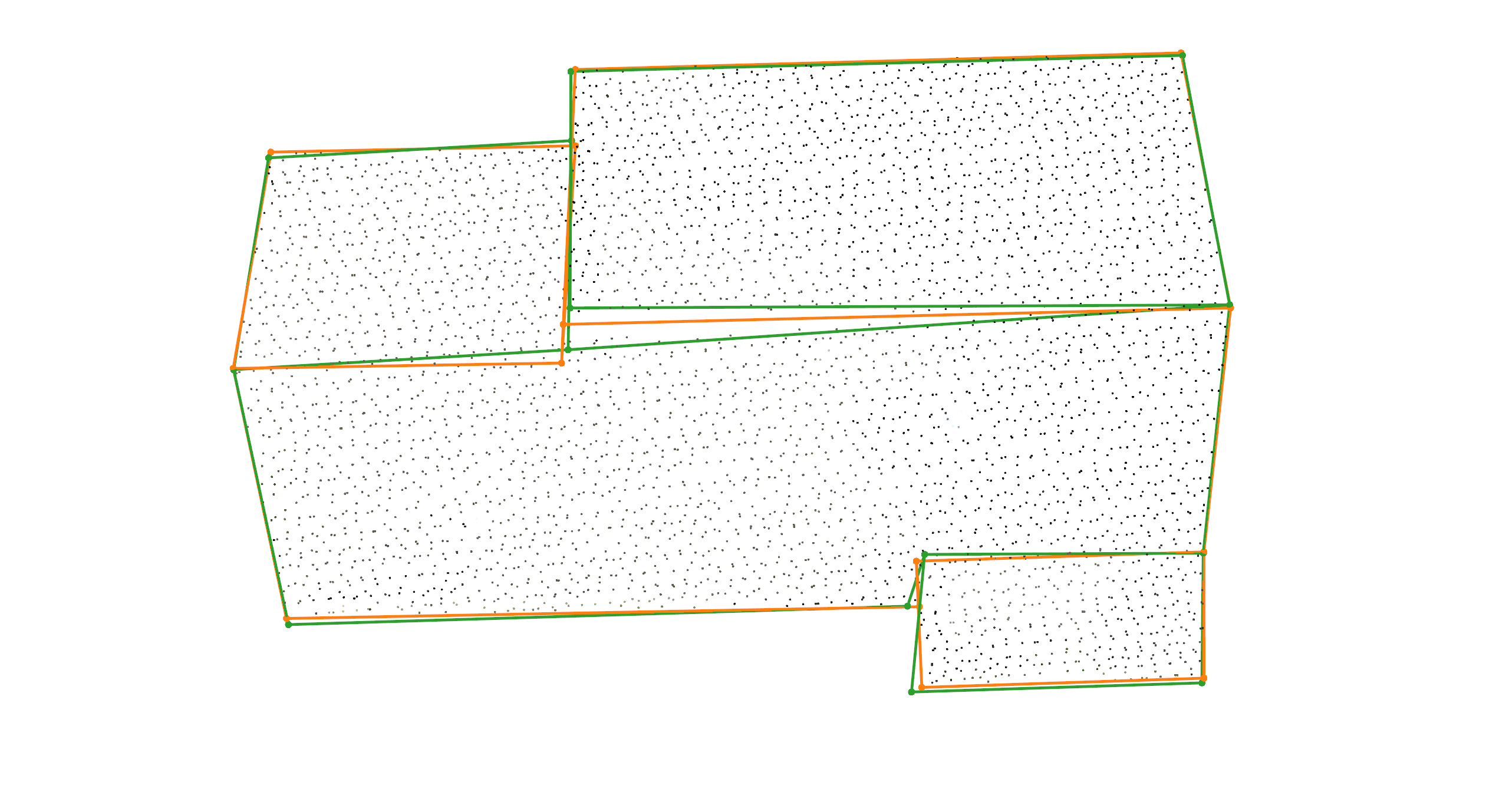}\hfill
  \bfourpanel{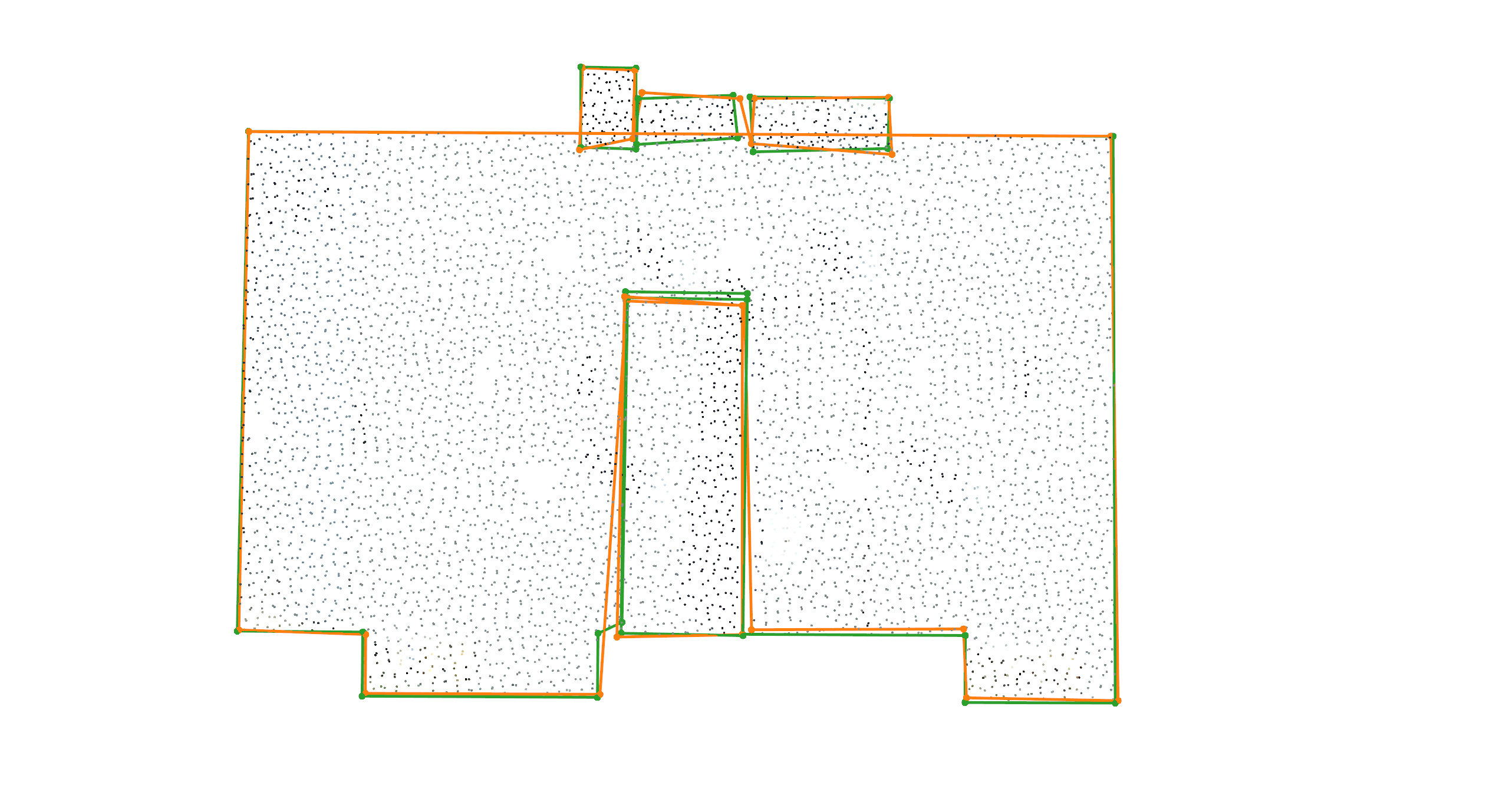}\hfill
  \bfourpanel{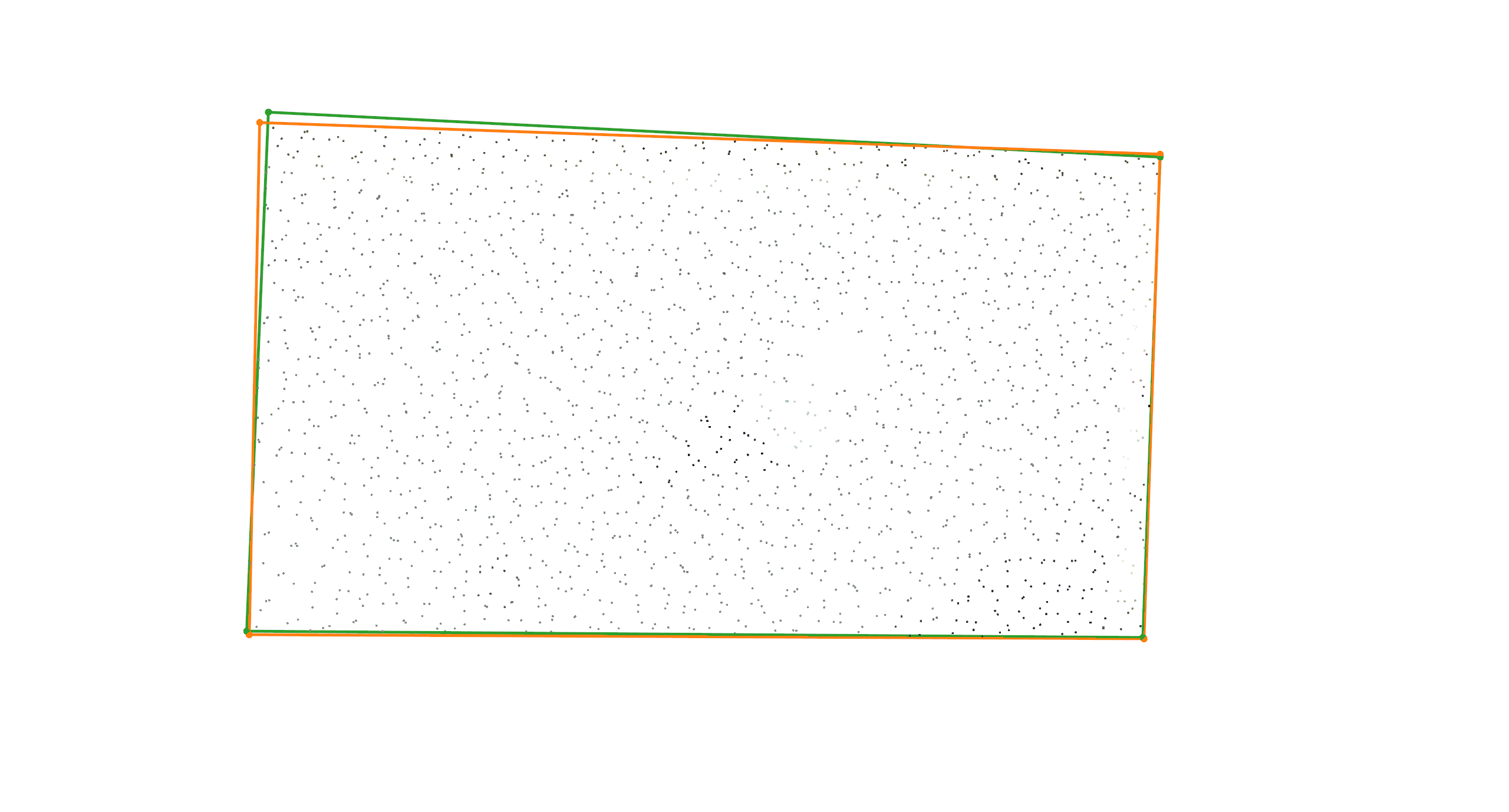}

  \vspace{0.6mm}
  \bfourpanel{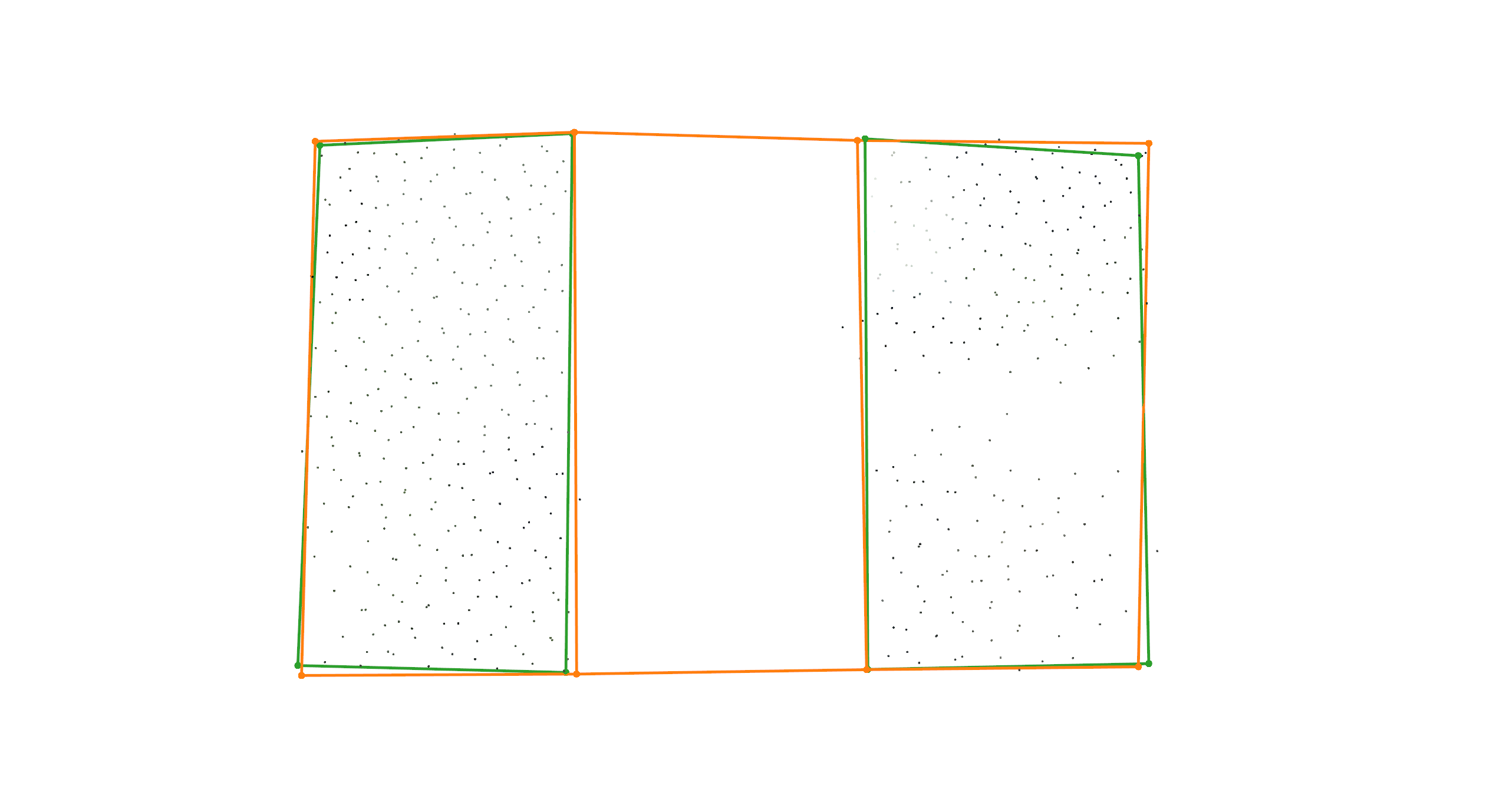}\hfill
  \bfourpanel{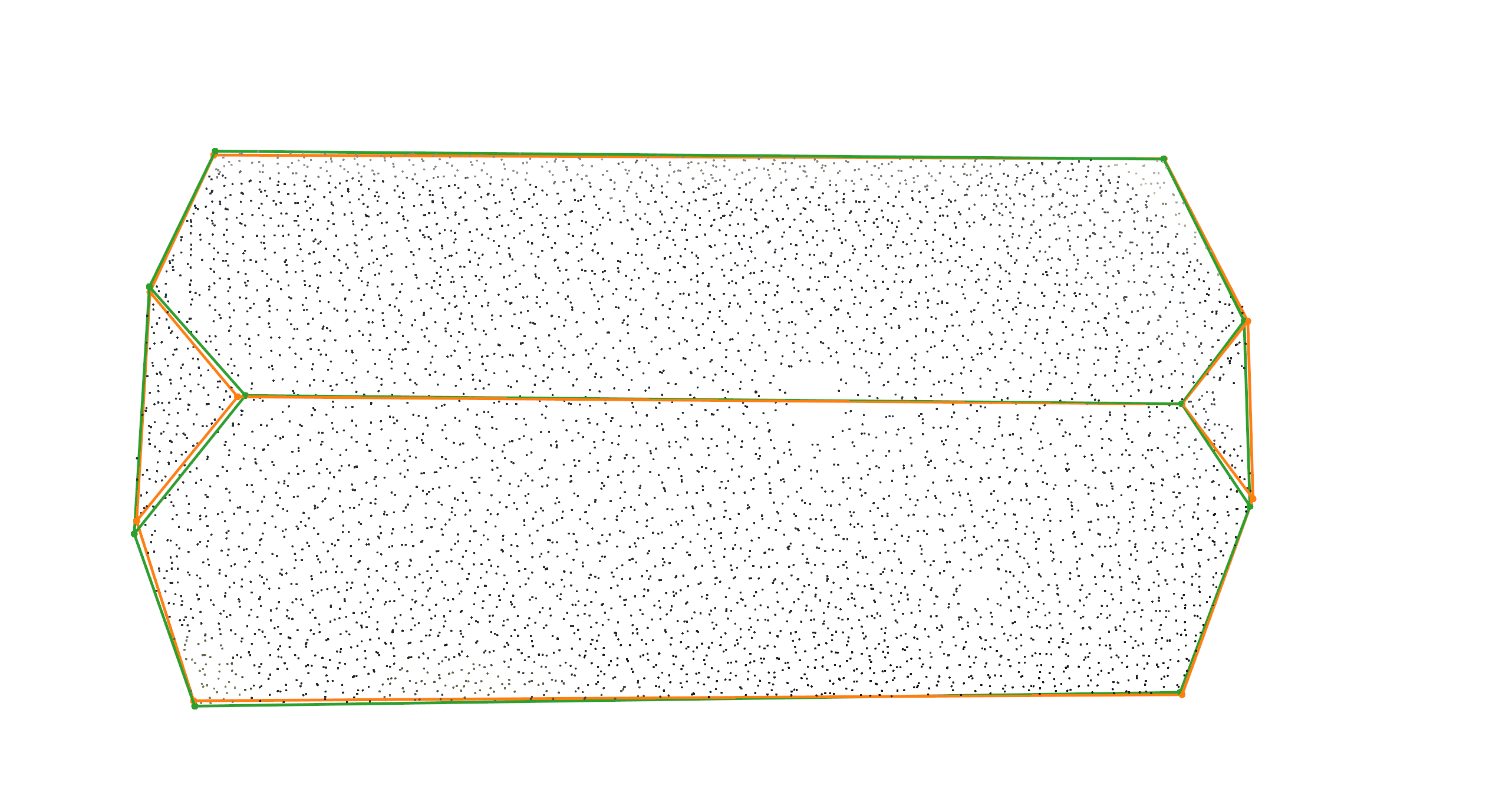}\hfill
  \bfourpanel{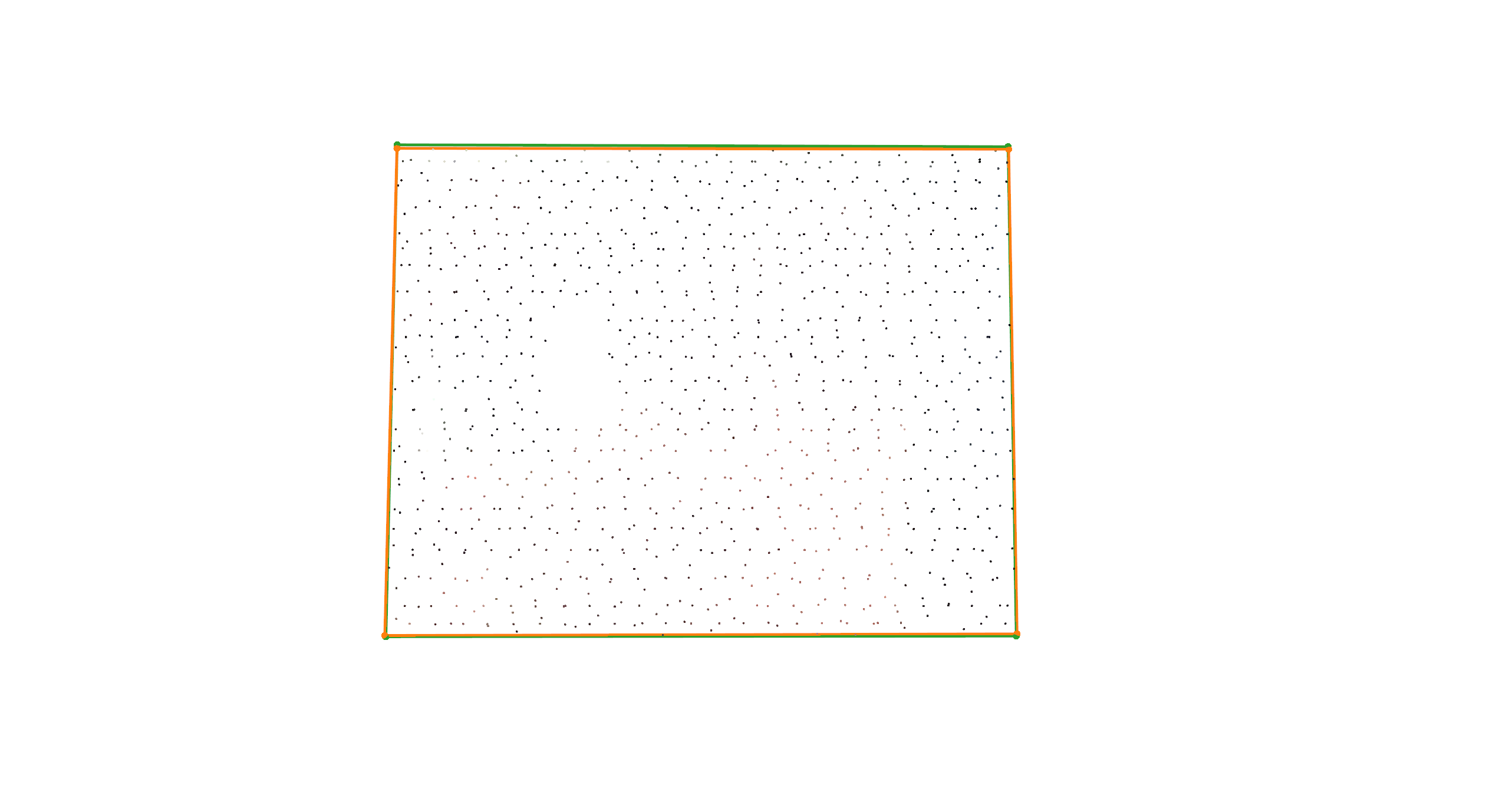}

  \vspace{0.6mm}
  \bfourpanel{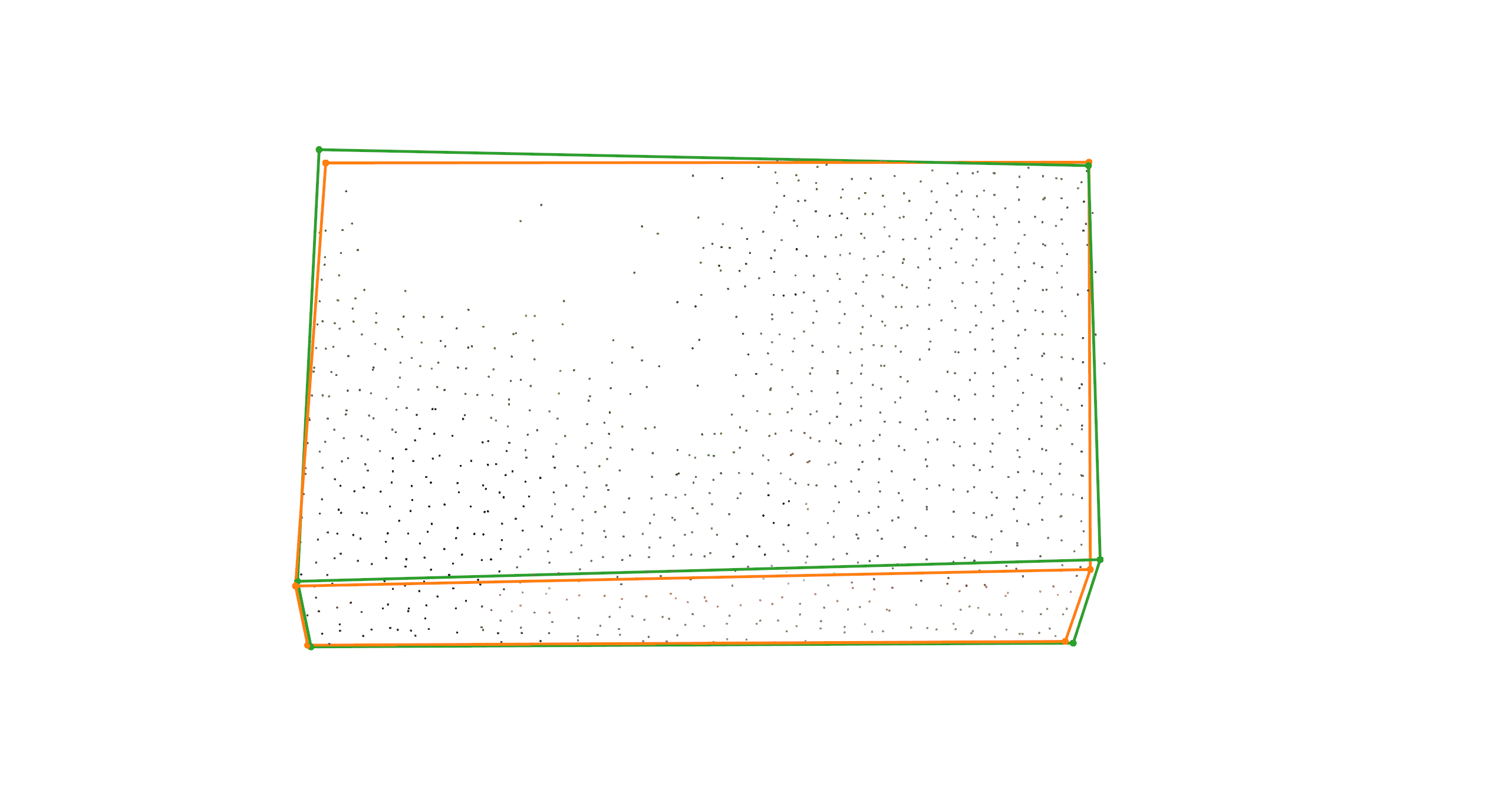}\hfill
  \bfourpanel{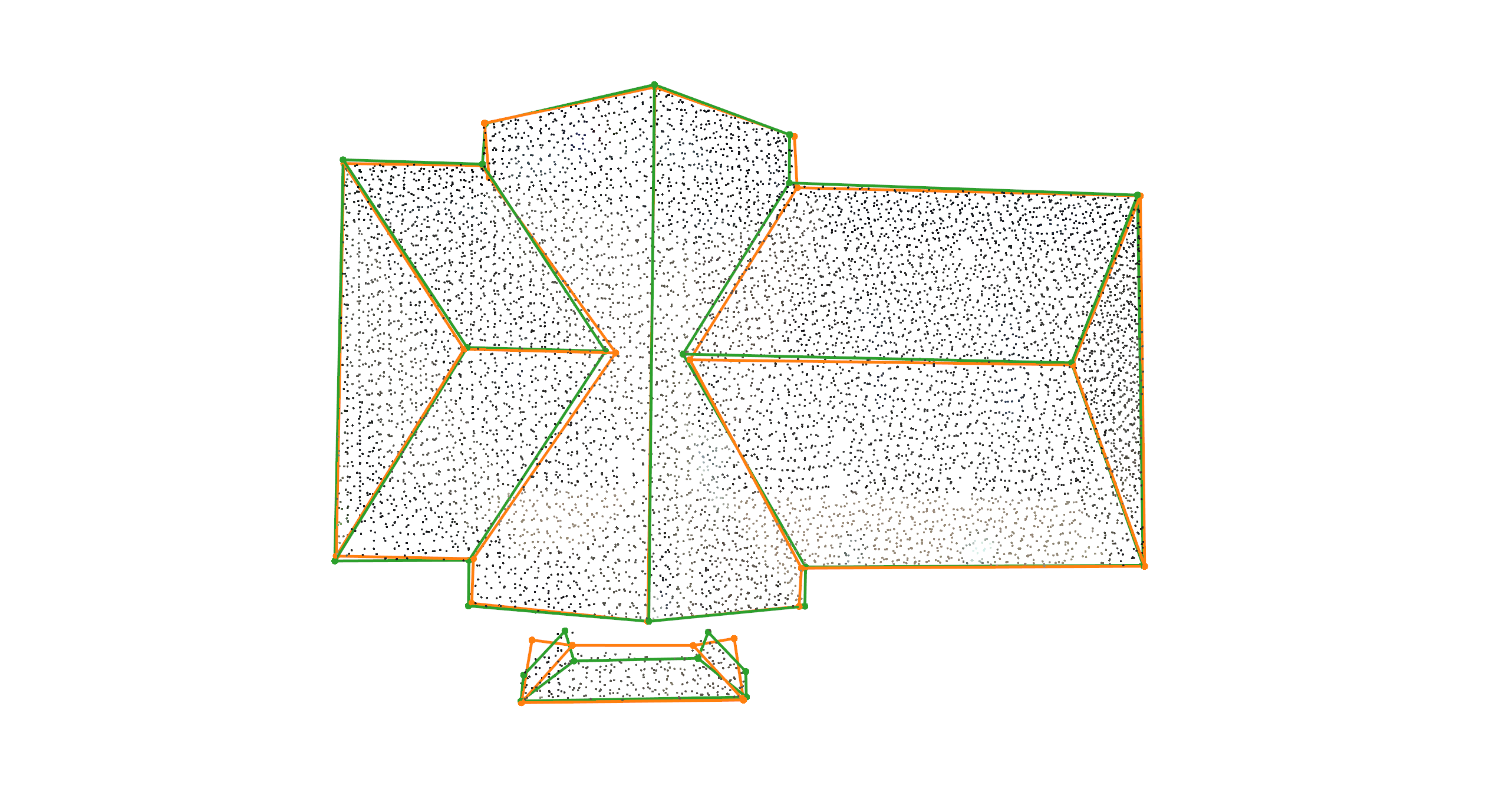}\hfill
  \bfourpanel{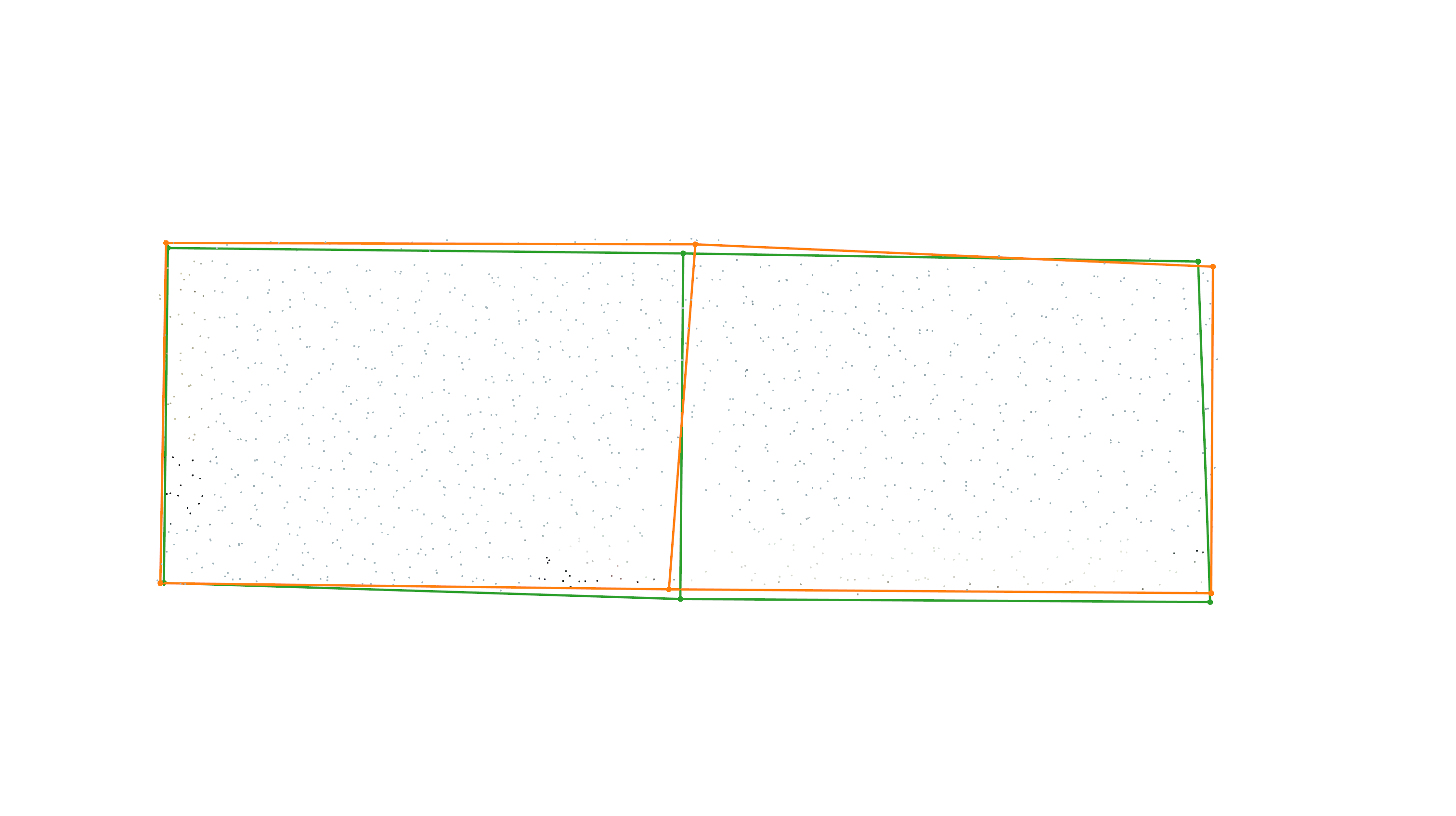}

  \vspace{1mm}
  \caption{Qualitative comparisons on the first 12 samples of the Building3D
  Tallinn validation set~\cite{wang2023building3d}. Each panel shows the
  ground truth (green) and WireDiT prediction (orange) on the aerial LiDAR
  point cloud. As in Figure~\ref{fig:qualitative_building3d}, the consecutive
  selection avoids cherry-picking. The results cover simple and multi-part roof
  geometries and expose remaining local discrepancies at boundaries, small
  structures, and complex junctions.}
  \label{fig:qualitative_building3d_val}
  \end{minipage}
\end{figure*}

Figure~\ref{fig:qualitative_building3d_val} provides direct comparisons with
ground truth on the first 12 samples of the Building3D Tallinn validation
set~\cite{wang2023building3d}, following the same non-cherry-picked protocol
as Figure~\ref{fig:qualitative_building3d}. The examples include simple
rectangular buildings as well as stepped, non-convex, and multi-part roofs.
WireDiT generally recovers the global roof extent and structure, while the
overlays also reveal local boundary offsets and errors around small structures
or complex junctions.

\section{Additional Denoising Trajectories}

Figures~\ref{fig:denoising_additional_1_2}--\ref{fig:denoising_additional_5_6}
provide six additional denoising trajectories in the same format as
Figure 7 in the main paper. Across all examples, frames
00--50 show global Stage~1 denoising, frame 60 shows the crop obtained from the
Stage~1 vertices, and frames 70--110 show local Stage~2 refinement.

\suppdenoisingpair{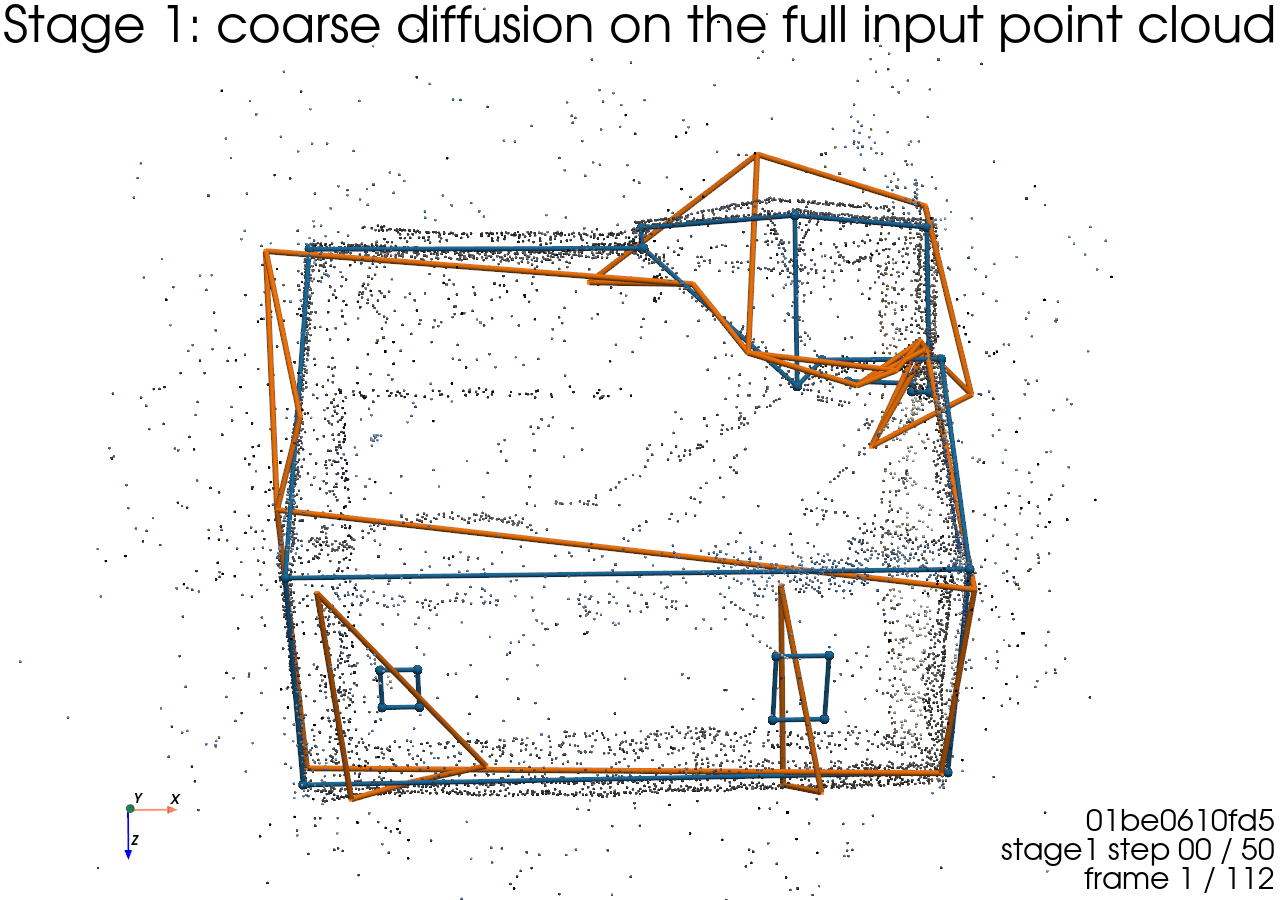}{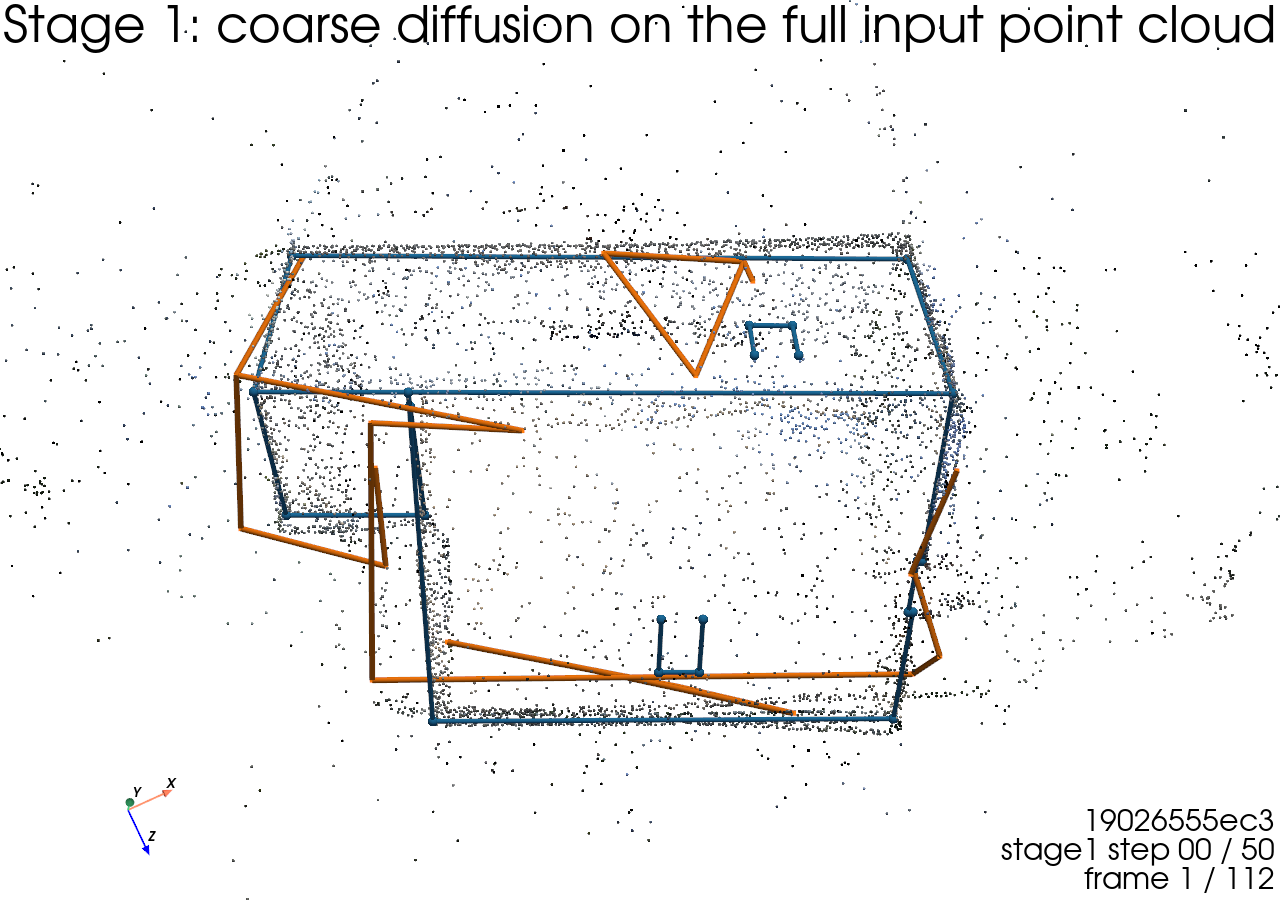}{1--2 of 6}{fig:denoising_additional_1_2}
\suppdenoisingpair{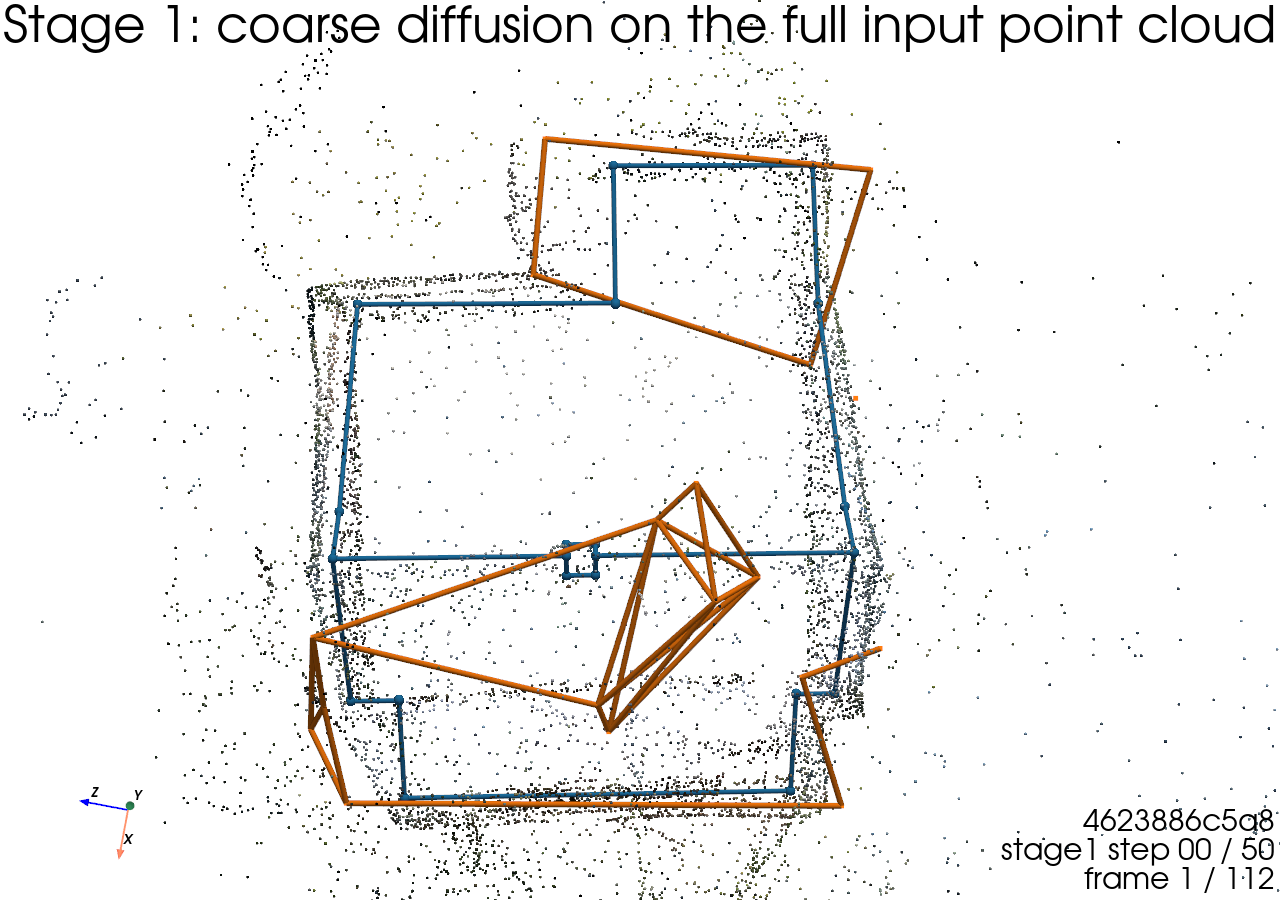}{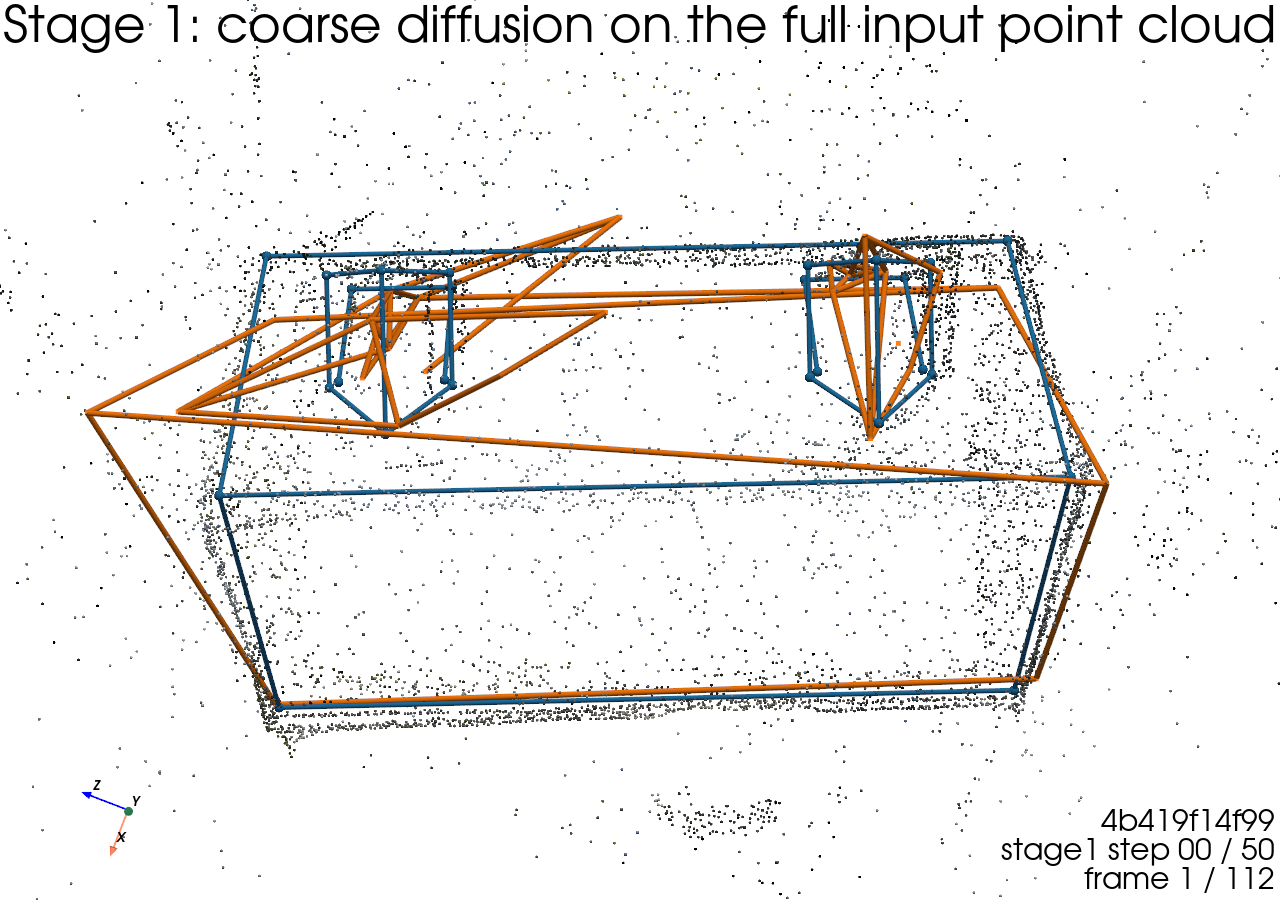}{3--4 of 6}{fig:denoising_additional_3_4}
\suppdenoisingpair{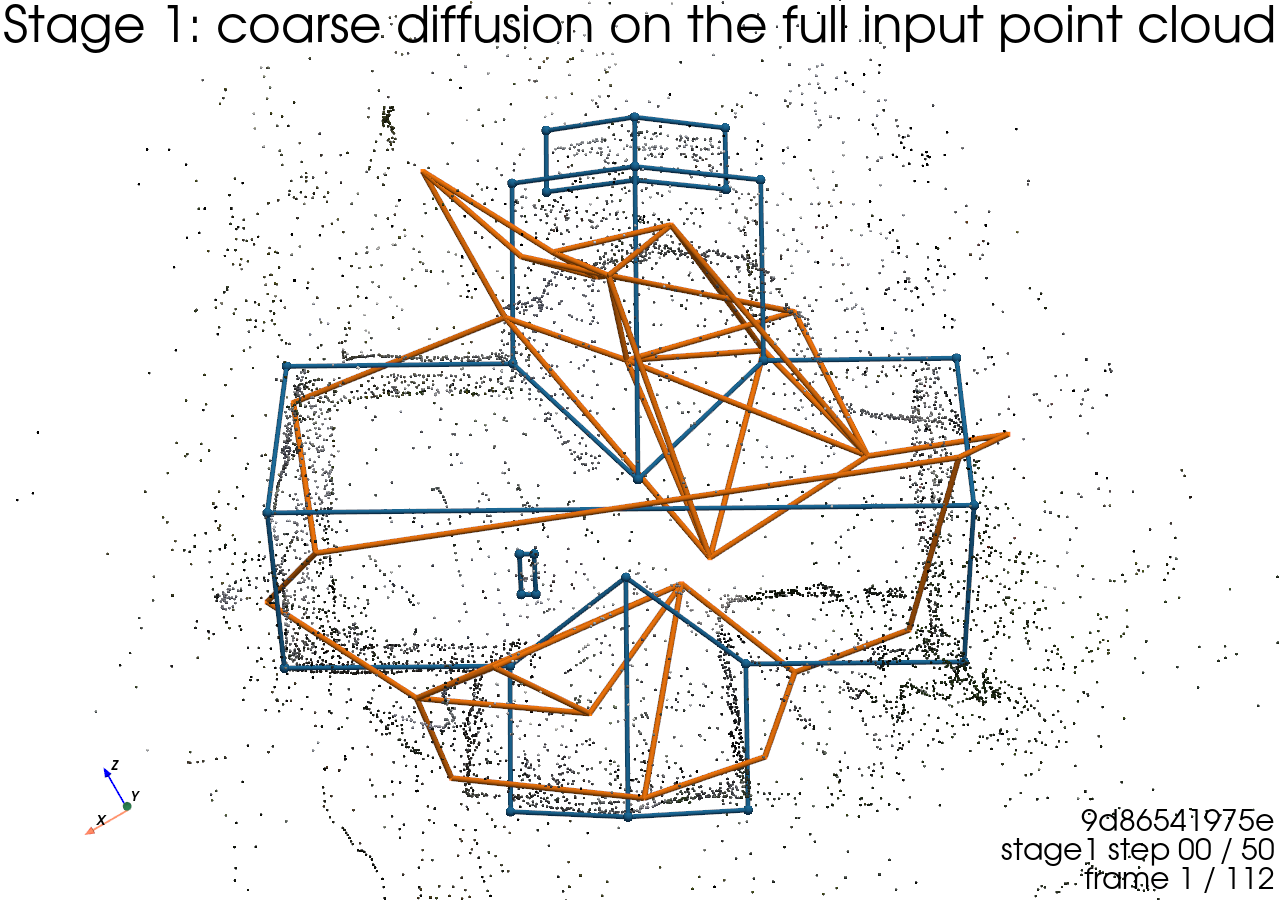}{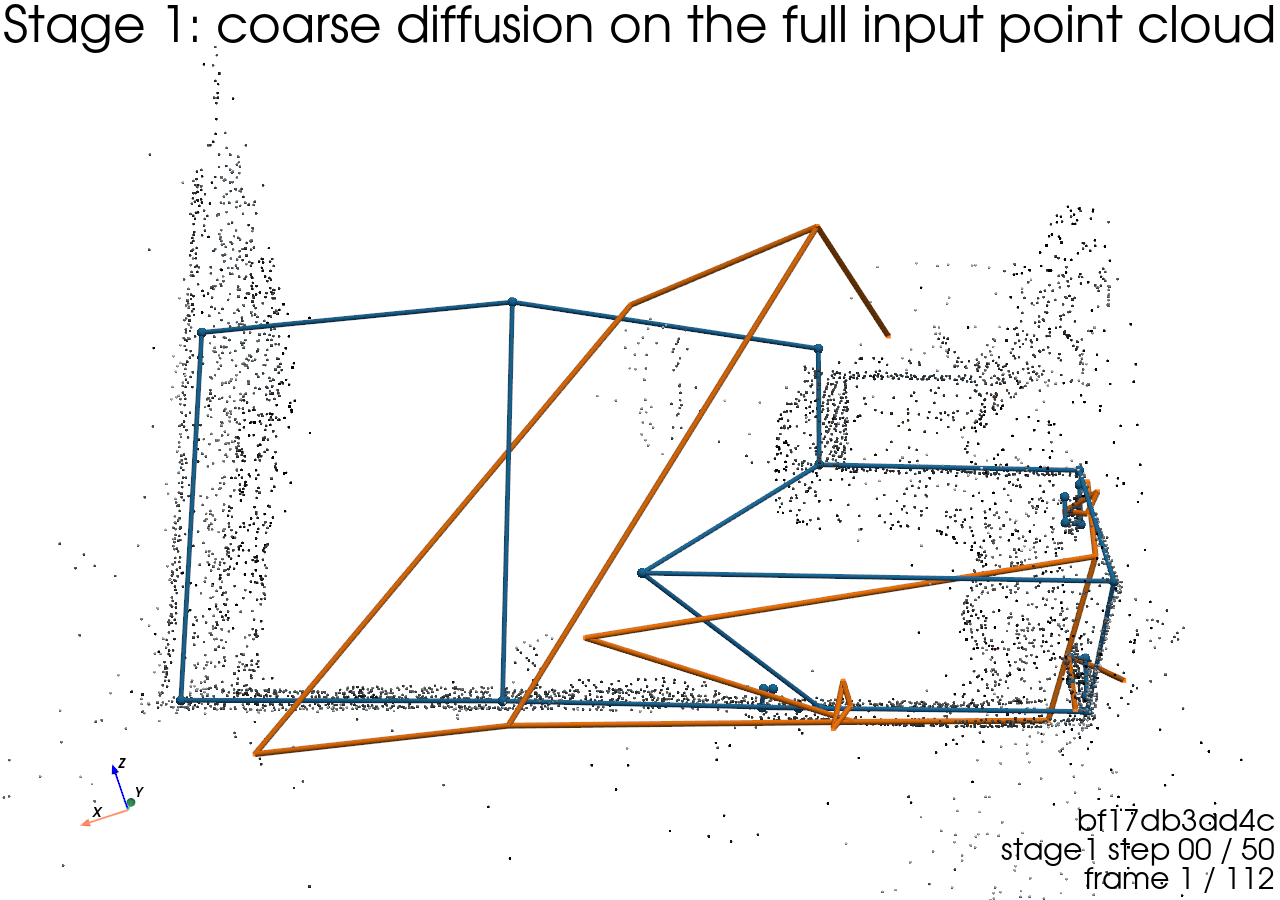}{5--6 of 6}{fig:denoising_additional_5_6}

%% file: paper/figures/fig_hss_convergence.tex
\begin{figure}[t]
\centering
\begin{tikzpicture}
\begin{axis}[
  width=\columnwidth,
  height=0.66\columnwidth,
  xmin=1,xmax=100,
  ymin=0,ymax=0.72,
  xlabel={Inference step},
  ylabel={Validation HSS},
  tick label style={font=\scriptsize},
  label style={font=\scriptsize},
  legend style={font=\scriptsize,draw=none,fill=none,at={(0.99,0.04)},anchor=south east},
  grid=major,
  grid style={draw=black!8},
  axis line style={black!55},
  tick style={black!55},
  xtick={1,25,50,75,100},
  ytick={0,0.2,0.4,0.6},
]
\addplot[name path=lower,draw=none,forget plot] coordinates {
(1,0.0000) (5,0.0000) (10,0.0448) (15,0.0596) (20,0.0786)
(25,0.1049) (30,0.1401) (35,0.1818) (40,0.2270) (45,0.2711)
(50,0.2917) (51,0.2902) (55,0.2963) (60,0.3003) (65,0.3058)
(70,0.3101) (75,0.3108) (80,0.3171) (85,0.3186) (90,0.3221)
(95,0.3217) (100,0.3191)
};
\addplot[name path=upper,draw=none,forget plot] coordinates {
(1,0.1024) (5,0.1153) (10,0.1391) (15,0.1680) (20,0.2091)
(25,0.2654) (30,0.3301) (35,0.4194) (40,0.5178) (45,0.6217)
(50,0.6609) (51,0.6445) (55,0.6571) (60,0.6680) (65,0.6765)
(70,0.6842) (75,0.6903) (80,0.6937) (85,0.6997) (90,0.7032)
(95,0.7042) (100,0.7015)
};
\addplot[blue!16,forget plot] fill between[of=lower and upper];
\addplot[very thick,blue!70!black] coordinates {
(1,0.0674) (5,0.0771) (10,0.0952) (15,0.1184) (20,0.1487)
(25,0.1876) (30,0.2366) (35,0.2983) (40,0.3699) (45,0.4423)
(50,0.4715) (51,0.4582) (55,0.4668) (60,0.4747) (65,0.4807)
(70,0.4860) (75,0.4897) (80,0.4929) (85,0.4955) (90,0.4983)
(95,0.5001) (100,0.4998)
};
\addlegendentry{mean HSS}
\addplot[densely dashed,black!55,forget plot] coordinates {(50,0) (50,0.72)};
\node[anchor=north west,font=\scriptsize,black!70] at (axis cs:52,0.70) {Stage 2};
\node[anchor=north east,font=\scriptsize,black!70] at (axis cs:48,0.70) {Stage 1};
\end{axis}
\end{tikzpicture}
\caption{\textbf{Inference-time HSS convergence.} Scene-averaged validation
HSS rises throughout the Stage~1 flow, reaching 0.472 after 50 Euler steps.
Stage~2 starts from the hull-cropped refinement input, encodes the cropped point cloud and continues to denoise. Improves to 0.498 by the final step. The band shows
the 25th--75th percentile range across validation scenes and stochastic
trajectories.}
\label{fig:hss_convergence}
\end{figure}

%% file: paper/tables/tab_gestalt_taxonomy.tex
\begingroup
\vspace{10pt}
\centering
\scriptsize
\setlength{\tabcolsep}{3pt}
\begin{tabular}{@{}p{0.085\columnwidth}p{0.55\columnwidth}p{0.28\columnwidth}@{}}
\toprule
Tier & Gestalt classes & Role in sampling \\
\midrule
Tier 1 & apex, eave end point, flashing end point, eave, ridge, rake,
valley & Direct vertex and edge cues; sampled first \\
\addlinespace[1pt]
Tier 2 & hip, flashing, step flashing, fascia, transition line, ground
line & Weaker structural cues; sampled second after the ADE20k check \\
\addlinespace[1pt]
Rest & roof, soffit, trim, post, window, door, garage, shutter, horizontal
siding, vertical siding, brick, concrete, other wall, unclassified, unknown &
Context only; no sampling priority \\
\bottomrule
\end{tabular}
\captionof{table}{The $28$ Gestalt labels in HoHo~\cite{s23dr2026}. The tiers
control Stage~1 point selection; every selected point retains its label as an
encoder feature.}
\label{tab:gestalt_taxonomy}
\par
\endgroup
\medskip

%% file: paper/tables/tab_variance.tex
\begin{table}[h]
\centering
\footnotesize
\setlength{\tabcolsep}{6pt}
\begin{tabular}{@{}lccc@{}}
\toprule
Configuration & Mean & Std & Var \\
\midrule
Stage 1            & 0.4735 & 0.0017 & $2.8{\cdot}10^{-6}$ \\
Stage 1 + Stage 2  & 0.4988 & 0.0017 & $2.9{\cdot}10^{-6}$ \\
16-sample ensemble & \textbf{0.5032} & \textbf{0.0014} & $\mathbf{2.0{\cdot}10^{-6}}$ \\
\bottomrule
\end{tabular}
\vspace{-5pt}
\caption{Validation HSS over $10$ runs with different seeds. The seed changes the
score by less than $\pm0.002$. The $16$-sample ensemble is the best and the most
stable configuration.}
\label{tab:variance}
\vspace{-2em}
\end{table}